\documentclass[11pt,letterpaper]{article}
\usepackage[margin=1in]{geometry}
\usepackage[T1]{fontenc}
\usepackage{lmodern,amsmath,amssymb,amsthm,mathtools,microtype,xcolor,booktabs,array,tabularx}
\usepackage{enumitem,caption}
\definecolor{ink}{HTML}{11304A}
\definecolor{sea}{HTML}{006B68}
\allowdisplaybreaks[2]
\makeatletter
\g@addto@macro\normalsize{%
 \@setfontsize\normalsize\@xipt{13.2pt}
 \abovedisplayskip=8pt plus 2pt minus 2pt
 \belowdisplayskip=8pt plus 2pt minus 2pt
 \abovedisplayshortskip=3pt plus 1pt minus 1pt
 \belowdisplayshortskip=5pt plus 2pt minus 1pt
}
\normalsize
\renewcommand\section{\@startsection{section}{1}{\z@}%
 {-2.2ex plus -.7ex minus -.3ex}{.9ex plus .2ex}{\normalfont\large\bfseries}}
\renewcommand\subsection{\@startsection{subsection}{2}{\z@}%
 {-1.8ex plus -.6ex minus -.2ex}{.7ex plus .2ex}{\normalfont\normalsize\bfseries}}
\renewcommand\subsubsection{\@startsection{subsubsection}{3}{\z@}%
 {-1.5ex plus -.5ex minus -.2ex}{.5ex plus .2ex}{\normalfont\normalsize\bfseries}}
\renewcommand\paragraph{\@startsection{paragraph}{4}{\z@}%
 {1.4ex plus .5ex minus .2ex}{-1em}{\normalfont\normalsize\bfseries}}
\renewcommand\@maketitle{%
 \newpage
 \begingroup
 \centering
 {\LARGE\@title\par}
 \vskip .75em
 {\normalsize\lineskip .4em
  \begin{tabular}[t]{c}\@author\end{tabular}\par}
 \ifx\@date\@empty\else\vskip .5em {\normalsize\@date\par}\fi
 \endgroup
 \par\vskip .8em
}
\makeatother
\renewenvironment{abstract}{%
 \par\addvspace{.5\baselineskip}\normalfont\normalsize
 \begin{list}{}{%
  \setlength{\leftmargin}{.05\textwidth}%
  \setlength{\rightmargin}{\leftmargin}%
  \setlength{\labelwidth}{0pt}\setlength{\labelsep}{0pt}%
  \setlength{\itemindent}{0pt}\setlength{\listparindent}{0pt}%
  \setlength{\topsep}{0pt}\setlength{\partopsep}{0pt}%
  \setlength{\parsep}{3pt}%
 }%
 \item\relax
 {\centering\bfseries\abstractname\par}%
 \nobreak\vspace{.35\baselineskip}\noindent\ignorespaces
}{\par\end{list}\addvspace{.8\baselineskip}}
\setlist[enumerate]{itemsep=1.5pt plus .5pt minus .5pt,topsep=4pt plus 1pt minus 1pt,parsep=.5pt,partopsep=1pt}
\setlist[itemize]{itemsep=1.5pt plus .5pt minus .5pt,topsep=4pt plus 1pt minus 1pt,parsep=.5pt,partopsep=1pt}
\newtheoremstyle{compactplain}
 {6pt plus 2pt minus 2pt}{6pt plus 2pt minus 2pt}
 {\itshape}{}{\bfseries}{.}{.5em}{}
\newtheoremstyle{compactdefinition}
 {6pt plus 2pt minus 2pt}{6pt plus 2pt minus 2pt}
 {\normalfont}{}{\bfseries}{.}{.5em}{}
\newenvironment{inlinetable}{%
  \begin{center}\begin{minipage}{\linewidth}\centering
}{\end{minipage}\end{center}}
\usepackage[breakable,skins]{tcolorbox}
\newcounter{algorithm}
\makeatletter
\newtcolorbox[use counter*=algorithm]{algorithm}[1]{
    before upper={\setlength{\parindent}{0pt}\protected@edef\@currentlabel{\p@algorithm\thealgorithm}},
    nameref={#1},
    enhanced,breakable,lines before break=8,
    title={Algorithm \thealgorithm. #1},
    title after break={Algorithm \thealgorithm. #1 (continued)},
    fonttitle=\normalfont\bfseries,fontupper=\normalfont,
    colback=white,colbacktitle=white,coltitle=black,colframe=black,
    boxrule=0pt,leftrule=0pt,rightrule=0pt,toprule=.5pt,bottomrule=.5pt,
    frame hidden,
    overlay={\draw[black,line width=.5pt]
      ([yshift=-.25pt]frame.north west)--([yshift=-.25pt]frame.north east);},
    borderline south={.5pt}{0pt}{black},
    arc=0pt,outer arc=0pt,boxsep=0pt,
    left=0pt,right=0pt,top=4pt,bottom=4pt,
    lefttitle=0pt,righttitle=0pt,toptitle=4pt,bottomtitle=3pt,titlerule=0pt,
    before skip=7pt plus 2pt minus 1pt,after skip=7pt plus 2pt minus 1pt}
\makeatother

\newcommand{\llbracket}{\mathopen{[\mkern-3mu[}}
\newcommand{\rrbracket}{\mathclose{]\mkern-3mu]}}
\let\originaltextsc\textsc
\renewcommand{\textsc}[1]{\ifmmode\text{\normalfont\originaltextsc{#1}}\else{\normalfont\originaltextsc{#1}}\fi}

\usepackage[colorlinks=true,urlcolor=sea,linkcolor=ink,citecolor=sea]{hyperref}

\theoremstyle{compactplain}
\newtheorem{theorem}{Theorem}
\newtheorem{lemma}[theorem]{Lemma}
\newtheorem{corollary}[theorem]{Corollary}
\newtheorem{proposition}[theorem]{Proposition}
\newtheorem{claim}[theorem]{Claim}
\theoremstyle{compactdefinition}
\newtheorem{definition}[theorem]{Definition}
\newtheorem{remark}[theorem]{Remark}

\newtheorem{problem}{Open problem}

\newcommand{\E}{\mathbb E}
\newcommand{\R}{\mathbb R}
\newcommand{\Z}{\mathbb Z}
\newcommand{\CC}{\mathbb C}
\newcommand{\TT}{\mathbb T}
\newcommand{\one}{\mathbf 1}
\newcommand{\eps}{\varepsilon}
\newcommand{\sgn}{\operatorname{sgn}}
\newcommand{\err}{\operatorname{err}}
\newcommand{\opt}{\mathrm{opt}}
\newcommand{\poly}{\operatorname{poly}}
\newcommand{\Var}{\operatorname{Var}}
\renewcommand{\Re}{\operatorname{Re}}

\newcommand{\wh}{\widehat}

\newcommand{\ol}{\overline}

\newcommand{\cF}{\mathcal F}

\newcommand{\cD}{\mathcal D}

\newcommand{\pw}[1]{\lVert #1\rVert_{\Phi}}

\newcommand{\arxiv}[1]{\href{https://arxiv.org/abs/#1}{arXiv:#1}}
\newcommand{\smalltitle}[1]{\par\smallskip\noindent\textbf{#1}\enspace}

\newcommand{\Cancel}{\textsc{Cancel}}
\newcommand{\Boost}{\textsc{Boost}}
\newcommand{\Cert}{\textsc{Cert}}
\newcommand{\dpw}[1]{\lVert #1\rVert_{\Phi^*}}

\newcommand{\clip}{\operatorname{clip}}
\newcommand{\supp}{\operatorname{supp}}

\DeclareMathOperator{\KL}{KL}
\DeclareMathOperator{\conv}{conv}

\DeclareMathOperator{\arcosh}{arcosh}
\DeclareMathOperator{\Tr}{Tr}
\DeclareMathOperator{\GF}{GF}
\DeclareMathOperator{\Bernoulli}{Bernoulli}
\DeclareMathOperator{\pathop}{path}

\hypersetup{pdftitle={Subexponential-Time Agnostic Learning of Halfspace Compositions},
pdfauthor={Hossein Esfandiari and Mohammad Hajiaghayi},bookmarksnumbered=true}
\title{Subexponential-Time Agnostic Learning\\of Halfspace Compositions}
\author{Hossein Esfandiari\\Google Research\\\texttt{esfandiari@google.com}
	\and
Mohammad Hajiaghayi\\University of Maryland and Google Research \\\texttt{hajiagha@umd.edu}}
\date{}

\newenvironment{ulitem}{}{}
\begin{document}
\maketitle

\begin{abstract}
Can a learner compete with the best intersection of two halfspaces using only independent examples, when both the distribution on the Boolean cube and the labels are arbitrary? We give an improper agnostic learner in dimension $n$ with running time $2^{O(n/\log\log n)}$ for fixed accuracy and confidence. For any fixed $\beta\in(0,1)$, the same bound holds for De Morgan formulas with $n^{2-\beta}$ halfspace leaves, arbitrary Boolean functions of $n^{1-\beta}$ halfspaces, and decision trees of depth $n^{1-\beta}$ with halfspace tests, even at excess error as small as $2^{-n^{\beta/4}}$. At constant excess error, intersections and unions of $o(n^2/(\log\log n)^2)$ halfspaces admit subexponential-time learning.

The two algorithms use complex exponentials of real linear forms. One repeatedly subtracts examples that agree on a block of coordinates, preserving the usefulness of an unknown frequency. The other certifies small correlation with every such exponential under random labels, then turns the test into a classifier for arbitrary labels. For the fixed-power size and accuracy regime above, the second algorithm reduces both the sample count and the classifier length to $2^{O(n/(2^{(\log n)^\eta}\log\log n))}$ for every fixed $\eta\in(0,1)$, at the same training-time exponent.

The common parameter is the \emph{approximate phase weight}: the minimum sum of absolute coefficients in an approximation by these exponentials. We show that its population version gives the exact exchange rate between correlation with a comparator, beyond the approximation error, and correlation with a single frequency. We obtain upper and lower bounds on this weight for halfspace compositions, matching in the exponent for formulas in the stated size range at a fixed constant approximation error. We also give nearly matching sample bounds for weak prediction and certification at a prescribed correlation scale.
\end{abstract}

\section{Introduction}\label{sec:intro}\label{ph:main}\label{sec:setting}
The computational difficulty of a learning problem can change dramatically when we move from the realizable to the agnostic setting. Consider, for example, learning the intersection of two halfspaces. In the realizable setting, every positive example satisfies both underlying inequalities, and every negative example violates at least one of them. This structure can be exploited algorithmically. In the agnostic setting, however, no assumptions are made about how the labels are generated. The goal is instead to predict nearly as well as the best intersection of two halfspaces, even when no such intersection explains the data well.

How efficiently can we learn in the absence of this structural information? More broadly, can we develop learning algorithms that compete not only with intersections of halfspaces but also with substantially richer compositions of halfspaces, under arbitrary distributions and without any assumptions on their weights? These questions are the starting point of this paper.

Let $n$ be the dimension, and let $(X,Y)$ have an arbitrary distribution on $\{0,1\}^n\times\{-1,1\}$. Write $\err(h)=\Pr[h(X)\ne Y]$ for the error of a Boolean predictor, with signs as the two possible outputs. For a nonempty comparator class $\mathcal F$ define $\mathrm{opt}_{\mathcal F}=\min_{f\in\mathcal F}\err(f)$. The minimum exists because the domain is finite. For excess error $\eps\in(0,1/2]$ and failure probability $\delta\in(0,1)$, a learner must return a predictor whose error is at most $\mathrm{opt}_{\mathcal F}+\eps$ with probability at least $1-\delta$ over the independent examples and its internal randomness, using a sample bound independent of the data distribution. The learner is \emph{improper}, meaning that its predictor need not belong to $\mathcal F$.

A halfspace is a function $x\mapsto\sgn(w\cdot x-b)$ for an arbitrary real vector $w$ and threshold $b$. We assign sign $+1$ to zero. There is no margin condition, bound on precision, or assumption on how labels are generated. The algorithm receives independent labeled examples. In particular, it cannot request the label of a point of its choice.

In the realizable setting some comparator is correct almost surely. This restriction on labels matters for time bounds. For realizable labels, Alman, Patel and Servedio~\cite{ph:aps} learn Boolean functions of a fixed number of halfspaces on real inputs in time $2^{\sqrt n(\log n)^{O(1)}}$ at fixed accuracy and confidence. Lu~\cite{ph:lu} obtains a $2^{O(\sqrt n)}$ bound for two intersected halfspaces at fixed accuracy, confidence and coordinate bit length. In the agnostic model, polynomial regression gives an efficient learner for one halfspace under the uniform distribution on the cube~\cite{ph:kkms}. Here we permit both an arbitrary marginal on the cube and arbitrary labels. Our phase-based approach also accommodates a growing number of halfspace tests.

Our main learning theorem goes beyond the intersection of two halfspaces. A single learner competes with the best comparator in the union of the following families, without knowing which family or which size yields that comparator.

\paragraph{Main learning guarantee.}
The master theorem and the phase-weight bounds together give one uniform improper learner for the union of the following three classes: (i) De Morgan formulas with at most $n^{2-\beta}$ halfspace leaves; (ii) arbitrary Boolean functions of at most $n^{1-\beta}$ halfspaces; and (iii) binary decision trees of depth at most $n^{1-\beta}$ with halfspace tests. Fix $\beta,\xi\in(0,1)$ and take $n$ sufficiently large in terms of these constants. For every excess error
\[
  \eps\in[2^{-n^{\beta/4}},1/2]
\]
and confidence parameter $\delta\in(0,1)$, the learner has training time, prediction time and peak working memory at most
\[
  2^{O(n/\log\log n)}\operatorname{poly}(\log(2/\delta)),
\]
while the number of original examples and the total bit length of its stored classifier are each at most
\[
  2^{O(n/(2^{(\log_2 n)^\xi}\log\log n))}
  \operatorname{poly}(\log(2/\delta)).
\]
The constants may depend on $\beta,\xi$. Time is measured in bit operations and space in bits. We derive this guarantee from the master theorem and the representation estimates below; it is a summary of those results, not an additional independent theorem.

A De Morgan formula uses conjunction and disjunction, with negations moved to its leaves. A complemented halfspace is a halfspace on this finite domain after a small threshold shift. Thus the first class includes intersections and unions. The second class allows an arbitrary Boolean rule on its halfspace tests, while the third allows the tests to be chosen adaptively along a decision-tree path. The separate composition theorem below also covers threshold circuits.

The time bound is subexponential in $n$, even for formulas with far more than $n$ leaves or decision trees with exponentially many leaves. The full tradeoff between size and accuracy is given in Theorem~\ref{thm:compositions}. In particular, at constant excess error, we can learn intersections and unions of $o(n^2/(\log\log n)^2)$ halfspaces in time $2^{o(n)}$.

\paragraph{The source of the saving.}
Why do such different forms of composition admit the same learner? They share an approximation property: they can be approximated by linear combinations of complex exponentials of real linear forms with a small sum of absolute coefficients. We call the minimum such sum, for a given approximation error, the \emph{approximate phase weight}. Its population version, which measures the approximation error under the input marginal, determines exactly the worst-case loss in passing from comparator correlation, beyond the approximation error, to correlation with one exponential (Theorem~\ref{thm:intro-duality}).

Neither of the subexponential-time learners searches over lists of weights or computes a frequency. If two input vectors agree on a block of coordinates, their difference vanishes there. Multiplying the first exponential by the conjugate of the second evaluates the same frequency on that difference. The crucial question is what remains of the correlation when the vectors come from an arbitrary distribution. By analyzing the first representative stored at each block value, we show how to preserve the correlation of the same unknown frequency through successive elimination steps, with controlled loss.

A second use of differences gives the shorter sample and classifier description in the main learning guarantee above. By reusing a small set of original examples, we construct a test that can certify small correlation with an entire continuum of phases at once. The classifier retains the examples and the seed used to construct the test, rather than storing its intermediate lists. It reconstructs the test at prediction time. Thus the two algorithms offer different advantages: particularly fast prediction for the first, and a much smaller sample count and stored classifier for the second. Section~\ref{sec:resource} states both guarantees precisely.

The same approximation parameter gives quantitative structural and statistical results. For every fixed $\beta\in(0,1)$ and all sufficiently large $n$, the worst-case logarithm of the phase weight of formulas with at most $s\le n^{2-\beta}$ halfspace leaves, at approximation error $1/10$, is $\Theta_\beta(\sqrt{s}\log n)$. For Boolean functions of $k$ halfspaces and depth-$k$ threshold trees, the corresponding quantity is $\Theta(k\log(2n/k))$ when $k\le n/\log n$ (Theorem~\ref{thm:repr}). At the level of phase correlations, weak prediction with promise $2^{1-a}$ and target correlation $2^{-a}$ has worst-case sample complexity between order $n4^a$ and order $n4^a(a+\log n)$ at fixed failure probability in $(0,1/8]$. Certification at threshold $2^{-a}$ has the same sample-complexity scale; its lower bound applies for $n\ge48$.

\section{A common sufficient condition}\label{sec:resource}\label{sec:results}
We first formalize the approximation property that underlies the algorithms.

\label{sec:intro-duality}We take logarithms to base two, using $\ln$ for the natural logarithm. For a frequency $\theta\in\R^n$ and an integer vector $z$, define the \emph{phase}
\[
  \phi_\theta(z)=\exp(2\pi\mathrm i\,\theta\cdot z).
\]
This convention makes a phase multiplicative under addition of vectors. A finite representation of a real function $F$ on the cube has \emph{weight} at most $W$ if
\[
   F(x)=\sum_\nu c_\nu\phi_{\theta_\nu}(x),
   \qquad \sum_\nu |c_\nu|\le W.
\]
Here the coefficients may be complex and the second condition bounds their total absolute value. Bounds on weights add for sums and multiply for products, by concatenation and the identity $\phi_\theta\phi_{\theta'}=\phi_{\theta+\theta'}$.

For a real function $F$, let $\pw F$ be the least weight of a representation of $F$. For a comparator $f$, an approximation error $\eta$ and an input marginal $\mu$, define
\[
 W(f,\eta)=\min\{\pw F:\|f-F\|_\infty\le\eta\},
 \qquad
 W_\mu(f,\eta)=\min\{\pw F:\E_\mu|f-F|\le\eta\}.
\]
The minimum is attained. Indeed the frequencies can be taken modulo one, and the set of phase value vectors multiplied by unit complex scalars is compact. Its convex hull in a finite-dimensional real space is compact, contains zero, and consists of the vectors of weight at most one. Walsh characters span all functions on the cube, so finite weight always suffices.

The significance of the approximation weight is that it measures exactly the conversion from correlation with a comparator to correlation with a single phase. The following result also gives a dual formulation, which we use to obtain lower bounds on the weight. For a real function $u$ on the cube, write $\langle u,F\rangle=\sum_xu(x)F(x)$ and $\|u\|_1=\sum_x|u(x)|$. When $u$ is supported on $\supp\mu$, write $\|u/\mu\|_\infty=\max_{x\in\supp\mu}|u(x)|/\mu(x)$.

\begin{theorem}[Exact exchange rate; Theorem~\ref{thm:duality} and Corollary~\ref{cor:exchange}]\label{thm:intro-duality}
Let $n \ge 1$, $f : \{0, 1\}^n \to \{-1, 1\}$, $\eta \in [0, 1)$, and let $\mu$ be a probability distribution on $\{0, 1\}^n$. Write $\|u\|_{\Phi^*} = \sup_{\theta \in \mathbb{R}^n} |\langle u, \phi_\theta\rangle|$ for real functions $u$ on $\{0, 1\}^n$, $\supp \mu = \{x \in \{0, 1\}^n : \mu(x) > 0\}$, and $\|u/\mu\|_\infty = \max_{x \in \supp \mu} |u(x)|/\mu(x)$.
\begin{enumerate}[label=(\alph*)]
\item $W(f, \eta) = \max\{\langle u, f\rangle - \eta\|u\|_1 : u\text{ real},\; \|u\|_{\Phi^*} \le 1\}$, and $W(f, \eta) = \max_\mu W_\mu(f, \eta)$.
\item $W_\mu(f, \eta) = \max\{\langle u, f\rangle - \eta\|u/\mu\|_\infty : u\text{ real},\; \supp u \subseteq \supp \mu,\; \|u\|_{\Phi^*} \le 1\}$.
\item For every $r : \{0, 1\}^n \to [-1, 1]$ with $\mathbb{E}_\mu[rf] > \eta$,
\[
\sup_{\theta \in \mathbb{R}^n} |\mathbb{E}_\mu[r\,\phi_\theta]| \;\ge\; \frac{\mathbb{E}_\mu[rf] - \eta}{W_\mu(f, \eta)},
\]
and some such $r$ attains equality.
\end{enumerate}
\end{theorem}

Define
\[
 W_{\mathcal F}(\eps)=\sup_{f\in\mathcal F}W(f,\eps/8),
 \qquad
 a_{\mathcal F}(\eps)=\left\lceil\log_2\frac{16W_{\mathcal F}(\eps)}{\eps}\right\rceil .
\]
Write $W_{\mathcal F,\mu}(\eps)$ and $a_{\mathcal F,\mu}(\eps)$ for the corresponding quantities using $W_\mu$. This integer bounds the negative binary logarithm of the correlation magnitude needed below. An upper bound on $a_{\mathcal F,\mu}(\eps)$ suffices throughout, and $a_{\mathcal F}(\eps)$ is one such bound. The learner need not know the marginal or the approximating expansion. In contrast, the uniform weight controls comparator-to-phase transfer simultaneously over every fixed design.

For a positive integer $t$ let $H_t=\sum_{j=1}^t1/j$ be the harmonic sum. For cancellation take $t$ between one and $n$. For the alternative based on certificates, choose $\gamma\in(0,1)$, put $t'=\lfloor(\gamma/2)\log n\rfloor$, and choose $1\le\ell\le(\gamma/4)\log n$. The corresponding sum is $H'_\ell=\sum_{j<t'}1/(\ell+j+2)$. These harmonic sums record the tradeoff between table size and loss of correlation over successive stages.

\begin{theorem}[Master theorem]\label{thm:master}
Let $n \ge 1$, let $\mathcal{F}$ be any nonempty class of functions $\{0, 1\}^n \to \{-1, 1\}$, let $\varepsilon \in (0, 1/2]$ and $\delta \in (0, 1)$, and let $a \ge 1$ be an integer with $a \ge a_{\mathcal{F}, \mu}(\varepsilon)$ for the true marginal $\mu$; for instance $a = a_{\mathcal{F}}(\varepsilon)$ (since $a_{\mathcal{F}, \mu}(\varepsilon) \le a_{\mathcal{F}}(\varepsilon)$).
\begin{enumerate}[label=(\alph*)]
\item \emph{Cancellation.} For every integer $1 \le t \le n$ there is an agnostic learner for $\mathcal{F}$ with excess error $\varepsilon$ and confidence $1 - \delta$. Its samples, training time, peak memory and hypothesis length are at most
\[
2^{2\lceil n/H_t\rceil + O(2^t(a+2))} \poly(n, 1 + \log(1/\delta)),
\]
and its prediction time is at most $2^{O(2^t(a+2))}\poly(n)$. Consequently, if $a \le n^{1-\gamma}$ for a fixed $\gamma \in (0, 1)$, then for $n \ge \max\{4, n_0(\gamma)\}$ samples, training time, peak memory and hypothesis length are at most $2^{O(n/\log\log n)}\poly(1 + \log(1/\delta))$ and prediction time is at most $2^{a\, n^{o(1)}}$ (with a nonnegative $o(1)$ term independent of $\gamma$). If $a = o(n)$ (as a sequence $a(n) \ge 1$), every cost is at most $2^{o(n)}(1 + \log(1/\delta))^{O(1)}$ for all $n \ge 1$ (with a nonnegative $o(n)$ term depending on $a(n)$).
\item \emph{Sample reuse.} Suppose $a \le n^{1-\gamma}$ for a fixed $\gamma \in (0, 1)$ and $n \ge n_0(\gamma)$, and let $t' = \lfloor (\gamma/2)\log n\rfloor$. For every integer $1 \le \ell \le (\gamma/4)\log n$ there is an agnostic learner whose training time, peak memory and prediction time are at most $2^{O(n/H'_\ell)}\poly(1 + \log(1/\delta))$, and whose sample complexity and hypothesis length are at most $2^{O(n/(2^\ell H'_\ell))}\poly(1 + \log(1/\delta))$. Here $H'_\ell = \sum_{j < t'} 1/(\ell + j + 2) \ge \ln \frac{t' + \ell + 2}{\ell + 2}$. For $\ell = \lceil (\log n)^\eta\rceil$ with fixed $\eta \in (0, 1)$ and $n \ge \max\{4, n_0(\gamma, \eta)\}$, training time, peak memory and prediction time are at most $2^{O_\eta(n/\log\log n)}\poly(1 + \log(1/\delta))$ and sample complexity and hypothesis length are at most $2^{O_\eta(n/(2^{(\log n)^\eta}\log\log n))}\poly(1 + \log(1/\delta))$.
\end{enumerate}
Each learner is uniform (fixed log-cost RAM training and prediction programs independent of $n, a, t, \ell, \varepsilon, \delta, \mathcal{F}, \mathcal{D}, \gamma, \eta$, and the sequence $a(n)$), with deterministic resource bounds on every run, receiving only a self-delimiting binary encoding of $(n, a, t, \lceil\log(1/\delta)\rceil)$ in the main bound of~(a), $(n, a, \lceil\log(1/\delta)\rceil)$ in the consequences of~(a), and $(n, a, \ell, t', \lceil\log(1/\delta)\rceil)$ in~(b). All constants (including the $\poly(1 + \log(1/\delta))$ factors in the $\ell = \lceil(\log n)^\eta\rceil$ clause) are absolute except for the exponent constants $O_\eta(\cdot)$ in the final clause of~(b), which depend only on $\eta$.
\end{theorem}

The introductory learning guarantee follows by combining part~(b) with the representation estimates in the proof of Theorem~\ref{thm:compositions}: for the three classes and accuracy range stated above, we have $a_{\mathcal F}(\eps)\le n^{1-\beta/8}$ for sufficiently large $n$. Taking $\gamma=\beta/8$ and $\ell=\lceil(\log n)^\xi\rceil$ gives the asserted bounds.

To compare the two implementations in the fixed-power regime $a\le n^{1-\gamma}$, we specialize the parameters in the master theorem to $t=\lceil(\log n)^{1/2}\rceil$ and $\ell=\lceil(\log n)^\eta\rceil$. Table~\ref{tab:cost} shows the resulting bounds.

\begin{inlinetable}
\captionof{table}{Resource bounds from Theorem~\ref{thm:master} with $a\le n^{1-\gamma}$, fixed $\gamma,\eta\in(0,1)$ and fixed confidence.}
\label{tab:cost}\label{tab:resources}
\medskip
\small
\setlength{\tabcolsep}{4pt}
\renewcommand{\arraystretch}{1.25}
\begin{tabular*}{\linewidth}{@{\extracolsep{\fill}}lcc@{}}
\toprule
Resource & Cancellation & Learner using certificates\\
\midrule
Training time and peak memory & $2^{O(n/\log\log n)}$ & $2^{O(n/\log\log n)}$\\
Examples and classifier length & $2^{O(n/\log\log n)}$ & $2^{O(n/(2^{(\log n)^\eta}\log\log n))}$\\
Prediction time & $2^{a\,n^{o(1)}}$ & $2^{O(n/\log\log n)}$\\
\bottomrule
\end{tabular*}
\end{inlinetable}
\noindent
A classifier description includes all data and random choices needed after training. The parameters of the learning problem and the decoding algorithm are fixed for each bound. The cancellation algorithm evaluates its stored tables in time polynomial in their address lengths and the number of boosting steps. The certificate algorithm retains the original examples and seeds of its weak predictors and reconstructs the test when evaluating them. Its sample and classifier-length bounds give the corresponding sample and classifier-length guarantees stated in the introduction.

\paragraph{Reading the proof.}
Section~\ref{sec:prelim} specifies notation and the bit-complexity model. Section~\ref{sec:duality} establishes the exact approximation and correlation identities. Sections~\ref{sec:principle}, \ref{sec:master} and~\ref{sec:cancel} establish the first column. Section~\ref{sec:compositions} proves the representation bounds, including the larger size ranges at which cancellation alone gives subexponential time. Section~\ref{sec:cert} proves the certificate guarantee and its conversion to weak learning, which gives the second column through the same boosting algorithm. Section~\ref{sec:lower} gives lower bounds for the representation method, and Section~\ref{sec:stat} determines the statistical cost of the phase framework. Section~\ref{sec:limits} provides computational context and open questions. The appendices give the certificate counting argument, the hybrid reduction and a polynomial approximation for intersections and trees.

\section{Our Approach and Techniques}\label{sec:tech}\label{sec:techniques}
\subsection{From a classification error to a single frequency}
Consider a real score $S$ taking values in $[-1,1]$. We draw a sign $R$ of conditional mean $(Y-S(X))/2$ on a fresh example. The distribution of $X$ is unchanged. If a comparator has substantial positive correlation with this residual, then so does its approximant, up to the approximation error under the marginal of $X$. By the triangle inequality some phase in the representation must have large correlation in modulus, losing a factor at most the total weight. Thus small weight, even with an enormous number of terms, is useful. Theorem~\ref{thm:intro-duality} shows that this loss is exact. Later we also test the negative sign of the current score, which lets us convert a statement about residuals to an additive error guarantee.

Why can an arbitrary halfspace have small weight? On a finite cube, an integer score realizes its labels with magnitudes having $O(n\log n)$ bits. One interval of residues then detects its positive scores. The discrete Fourier coefficients of an interval have absolute sum logarithmic in the modulus, so exponentiating a score of this bit length costs only polynomial weight. An entire path of a decision tree is a product of outcome indicators. A formula can do better than multiplying over all its leaves. Its approximating polynomial only multiplies a small subset of them in each term. Applying this polynomial to the halfspace outputs works even when the tests are highly dependent.

For products of many halfspaces, we further exploit the fact that only a small number of joint magnitude patterns of the affine forms can occur on the cube. The composition theorem in Section~\ref{sec:compositions} bounds the weight of a product of $j$ halfspaces by $\Lambda(j)=2^{O(j\log(2n/j)+j\log\log n)}$ for $j\le n$. For a polynomial approximant of degree at most $n$, $p(y)=\sum_S c_S\prod_{i\in S}y_i$, the cost is at most $\sum_S|c_S|\Lambda(|S|)$. For intersections and trees, the polynomial can be taken in a fraction of failed tests along a path. Its powers are averages of products, which avoids paying for the number of products.

\subsection{Why the same hidden frequency survives}
Suppose the current integer vector is $Z$ and its current sign is $R'$. Select a block of coordinates and use its values as a key. Imagine first drawing a key from its original marginal and then drawing two independent examples conditional on that key. The product of the first signed phase and the complex conjugate of the second is a signed phase on their difference. Its conditional expectation is the squared modulus of the conditional mean. Averaging with the original key probabilities preserves at least the squared modulus of the original correlation. Sampling two examples independently and conditioning on a match would instead weight each key in proportion to the square of its probability. This change of measure can be severe.

We implement the desired averaging by drawing an ordinary example and looking up the first representative with the same key in a separate table. The first occurrence has the correct conditional law. Unseen keys cost at most twice their missing probability mass. The random table may rotate the correlation in the complex plane. A fourth-moment argument shows that, with sufficiently many table rows, its magnitude retains a constant fraction of the conditional second moment with constant probability (Theorem~\ref{thm:principle}). Both the squaring and the use of the magnitude are sharp in the sense of Proposition~\ref{prop:sharp}. The calculation is for a single unknown frequency held fixed through all stages. Previous tables may affect the entire current distribution, so the argument conditions on those tables before exposing any fresh examples. It gives a probability of success for each stage without a way of recognizing that success. Only the last predictor, after every coordinate has vanished, needs validation. Figure~\ref{fig:table-flow} shows one step.

\begin{center}
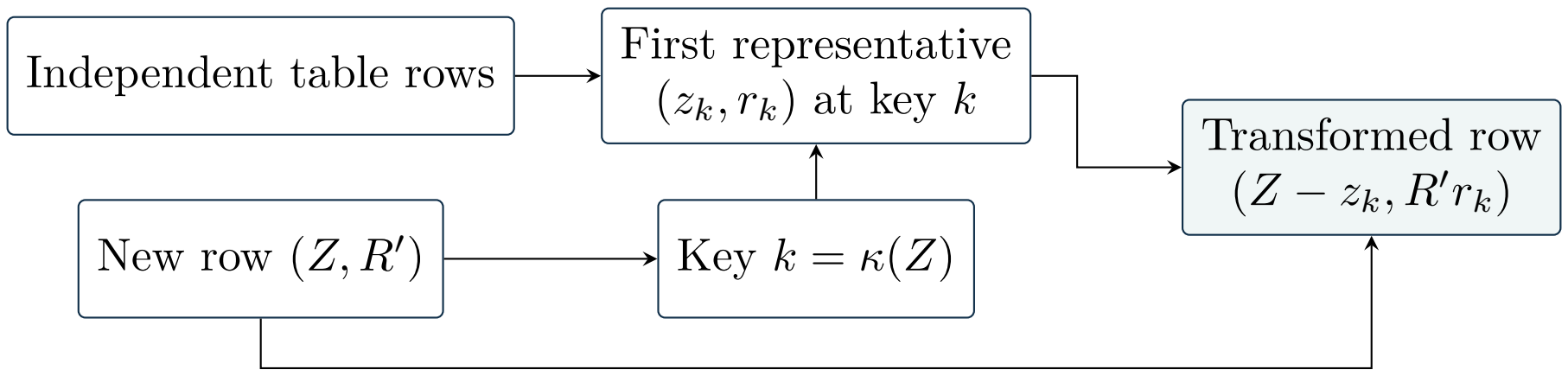

\begin{minipage}{.94\linewidth}
\centering
\begin{tikzpicture}[font=\small,>=stealth,box/.style={draw=ink,rounded corners=1.5pt,align=center,minimum height=9mm,inner sep=4pt}]
\node[box] (train) at (0,1.4) {Independent table rows};
\node[box] (new) at (0,0) {New row $(Z,R')$};
\node[box] (tab) at (4.25,1.4) {First representative\\$(z_k,r_k)$ at key $k$};
\node[box] (key) at (4.25,0) {Key $k=\kappa(Z)$};
\node[box,fill=sea!6] (next) at (8.5,.7) {Transformed row\\$(Z-z_k,R'r_k)$};
\draw[->] (train)--(tab);
\draw[->] (new)--(key);
\draw[->] (key)--(tab);
\draw[->] (tab.east)--++(.35,0)|-(next.west);
\draw[->] (new.south)--++(0,-.38)-|(next.south);
\end{tikzpicture}
\captionof{figure}{Only the key of the new row determines which representative to use (on a miss, the default is the key padded with zeros and sign $+1$). Conditioning on earlier tables fixes both incoming distributions. The row on the lower path is independent of the rows used to fill the current table.}\label{fig:table-flow}
\end{minipage}
\end{center}

\paragraph{Why block lengths decrease.}
After $j$ subtractions an unrestricted coordinate may take exponentially many values in $j$. A key of a fixed bit length thus describes fewer coordinates at later stages. Eliminating roughly the reciprocal of $j+1$ times the available bit budget balances the tables. Summing the block sizes gives the harmonic sum $H_t$ in the time bound. Squaring the correlation in every round roughly doubles its negative logarithm. When $a$ is smaller than $n$ by a fixed power, the budget allows order $\log n$ rounds, explaining the $\log\log n$ saving.

\subsection{Reusing examples without assuming new independence}
The second learner starts with a deterministic implication for an arbitrary signed sample. Form an initial list of tuples from the sample. Then group by a block, discard small groups, hash the remaining slots into bins, and take every ordered pair within a bin. For each frequency the sum over such pairs is the squared modulus of the sum over the bin. Consequently a large empirical correlation forces a large final statistic for every choice of the hash seeds, provided the procedure completes.

The converse is probabilistic and used only under a null distribution. Fix the input rows and give them independent fair labels. The labels in the lists are now highly dependent, since each original row can occur in many tuples. To show that the statistic is usually small we distinguish two events in the ancestry of a final term. A repeated initial tuple is controlled by counting how many descendants a slot can have. For distinct tuples, the original row indices can still repeat. A product of random signs has zero expectation unless every row occurs evenly, and a counting argument bounds those configurations. The analysis relies on all binning decisions being independent of label values.

\paragraph{From a test to a classifier.}
To see why this helps with arbitrary labels, compare two batches with identical input marginals. In the first all labels are independent fair signs. In the second they are residual signs. If some phase correlates with the residual, the test distinguishes the batches. Replace one label at a time, as in Kothari and Livni~\cite{ph:kl}. At some position the test must respond to the true sign. By fixing the other rows, we obtain a predictor described by a batch of examples and a short instruction. Evaluating this predictor may require rebuilding the lists, which explains the difference between storage and prediction time.

If the certificate reads $m$ rows, the hybrid argument yields a predictor with correlation at least $1/(4m)$ with the residual, using $O(m^2\log(m/\eta))$ original examples for failure budget $\eta$. Boosting with the clipped update of Section~\ref{sec:master} uses $O(m^2)$ steps, and each weak predictor can be described by $m-1$ rows and a short seed. Thus the total sample count is $O(m^4\log(m/\delta))$, and the stored length is $O(m^2)$ times the length of one weak predictor. The parameter choices in Section~\ref{sec:certparams} keep the original sample count and the total stored description length at $2^{O(n/(2^\ell H'_\ell))}$, while constructing and evaluating a test costs $2^{O(n/H'_\ell)}$.

\subsection{How sharp is the representation bound?}
The upper bounds on phase weight explain which compositions admit the common learner. The dual characterization also lets us bound the required weight from below. For the halfspace comparing two binary integers, every phase factors into a function of the first integer times a function of the second. A witness constructed from the kernel of the discrete Hilbert transform has bounded correlation with all such products but large correlation with the comparison. Taking products of these witnesses and lifting approximate-degree witnesses gives the bounds for trees, formulas, intersections and majorities. The upper and lower bounds are expressed in the same approximation norm, which gives the matching formula estimates in Theorem~\ref{thm:repr}.

\paragraph{The number of examples needed for phase correlations.}
The representation parameter also governs the statistical cost of the two basic tasks. Uniform estimation over all phases leads to both a certificate test and a weak learner. The lower bounds in Section~\ref{sec:stat} show that the resulting sample scale is necessary in the worst case for these tasks. We also describe a direct correlation-maximization construction over a finite family of discretized, clipped phase expansions, separately from the two subexponential-time implementations. This makes the representation parameter a common basis for comparing the statistical and computational questions.

\section{Related work}\label{sec:related}
\paragraph{The comparator and the marginal.}
The agnostic formulation of Kearns, Schapire and Sellie~\cite{ph:kss} separates the guarantee from any assumption that a target generates the labels. Kalai, Klivans, Mansour and Servedio~\cite[Theorems 1 and 5]{ph:kkms} use low-degree polynomial approximation and regression to learn a halfspace on the uniform cube and under other specified marginals. Their analysis also gives a distribution-free learner for disjunctions. De, Mossel, Nadimpalli and Neeman~\cite{ph:dmnn} study proper agnostic learning on the uniform cube, distinguishing membership queries from random examples. Our predictor may lie outside the comparator class. The approximation here bounds the sum of absolute coefficients in an expansion into phases, and the two subexponential-time learners never enumerate the expansion. The large threshold degree of some intersections of two halfspaces~\cite{ph:sherstov2hs} and the large approximate degree of some halfspaces~\cite{ph:hardest} motivate this departure from low-degree sign representations~\cite{ph:kos} and low-degree polynomial regression.

\paragraph{Distribution-free learning of several halfspaces.}
For $k$ halfspaces on real inputs, the realizable learner of Alman, Patel and Servedio~\cite[Theorem 1]{ph:aps} has dimension dependence $2^{\sqrt n(\log n)^{O(k)}}$. For intersections of two halfspaces, Lu~\cite{ph:lu} proves a time--sample tradeoff on rational inputs. With fixed accuracy, confidence and bit length, one endpoint gives the square-root exponent and another gives polynomial samples and storage in time $2^{O(n/\log n)}$. Both comparisons concern realizable labels. Our methods exploit the discreteness of the cube and allow every conditional distribution of the label, including distributions with different error rates at different points.

\paragraph{Elimination and agnostic boosting.}
Blum, Kalai and Wasserman~\cite{ph:bkw} use matching blocks to eliminate coordinates in the parity problem. Kalai, Mansour and Verbin~\cite{ph:kmv} obtain agnostic parity learning under arbitrary distributions and develop a general boosting framework. Thus the use of matching in the presence of arbitrary labels already has a precedent. Here phases have arbitrary real frequencies, differences take place over the integers, and the number of possible coordinate values grows at successive steps. The proof isolates the conditional expectation for the first representative, the cost of missing keys and the resulting nonuniform choice of block lengths. The clipped update and the extra test of the current sign use Feldman's distribution-specific agnostic boosting argument~\cite[Theorem 3.1]{ph:feldman}. We give the details to track the description of each accepted predictor and the independent examples used at each call.

\paragraph{Refutation and prediction.}
Kothari and Livni~\cite[Algorithm 1]{ph:kl} derive weak hypotheses by replacing labels in the input of a refutation algorithm. Their Lemma~6 gives a cubic dependence on the number of rows in a refutation instance, with an inverse-square accuracy factor. We combine their hybrid reduction with the common boosting procedure and track the number of original samples and the stored bit length in Table~\ref{tab:cost}. We use the hybrid reduction with a test that certifies a simultaneous bound on a continuum of correlations. Kothari, Lin and Manohar~\cite{ph:klm} study refutation of binary linear systems for an arbitrary fixed matrix with random right-hand sides. The fixed design and random signs play analogous roles here. Our soundness inequality concerns integer differences and all real frequencies. Forming sums of examples to amplify a sample goes back to Lyubashevsky~\cite{ph:lyub}; related few-sample methods~\cite{ph:lv} exploit uniform inputs. Here the reuse analysis controls the dependencies among repeated rows for an arbitrary fixed design.

\paragraph{Lower bounds and their scope.}
Klivans and Sherstov~\cite{ph:ks} give conditional hardness for polynomial-time probably approximately correct (PAC) learning of intersections of polynomially many halfspaces. Ding and Gu~\cite{ph:dg} consider membership queries together with descriptions of the input distributions. Diakonikolas, Kane and Ren~\cite{ph:dkr} study the Gaussian marginal in agnostic halfspace learning. These results address different time scales, access models or domains. Our own representation bounds use Hilbert's inequality as well as approximate degree and discrepancy, through Sherstov's pattern matrix method~\cite{ph:pattern}, to quantify the phase weight of approximants.

\section{Preliminaries}\label{sec:prelim}

We fix the conventions and bit-cost model used in the algorithmic analysis.

\subsection{Notation}
We write $\log$ for $\log_2$ and $\ln$ for the natural logarithm, and $[n]=\{1,\dots,n\}$. The unit circle is $\TT=\{z\in\CC:|z|=1\}$, and $H_t=\sum_{j=1}^t1/j$ satisfies $\ln(t+1)\le H_t\le1+\ln t$. For $\theta\in\R^n$ and $z\in\Z^n$, $\phi_\theta(z)=\exp(2\pi\mathrm i\langle\theta,z\rangle)$. Then $\phi_\theta\phi_\psi=\phi_{\theta+\psi}$, $\ol{\phi_\theta}=\phi_{-\theta}$, and $\phi_\theta(z-z')=\phi_\theta(z)\ol{\phi_\theta(z')}$. On $\{0,1\}^n$, $\phi_\theta$ depends only on $\theta$ modulo $\Z^n$. Labels are signs and $\sgn(0)=1$. A \emph{halfspace} is $h(x)=\sgn(w\cdot x-b)$ with arbitrary $w\in\R^n$ and $b\in\R$. Its \emph{outcome indicators} are $\one[h=1]$ and $\one[h=-1]$. For real functions $u,F$ on $\{0,1\}^n$ we write $\langle u,F\rangle=\sum_xu(x)F(x)$ and $\|u\|_1=\sum_x|u(x)|$. The pairing $\langle u,F\rangle$ is extended to complex $F$ by the same formula.

\subsection{Agnostic learning and resources}\label{sec:resources}
For a distribution $\cD$ of $(X, Y)$ on $\{0, 1\}^n \times \{-1, 1\}$ and $h : \{0, 1\}^n \to \{-1, 1\}$,
\begin{equation}\label{eq:errcorr}
\err(h) = \tfrac{1}{2}\bigl(1 - \E[Y h(X)]\bigr),
\end{equation}
so for any nonempty class $\cF$, excess error $\eps$ is excess correlation $2\eps$. \emph{Samples} are independent draws from $\cD$; fair coins are free with respect to sample complexity. \emph{Training time} counts bit operations, on a multitape Turing machine or, equivalently up to polynomial factors, on a log-cost RAM (including the sizes of the training and prediction programs and the input parameter string). \emph{Peak memory} is the largest number of bits stored during training (including program sizes, input parameters, work memory, emitted output bits and active loop counters). \emph{Hypothesis length} is the number of bits of the output, including the evaluator program description and all stored examples, tables and coins. Hypotheses never call the sample or coin oracle. \emph{Prediction time} counts bit operations of a log-cost RAM that holds the hypothesis and evaluates it on a given input (including the evaluator program size); an access to an address of $\ell$ bits costs $O(\ell)$. The sample and coin oracles consume their streams in order; a draw is not undone by a timed-out computation. All loops have deterministic caps evaluated upon entry, so every resource bound below holds on every run, including unsuccessful ones and runs whose promises fail.

Two probabilistic experiments appear. In the \emph{agnostic experiment}, examples are i.i.d.\ from an arbitrary $\cD$; all learning guarantees are in this experiment. In the \emph{random-label experiment}, the $m$ rows $x_1, \dots, x_m \in \{0, 1\}^n$ are arbitrary (possibly repeated) and the signs are independent and fair. It is used only to analyze certificates (Sections~\ref{sec:stat} and~\ref{sec:cert}), and no learning guarantee is claimed in it.

\begin{lemma}[Hoeffding~\cite{ph:hoeffding}]\label{lem:hoeffding}
For every integer $m \ge 1$ and real $\tau \ge 0$, if $V_1, \dots, V_m$ are independent random variables with values in $[-1, 1]$ and $\bar{V} = \frac{1}{m}\sum_{i=1}^m V_i$, then $\Pr[|\bar{V} - \mathbb{E}\bar{V}| \ge \tau] \le 2 e^{-m\tau^2/2}$. For independent complex random variables $V_i$ with $|V_i| \le 1$, applying this to real and imaginary parts gives $\Pr[|\bar{V} - \mathbb{E}\bar{V}| \ge \tau] \le 4 e^{-m\tau^2/4}$.
\end{lemma}

\smalltitle{Exact randomization.}
If $u\in[-1,1]$ is a dyadic rational with $b$ bits after the binary point, a sign $R$ with $\E R=u$ is produced exactly from $b+1$ fair coins: set $R=1$ iff the dyadic number formed by the coins is less than $(1+u)/2$.

\section{Phase representations and duality}\label{sec:duality}

A phase expansion can have many terms. The quantity that controls learning is the sum of their absolute coefficients. We first collect the rules for computing this sum, then show why the best possible approximation with a given budget determines the correlation guarantee.

\subsection{Phase weight}
\begingroup\sloppy
\begin{definition}[Phase weight]\label{def:pw}
For $F : \{0, 1\}^n \to \mathbb{C}$ let $\|F\|_\Phi = \inf\{\sum_\nu |c_\nu| : F = \sum_\nu c_\nu \phi_{\theta_\nu}\text{ on }\{0, 1\}^n\}$, over finite expansions with complex coefficients and real frequencies.
\end{definition}
\endgroup

\begin{lemma}[Basic properties]\label{lem:pwbasic}
\begin{enumerate}[label=(\alph*)]
\item $\|F\|_\infty \le \|F\|_\Phi \le 2^{n/2}\|F\|_2$, where $\|F\|_2^2 = 2^{-n}\sum_x |F(x)|^2$.
\item $\|\cdot\|_\Phi$ is a norm on functions $\{0, 1\}^n \to \mathbb{C}$, with $\|\overline{F}\|_\Phi = \|F\|_\Phi$ and $\|FG\|_\Phi \le \|F\|_\Phi \|G\|_\Phi$.
\item $\|x_i\|_\Phi \le 1$ and $\|1 - x_i\|_\Phi \le 1$, so the indicator of any conjunction of literals has phase weight at most one.
\item For real $F$, the infimum may be restricted to real-valued finite combinations $F = \sum_\nu \Re(c_\nu \phi_{\theta_\nu})$ without changing it, and it is attained.
\end{enumerate}
\end{lemma}
\begin{proof}
(a) Phases have modulus one. Conversely, $(-1)^{\sum_{i \in S} x_i} = \phi_{\mathbf{1}_S/2}(x)$, so the Walsh expansion, Cauchy--Schwarz and Parseval give the upper bound. (b) Multiply expansions, and use $\overline{\phi_\theta} = \phi_{-\theta}$. (c) $x_i = (1 - \phi_{e_i/2}(x))/2$ and $1 - x_i = (1 + \phi_{e_i/2}(x))/2$. (d) If $F$ is real, then $F = \frac{1}{2}(F + \overline{F})$, which averages an expansion with its conjugate. For attainment, consider the set of vectors $(\zeta \phi_\theta(x))_x$ with $|\zeta| = 1$ and $\theta \in [0, 1)^n$. It is compact, so its convex hull is compact (Carath\'eodory), and the closed $\Phi$-ball of radius $w$ is $w$ times this hull.
\end{proof}

\subsection{The duality theorem}

\begin{definition}[Approximate phase weight]\label{def:apw}
For $f : \{0, 1\}^n \to \{-1, 1\}$, $\eta \ge 0$ and a distribution $\mu$ on $\{0, 1\}^n$, let
\[
W(f, \eta) = \min\{\|F\|_\Phi : \|f - F\|_\infty \le \eta\}, \qquad
W_\mu(f, \eta) = \min\{\|F\|_\Phi : \mathbb{E}_\mu|f - F| \le \eta\}.
\]
For a class $\mathcal{F}$ and $\varepsilon \in (0, 1/2]$ let $W_{\mathcal{F}}(\varepsilon) = \sup_{f \in \mathcal{F}} W(f, \varepsilon/8)$ and $W_{\mathcal{F}, \mu}(\varepsilon) = \sup_{f \in \mathcal{F}} W_\mu(f, \varepsilon/8)$. Let $a_{\mathcal{F}}(\varepsilon) = \lceil \log(16 W_{\mathcal{F}}(\varepsilon)/\varepsilon)\rceil$ and $a_{\mathcal{F}, \mu}(\varepsilon) = \lceil \log(16 W_{\mathcal{F}, \mu}(\varepsilon)/\varepsilon)\rceil$.
\end{definition}

The same definitions of $W(f,\eta)$ and $W_\mu(f,\eta)$ are used for real-valued $f$. The minima exist by Lemma~\ref{lem:pwbasic}. In both definitions $F$ may be taken real: replacing $F$ by $\Re F$ keeps the constraint and does not increase the phase weight. Also $W_\mu\le W$. For sign-valued $f$, $1-\eta\le W_\mu(f,\eta)\le W(f,\eta)\le2^{n/2}$, and for nonempty $\cF$, $a_\cF(\eps)\ge\log(1/\eps)+3$. The \emph{dual norm} of a real function $u$ on $\{0,1\}^n$ is
\[
 \dpw u=\sup_{\theta\in\R^n}|\langle u,\phi_\theta\rangle|.
\]
It is the norm dual to $\pw\cdot$ on real functions: $\sup\{\langle u,F\rangle:F\text{ real},\ \pw F\le1\}=\dpw u$. One inequality holds because $\langle u,F\rangle=\Re\sum_\nu c_\nu\langle u,\phi_{\theta_\nu}\rangle$. For the other, take $F=\Re(\zeta\phi_\theta)$ with $|\zeta|=1$.

\begin{theorem}[Duality]\label{thm:duality}
Let $f : \{0, 1\}^n \to \{-1, 1\}$, $\eta \in [0, 1)$, and let $\mu$ be a distribution on $\{0, 1\}^n$.
\begin{enumerate}[label=(\alph*)]
\item $W(f, \eta) = \max\{\langle u, f\rangle - \eta\|u\|_1 : u\text{ real},\; \|u\|_{\Phi^*} \le 1\}$.
\item $W_\mu(f, \eta) = \max\{\langle u, f\rangle - \eta\|u/\mu\|_\infty : u\text{ real},\; \supp u \subseteq \supp \mu,\; \|u\|_{\Phi^*} \le 1\}$, where $\|u/\mu\|_\infty = \max_{x \in \supp\mu} |u(x)|/\mu(x)$. Equivalently, writing $u = \mu r$, $W_\mu(f, \eta) = \max\{\mathbb{E}_\mu[rf] - \eta \max_{\supp\mu} |r| : r\text{ real},\; \sup_\theta |\mathbb{E}_\mu[r\phi_\theta]| \le 1\}$.
\item $W(f, \eta) = \max_\mu W_\mu(f, \eta)$.
\end{enumerate}
\end{theorem}

\begin{proof}
(a) \emph{Weak duality.} If $\|f - F\|_\infty \le \eta$ with $F$ real and $\|u\|_{\Phi^*} \le 1$, then $\|F\|_\Phi \ge \langle u, F\rangle \ge \langle u, f\rangle - \eta\|u\|_1$.

\emph{Strong duality.} Let $w = W(f, \eta) > 0$. The open convex set $\{F : \|F\|_\Phi < w\}$ is disjoint from the compact convex set $\{F : \|F - f\|_\infty \le \eta\}$, both in the space of real functions. By the separating hyperplane theorem there is a real $u \ne 0$ with $\langle u, F\rangle \le \langle u, G\rangle$ for all $F$ in the first set and $G$ in the second. The supremum of the left side is $w\|u\|_{\Phi^*}$. The minimum of the right side is $\langle u, f\rangle - \eta\|u\|_1$. Normalizing $\|u\|_{\Phi^*} = 1$, which is possible since phases span the space, gives a dual point of value at least $w$. The maximum is attained because the dual unit ball is compact.

(b) The same argument applies with the closed convex set $\{G : \mathbb{E}_\mu|G - f| \le \eta\}$, which is unbounded when $\supp\mu \ne \{0, 1\}^n$. If $u(x) \ne 0$ for some $x \notin \supp\mu$, then $\inf_G \langle u, G\rangle = -\infty$, so a separating $u$ vanishes off $\supp\mu$. For such $u$, $\min_G \langle u, G\rangle = \langle u, f\rangle - \eta\|u/\mu\|_\infty$, since the dual of the weighted norm $G \mapsto \sum_x \mu(x)|G(x)|$ on $\supp\mu$ is $u \mapsto \|u/\mu\|_\infty$. Weak duality is the same computation. With $u = \mu r$ we have $\langle u, f\rangle = \mathbb{E}_\mu[rf]$, $\|u/\mu\|_\infty = \max_{\supp\mu} |r|$ and $\|u\|_{\Phi^*} = \sup_\theta |\mathbb{E}_\mu[r\phi_\theta]|$.

(c) $W_\mu \le W$ because the uniform constraint implies the average one. Conversely, let $u$ attain (a), set $\mu = |u|/\|u\|_1$ and $r = \|u\|_1 \sgn u$. Then $\mathbb{E}_\mu[rf] = \langle u, f\rangle$, $\max |r| = \|u\|_1$, and $\sup_\theta |\mathbb{E}_\mu[r\phi_\theta]| = \|u\|_{\Phi^*} \le 1$, so (b) gives $W_\mu(f, \eta) \ge W(f, \eta)$.
\end{proof}

\smalltitle{Two different penalties.}
The uniform version charges a dual vector its $\ell_1$-norm, and the population version charges $\|u/\mu\|_\infty$. The second is never smaller, since $\|u\|_1=\sum_x\mu(x)\,|u(x)|/\mu(x)\le\|u/\mu\|_\infty$ for $u$ supported on $\supp\mu$, which is consistent with $W_\mu\le W$. Formula~(a) is not a dual formula for $W_\mu$.

\subsection{The exchange rate}

The primal half of the exchange rate is elementary, and it is the form in which both learners and the statistical learner of Section~\ref{sec:stat} use phase weight.

\begin{lemma}[Population transfer]\label{lem:transfer}
Let $(X, R)$ have any law with $X \sim \mu$ and $R \in [-1, 1]$. Let $F = \sum_\nu c_\nu \phi_{\theta_\nu}$ be a finite expansion with $\sum_\nu |c_\nu| = w$, and suppose $\mathbb{E}_\mu|f - F| \le \eta$. Then
\[
\mathbb{E}[R\,\Re F(X)] \ge \mathbb{E}[R f(X)] - \eta \qquad\text{and}\qquad w\sup_\theta |\mathbb{E}[R\phi_\theta(X)]| \ge \mathbb{E}[R f(X)] - \eta.
\]
\end{lemma}
\begin{proof}
$|\mathbb{E}[R(f - \Re F)(X)]| \le \mathbb{E}_\mu|f - \Re F| \le \mathbb{E}_\mu|f - F| \le \eta$, because $f$ is real. And $\mathbb{E}[R\,\Re F(X)] = \Re \sum_\nu c_\nu \mathbb{E}[R\phi_{\theta_\nu}(X)] \le w \sup_\theta |\mathbb{E}[R\phi_\theta(X)]|$.
\end{proof}

\begin{corollary}[Exact exchange rate]\label{cor:exchange}
Let $f, \eta, \mu$ be as above.
\begin{enumerate}[label=(\alph*)]
\item For every $r : \{0, 1\}^n \to [-1, 1]$ with $\mathbb{E}_\mu[rf] > \eta$,
\[
\sup_\theta |\mathbb{E}_\mu[r\phi_\theta]| \;\ge\; \frac{\mathbb{E}_\mu[rf] - \eta}{W_\mu(f, \eta)}.
\]
\item There is $r^* : \{0, 1\}^n \to [-1, 1]$ with $\mathbb{E}_\mu[r^* f] > \eta$ for which equality holds.
\end{enumerate}
\end{corollary}
\begin{proof}
(a) Let $X \sim \mu$ and $\mathbb{E}[R \mid X] = r(X)$, and let $F$ attain $W_\mu(f, \eta)$ with an expansion of weight $W_\mu(f, \eta)$ (Lemma~\ref{lem:pwbasic}(d)). By Lemma~\ref{lem:transfer}, $W_\mu(f, \eta)\sup_\theta |\mathbb{E}_\mu[r\phi_\theta]| \ge \mathbb{E}_\mu[rf] - \eta$.

(b) Let $r_0$ attain Theorem~\ref{thm:duality}(b). Its constraint is tight, since otherwise scaling $r_0$ up would increase the value. Put $r^* = r_0 / \max|r_0|$. Then $\mathbb{E}_\mu[r^* f] - \eta = W_\mu / \max|r_0| > 0$ and $\sup_\theta |\mathbb{E}_\mu[r^*\phi_\theta]| = 1/\max|r_0|$.
\end{proof}

\smalltitle{Interpretation.}
Let $X\sim\mu$ and let the labels satisfy $\E[Y\mid X]=r(X)$. Corollary~\ref{cor:exchange}(a) says that whenever $f$ has correlation $\E[Yf(X)]>\eta$, some phase correlates with the labels at rate at least $1/W_\mu(f,\eta)$ per unit of excess correlation. By part~(b), the rate cannot be improved on the agnostic instance $(\mu,r^*)$, on which every phase correlates with the labels at most $(\E[Yf]-\eta)/W_\mu(f,\eta)$. Hence any learner whose analysis passes from comparator correlation to phase correlation, as both of ours do, must detect phase correlations at scale $\Theta(\eps/W_{\cF,\mu}(\eps))$. This is the precise sense in which $a_{\cF,\mu}(\eps)$ governs the framework. A population learner needs only an upper bound on $a_{\cF,\mu}(\eps)$ for the true marginal. A statement that must hold for every marginal simultaneously, such as a certificate over an arbitrary design, needs the uniform quantity, because $\max_\mu W_\mu=W$ by Theorem~\ref{thm:duality}(c).

\section{The correlation cancellation principle}\label{sec:principle}

The next identity describes a single table, conditional on all earlier randomness. It applies to the signed phase at the current stage even if earlier transformations have changed the distribution of the rows. Fix a phase that correlates with the labels. Our task is to show that the same phase remains useful after a block of coordinates is removed. Only the identity $\chi(z-z')=\chi(z)\ol{\chi(z')}$ matters for this step, so we work with a character $\chi$ of a countable abelian group $\Gamma$. In both algorithms, $\Gamma=\Z^n$ and $\chi=\phi_\theta$.

\begin{definition}[Keyed elimination]\label{def:elim}
Let $\Gamma$ be a countable abelian group and $\chi : \Gamma \to \mathbb{T}$ a character, so that $\chi(z - z') = \chi(z)\overline{\chi(z')}$. Let $\kappa : \Gamma \to \mathcal{K}$ be a \emph{key map} into a countable set, and $\pi : \mathcal{K} \to \Gamma$ a \emph{default map}. A \emph{table} is a family $\tau = (z_k, r_k)_{k \in \mathcal{K}}$ with $z_k \in \Gamma$ and $r_k \in \mathbb{T}$. Its \emph{elimination step} is $E_\tau(z, r) = (z - z_{\kappa(z)},\; r\,\overline{r_{\kappa(z)}})$. Given samples $(Z_1, R_1), \dots, (Z_M, R_M)$, the \emph{first-representative table} sets $(z_k, r_k) = (Z_i, R_i)$ for the least $i$ with $\kappa(Z_i) = k$, and $(z_k, r_k) = (\pi(k), 1)$ if there is none.
\end{definition}

In our applications $\kappa(z)$ is the restriction of $z$ to a block of coordinates, and $\pi(k)$ pads $k$ with zeros. Then $z-z_{\kappa(z)}$ vanishes on the block. Labels will be signs, so $\ol r=r$. Figure~\ref{fig:table-flow} illustrates why the table must be separate from the row being transformed.

\subsection{The conditional second moment}
Fix a law $\cD$ of $(Z, R)$ on $\Gamma \times \TT$ and write
\[
C = \E[R\chi(Z)], \qquad p_k = \Pr[\kappa(Z) = k], \qquad m_k = \E[R\chi(Z) \mid \kappa(Z) = k] \quad (m_k = 0\text{ if }p_k = 0),
\]
\[
S = \sum_k p_k |m_k|^2.
\]
Thus $C = \sum_k p_k m_k$, and $S \ge |C|^2$ by Jensen's inequality. We call $S$ the \emph{conditional second moment}.

\begin{lemma}[Pairing identity]\label{lem:pairing}
\begin{enumerate}[label=(\alph*)]
\item For every finite family $(z_\sigma, y_\sigma)_{\sigma \in G}$ in $\Gamma \times \{\pm 1\}$,
\[
\sum_{\sigma, \sigma' \in G} y_\sigma y_{\sigma'} \chi(z_\sigma - z_{\sigma'}) = \Bigl|\sum_{\sigma \in G} y_\sigma \chi(z_\sigma)\Bigr|^2 \ge 0.
\]
Hence, for $N \ge 1$ finite groups $G_1, \dots, G_N$ (not necessarily disjoint) with sums $\zeta_i = \sum_{\sigma \in G_i} y_\sigma \chi(z_\sigma)$, the ordered pairs within groups contribute $\sum_i |\zeta_i|^2 \ge |\sum_i \zeta_i|^2 / N$.
\item For any key $k \in \mathcal{K}$ with $p_k > 0$, if, given $\kappa(Z) = \kappa(Z') = k$, the pairs $(Z, R)$ and $(Z', R')$ are independent with the conditional law of $\mathcal{D}$ given $\kappa = k$, then $\mathbb{E}[R\overline{R'}\chi(Z - Z') \mid k] = |m_k|^2$. When this holds for every $k \in \mathcal{K}$ with $p_k > 0$, weighting key $k$ by $p_k$ (with $p_k = 0$ terms contributing $0$) and summing over $k \in \mathcal{K}$ gives $S$.
\end{enumerate}
\end{lemma}
\begin{proof}
(a) Expand the square, using $\chi(z - z') = \chi(z)\overline{\chi(z')}$; the inequality is Cauchy--Schwarz. (b) The expectation factors as $m_k \overline{m_k}$.
\end{proof}

Both learners exploit this identity by pairing within key classes. Representatives recover $S$ in the real part of the expectation up to the cost of unseen keys (Theorem~\ref{thm:principle}). All pairs inside hash bins give a deterministic sum-of-squares identity, which is the source of deterministic soundness in Section~\ref{sec:cert}. Neither requires the character to be known.

\subsection{Representative cancellation}

For a fixed table $\tau$, let $\cD_\tau$ be the law of $E_\tau(Z, R)$ with $(Z, R) \sim \cD$, and let $C_\tau = \E_{\cD_\tau}[R'\chi(Z')]$.

\begin{theorem}[Representative cancellation]\label{thm:principle}
Let $M \in \mathbb{N}$ (with the convention $0^0 = 1$), let $\tau$ be the first-representative table built from $M$ independent samples of $\mathcal{D}$ (equipping $\Gamma$ with the discrete $\sigma$-algebra and $\mathbb{T}$ with the Borel $\sigma$-algebra), put $\rho_k = r_k\chi(z_k) \in \mathbb{T}$, and let
\[
\zeta_M = \sum_k p_k (1 - p_k)^M.
\]
\begin{enumerate}[label=(\alph*)]
\item \emph{Representation.} $C_\tau = \sum_k p_k m_k \overline{\rho_k}$.
\item \emph{Conditional law and independence.} Conditional on any sequence of keys $\kappa(Z_1), \dots, \kappa(Z_M)$ occurring with positive probability, the representatives of the keys that occur are independent, and the representative of key $k$ has the conditional law of $(Z, R)$ given $\kappa(Z) = k$.
\item \emph{Decomposition.} For any sequence of keys $\kappa(Z_1), \dots, \kappa(Z_M)$, let $\mathcal{P}$ be the set of keys that occur and $G = \sum_{k \notin \mathcal{P}} p_k$ the unseen mass. Then $C_\tau = A + B + X$, where
\[
A = \sum_{k \in \mathcal{P}} p_k |m_k|^2, \qquad B = \sum_{k \notin \mathcal{P}} p_k m_k \overline{\chi(\pi(k))}, \qquad X = \sum_{k \in \mathcal{P}} \xi_k, \quad \xi_k = p_k m_k (\overline{\rho_k} - \overline{m_k}).
\]
Here $A \ge S - G$ is real, $|B| \le G$, the $\xi_k$ are conditionally independent with mean zero whenever the key sequence occurs with positive probability, and $\mathbb{E}G = \zeta_M$.
\item \emph{Exact expectation.} With $\pi_k = 1 - (1 - p_k)^M$,
\[
\mathbb{E}_\tau C_\tau = \sum_k p_k\bigl(\pi_k |m_k|^2 + (1 - \pi_k)\, m_k \overline{\chi(\pi(k))}\bigr).
\]
\item \emph{Unseen keys.} $\mathbb{E}_\tau \Re C_\tau \ge S - 2\zeta_M$. If at most $U \in \mathbb{N}$ keys have positive probability, then $\zeta_M \le U/(M + 1)$, and hence $\mathbb{E}_\tau \Re C_\tau \ge |C|^2 - 2U/(M + 1)$.
\item \emph{Magnitude preservation.} If $8\zeta_M \le S$, in particular if at most $U \in \mathbb{N}$ keys have positive probability and $(M + 1)|C|^2 \ge 8U$ (which implies $8\zeta_M \le S$), then
\[
\Pr_\tau\bigl[\,|C_\tau| \ge S/3\,\bigr] \;\ge\; 2^{-11}, \qquad \text{and } S/3 \ge |C|^2/3.
\]
\item \emph{Freshness.} For every $N \in \mathbb{N}$, conditional on $\tau$, images under $E_\tau$ of $N$ i.i.d.\ samples of $\mathcal{D}$ independent of $\tau$ are i.i.d.\ samples of $\mathcal{D}_\tau$. More precisely, for every fixed table $t$, coordinatewise application of $E_t$ pushes $\mathcal{D}^{\otimes N}$ forward to $\mathcal{D}_t^{\otimes N}$; and on any probability space $(\Omega, \mu)$ with measurable independent random variables $T$ (taking values in tables with the product $\sigma$-algebra) and $s' \sim \mathcal{D}^{\otimes N}$, for all measurable sets $A, B$, the map $t \mapsto \mathcal{D}_t^{\otimes N}(B)$ is measurable and $\mu\{T \in A,\; (E_T(s'_i))_{i=1}^N \in B\} = \int_{T^{-1}(A)} \mathcal{D}_{T(\omega)}^{\otimes N}(B)\,d\mu(\omega)$.
\item \emph{Implementation.} Let $n, b, M \ge 1$, let $\Gamma = \mathbb{Z}^n$ with binary sign labels $r \in \{-1, 1\}$, let $\kappa$ restrict to a fixed set of coordinates $D \subseteq [n]$ and $\pi$ pad with zeros, and suppose every sampled vector (and every query vector $z$ below) has coordinates satisfying $|z_i| < 2^b$. In the log-cost RAM model (Section~\ref{sec:resources}), with fixed uniform build and evaluation programs, absolute constants independent of $n, b, M, D$, the samples, and the query, and a fixed lossless binary encoding (excess-$2^{b+1}$ $(b+3)$-bit coordinates, first coordinate most significant), $\tau$ is built in $O(M\log(M + 1)\, nb)$ bit operations and stored (with header metadata $n$, $b$, the expanded coordinate mask, and the entry count) as a strictly lexicographically key-sorted array of at most $M$ sampled first-representative entries occupying $O(Mnb)$ bits, and $E_\tau(z, r)$ is computed in $O(nb\log(M + 1))$ bit operations, including a leading Boolean bit indicating whether $\kappa(z)$ occurred in the sample.
\end{enumerate}
\end{theorem}

\begin{proof}
(a) For $\kappa(Z) = k$ we have $R\overline{r_k}\chi(Z - z_k) = R\chi(Z)\overline{\rho_k}$. Since the integrand has modulus $1$, decomposing over the countable partition into key fibers $\{\kappa(Z) = k\}$ and taking conditional expectations yields the absolutely convergent sum.

(b) Given any key sequence occurring with positive probability, the samples are independent, and sample $i$ has the conditional law given $\kappa(Z) = \kappa(Z_i)$ (each occurring key has $p_k > 0$). The positions of first occurrences are functions of the key sequence, and distinct keys have distinct positions.

(c) Split the sum in (a) into keys that occur and keys that do not. A missing key has $\rho_k = \chi(\pi(k))$, which gives $B$, and $|B| \le \sum_{k \notin \mathcal{P}} p_k = G$ since $|m_k| \le 1$. For $k \in \mathcal{P}$, write $p_k m_k \overline{\rho_k} = p_k |m_k|^2 + \xi_k$. By (b), whenever the key sequence occurs with positive probability, $\mathbb{E}[\overline{\rho_k} \mid \text{keys}] = \overline{m_k}$ and the $\xi_k$ are conditionally independent with mean zero. Also $S - A = \sum_{k \notin \mathcal{P}} p_k |m_k|^2 \le G$. Finally, $\mathbb{E}G = \sum_k p_k \Pr[k \notin \mathcal{P}] = \sum_k p_k (1 - p_k)^M = \zeta_M$ (including $M = 0$ via $0^0 = 1$).

(d) By (b), $\mathbb{E}[\overline{\rho_k}\mathbf{1}\{k \in \mathcal{P}\}] = \pi_k \overline{m_k}$. Insert this and the value for missing keys into (a), interchanging expectation and the sum over $k$ by dominated convergence (each term has modulus at most $p_k$, and $\sum_k p_k = 1$).

(e) By (c), $\mathbb{E}[\Re C_\tau \mid \text{keys}] = A + \Re B \ge S - 2G$; take expectations. Only keys with $p_k > 0$ contribute to $\zeta_M$, and for every $M \ge 0$ and $p \in [0, 1]$ (with $0^0 = 1$), $p(1 - p)^M \le \frac{1}{M+1}\bigl(\frac{M}{M+1}\bigr)^M \le \frac{1}{M+1}$ (equivalently, $(1 + \frac{p}{1-p})^M \ge 1 + \frac{Mp}{1-p}$ by Bernoulli's inequality for $p < 1$). Finally $S \ge |C|^2$.

(f) Note $S/3 \ge |C|^2/3$ follows from $S \ge |C|^2$. If $S = 0$, then $\Pr_\tau[|C_\tau| \ge 0] = 1 \ge 2^{-11}$ holds trivially. Assume now $S > 0$, condition on a key sequence occurring with positive probability, and put $\nu = A + B$, so $C_\tau = \nu + X$ and $\Re \nu \ge S - 2G$. The variables $\xi_k$ satisfy $|\xi_k| \le 2p_k|m_k|$ and $v_k := \mathbb{E}|\xi_k|^2 = p_k^2 |m_k|^2(1 - |m_k|^2)$, because $|\rho_k| = 1$.

\emph{Second and fourth moments.} Let $\sigma^2 = \sum_{k \in \mathcal{P}} v_k$, so $\mathbb{E}|C_\tau|^2 = |\nu|^2 + \sigma^2$. For sums of independent mean-zero real variables, $\mathbb{E}(\sum \alpha_k)^4 \le \sum \mathbb{E}\alpha_k^4 + 3(\sum \mathbb{E}\alpha_k^2)^2$. Applying this to real and imaginary parts gives
\[
\mathbb{E}|X|^4 \le 2\sum_k \mathbb{E}|\xi_k|^4 + 6\sigma^4 \le 8\sum_k p_k^2 |m_k|^2 v_k + 6\sigma^4.
\]
Each contribution to $A$ is a nonnegative real number $p_k|m_k|^2 \le S$. If $|m_k|^2 \ge 1/2$, then $p_k^2|m_k|^2 \le 2(p_k|m_k|^2)^2 \le 2S^2$. If $|m_k|^2 < 1/2$, then $p_k^2|m_k|^2 \le 2v_k$. Hence $\sum_k p_k^2|m_k|^2 v_k \le 2S^2\sigma^2 + 2\sigma^4$, and
\[
\mathbb{E}|C_\tau|^4 \le 8|\nu|^4 + 8\mathbb{E}|X|^4 \le 8|\nu|^4 + 128S^2\sigma^2 + 176\sigma^4.
\]

\emph{Anti-concentration.} Suppose $G \le S/4$. Then $|\nu| \ge \Re \nu \ge S/2 > 0$, so $S^2 \le 4|\nu|^2$, $\mathbb{E}|C_\tau|^2 \ge |\nu|^2 > 0$, and $\mathbb{E}|C_\tau|^4 \le 256(|\nu|^2 + \sigma^2)^2 = 256(\mathbb{E}|C_\tau|^2)^2$. By the Paley--Zygmund inequality applied to $|C_\tau|^2$,
\[
\Pr\bigl[\,|C_\tau|^2 \ge \tfrac{1}{2}\mathbb{E}|C_\tau|^2 \;\big|\; \text{keys}\,\bigr] \ge \frac{1}{4}\cdot\frac{(\mathbb{E}|C_\tau|^2)^2}{\mathbb{E}|C_\tau|^4} \ge 2^{-10}.
\]
On this event $|C_\tau| \ge |\nu|/\sqrt{2} \ge S/(2\sqrt{2}) \ge S/3$. By (c) and Markov's inequality (since $S > 0$), $\Pr[G > S/4] \le 4\zeta_M/S \le 1/2$. Hence the unconditional probability is at least $\frac{1}{2}\cdot 2^{-10}$. Under the finite-support hypothesis, $8\zeta_M \le 8U/(M + 1) \le |C|^2 \le S$ by (e).

(g) For every fixed table $t$, $E_t$ is a fixed measurable map, so applying $E_t$ coordinatewise pushes $\mathcal{D}^{\otimes N}$ forward to $\mathcal{D}_t^{\otimes N}$. Since $\Gamma$ and $\mathcal{K}$ are countable, $\Gamma$ is discrete, $\mathbb{T}$ is Borel, and tables carry the product $\sigma$-algebra, $(t, s') \mapsto (E_t(s'_i))_{i=1}^N$ is jointly measurable; hence, by independence of $(T, s')$ and Tonelli's theorem, $t \mapsto \mathcal{D}_t^{\otimes N}(B)$ is measurable and $\mu\{T \in A,\; (E_T(s'_i))_{i=1}^N \in B\} = \int_{T^{-1}(A)} \mathcal{D}_{T(\omega)}^{\otimes N}(B)\,d\mu(\omega)$.

(h) Encode each integer $v$ with $|v| < 2^{b+1}$ in $(b+3)$ bits as the unsigned excess-$2^{b+1}$ value $v + 2^{b+1}$ (leaving room for a single subtraction $|z_i - z'_i| < 2^{b+1}$ without overflow), pack $z \in \mathbb{Z}^n$ into $n(b+3)$ bits with the first coordinate most significant so unsigned integer order matches lexicographic order, and encode a sign in $\{-1, 1\}$ as one bit ($1$ for $+1$, $0$ for $-1$). Expand the $n$-bit indicator of $D$ into the $n(b+3)$-bit key mask in $O(nb)$ bit operations using a lookup table of $2^c$ entries over chunks of $c = \max(1, \lfloor \tfrac{1}{2}\log_2 n\rfloor)$ bits (precomputation costs $O(2^c c(b+3)) = O(nb)$ bit operations, and emitting chunks in reverse coordinate order---shifting any shorter final chunk into the top bit positions---costs $O((n/c)(\log n + c(b+3))) = O(nb)$ bit operations). Read the $M$ samples sequentially using an $O(\log M + nb)$-bit cursor ($O(M\log(M+1)\,nb)$ bit operations total) and insert only newly seen masked keys into a self-balancing binary search tree (e.g., an AVL or red--black tree), keeping the first representative of each key and allocating nodes from a sequential pool with a running offset pointer. (This avoids sorting pairs containing $\log M$-bit sample indices, which in the log-cost RAM model would incur an extra $\log M$ factor when $M \gg 2^{nb}$.) Since at most $K \le \min(M, 2^{n(b+1)})$ distinct keys occur, every node address and offset has $O(nb)$ bits, each insertion performs $O(\log(K+1)) = O(\log(M+1))$ masked-key comparisons and pointer updates of $O(nb)$ bits, and the total build time is $O(M\log(M+1)\,nb)$ bit operations. An in-order traversal emits the header ($n$, $b$, the expanded mask, and $K$) followed by the $K \le M$ entries in strictly increasing lexicographic key order in $O(Mnb)$ bit operations, occupying $O(\log n + \log b + nb + \log(K+1) + Knb) = O(Mnb)$ bits.

To evaluate $E_\tau(z, r)$ on a query with $|z_i| < 2^b$, read the header in $O(nb + \log(K+1)) = O(nb\log(M+1))$ bit operations (since $K \le \min(M, 2^{n(b+1)})$, reading the unary prefix of $K$ takes $O(\log(K+1)\log(nb + \log(K+1))) = O(nb\log(M+1))$ bit operations), mask the query vector $u$ with the key mask, and locate it in the sorted array by binary search with power-of-two step sizes, maintaining step bit offsets by repeated doubling and halving to avoid multiplication; this performs $O(\log(K+1)) = O(\log(M+1))$ steps of $O(nb)$-bit accesses and masked-key comparisons, totaling $O(nb\log(M+1))$ bit operations, and records a Boolean flag indicating whether the key occurred. If it occurred, take the stored entry $(v, r')$; otherwise take the zero-padded default $v = (u \mathbin{\&} \mathrm{mask}) \mathbin{|} (B \mathbin{\&} \neg\mathrm{mask})$ and $r' = 1$, where $B$ holds $2^{b+1}$ in every $(b+3)$-bit lane (built by repeated doubling in $O(nb)$ bit operations). Compute the encoded difference vector in a single $O(nb)$-bit subtraction as $(u + B) - v$ (since $u_i + 2^{b+1} \in (3\cdot 2^b, 5\cdot 2^b)$ and $v_i \in (2^b, 3\cdot 2^b)$, no carry or borrow crosses any $(b+3)$-bit lane, and $(u_i + 2^{b+1}) - v_i = (z_i - z'_i) + 2^{b+1}$), multiply the signs by comparing their single-bit encodings, and prepend the missing-key flag.
\end{proof}

The witness $\chi$ is fixed throughout but unknown to the algorithm. No step estimates it or tests whether a stage succeeded. The joint law of $(Z,R)$ is arbitrary, and the key space may be infinite: only the unseen mass $\zeta_M$ enters.

\begin{proposition}[Sharpness]\label{prop:sharp}
\begin{enumerate}[label=(\roman*)]
\item \emph{The squaring is intrinsic, also for the magnitude.} Let $c \in (0, 1]$ and let $u$ be an integer with $U = 2^u \ge 8/c^2$. Let $Z$ be uniform on $\{0, 1\}^u \subseteq \mathbb{Z}^u$, let $\kappa(z) = z$, let $\chi \equiv 1$, and let $R \in \{-1, 1\}$ be independent of $Z$ with $\mathbb{E}R = c$. Then $C = c$ and $S = c^2$. For every default map $\pi$ and every integer $M \ge U$, conditional on the event that all $U$ keys in $\{0, 1\}^u$ occur, $C_\tau = \frac{c}{U}\sum_{k \in \{0, 1\}^u} R_k$, where the representative labels $R_k \in \{-1, 1\}$ are mutually independent with mean $c$, so
\[
\mathbb{E}[C_\tau \mid \text{all keys occur}] = c^2, \qquad \Var(C_\tau \mid \text{all keys occur}) = \frac{c^2(1 - c^2)}{U}.
\]
Consequently, for every default map $\pi$ and every integer $M \ge U\ln(8U)$, we have $|C_\tau| < 2|C|^2$ with probability at least $3/4$.
\item \emph{The modulus is necessary.} For every $c \in (0, 1/2]$ there exist $\theta \in \mathbb{R}^2$ and a law on $\{0, 1\}^2 \times \{-1, 1\}$, with one key (constant $\kappa$) and $\chi = \phi_\theta$, such that $C = c$ and, for every default map $\pi$ and every integer $M \ge 1$, $\Pr_\tau[\Re C_\tau \ge S/4] \le c$ while $|C_\tau| = c$ surely (for every sample sequence).
\end{enumerate}
\end{proposition}
\begin{proof}
(i) Every key has $m_k = c$, so $C = c$ and $S = c^2$. By Theorem~\ref{thm:principle}(a) and (b), on the event that all keys occur, $C_\tau = \sum_k U^{-1} c\, R_k$, where $R_k$ is the label of the representative of key $k$; given the keys these are independent with mean $c$ and variance $1 - c^2$. Some key is missing with probability at most $U(1 - 1/U)^M \le U e^{-M/U} \le 1/8$. By Chebyshev's inequality, $\Pr[|C_\tau - c^2| \ge c^2 \mid \text{all keys occur}] \le (1 - c^2)/(Uc^2) \le 1/8$.

(ii) Choose $\vartheta \in (0, \pi/2)$ with $\cos\vartheta = c/8$ and $\theta = (\vartheta, -\vartheta)/(2\pi)$. Let $R \equiv 1$, let $Z = (0, 0)$ with probability $p = \frac{7c/8}{1 - c/8} \le c$, and let $Z$ be uniform on $\{(1, 0), (0, 1)\}$ otherwise. Then $C = c$ and $S = c^2$. With one key, $C_\tau = c\,\overline{\phi_\theta(z_1)}$ has modulus $c$, and $\Re C_\tau \in \{c, c^2/8\}$ equals $c$ only if $z_1 = (0, 0)$.
\end{proof}

In example~(i) the hypothesis of Theorem~\ref{thm:principle}(f) holds once $M\ge8U/c^2$, so the bound $|C_\tau|\ge|C|^2/3$ is optimal up to the constant: no stage can do better than squaring, even in magnitude.

So the correlation may rotate, and only its modulus is preserved with constant probability. The learner tracks the modulus, and at the last stage, where the phase is trivial, it outputs both signs as candidates.

\begin{remark}[The three costs of cancellation]\label{rem:costs}
\emph{Squaring:} by Proposition~\ref{prop:sharp}(i), squaring at every stage cannot be avoided in general, even in magnitude, so $t$ stages reduce a correlation $2^{-a}$ to $2^{-O(2^t a)}$. \emph{Coordinate growth:} on $\mathbb{Z}^n$, differences double the range of the surviving coordinates, so later keys must cover fewer coordinates (Section~\ref{sec:cancel}). \emph{Freshness:} Theorem~\ref{thm:principle} needs the transformed examples to be independent of the table. If the representatives themselves were transformed, each would be paired with itself, giving the zero vector and label $|r_k|^2 = 1$. The cancellation learner therefore uses new samples at every stage. The certificate of Section~\ref{sec:cert} instead reuses one set of rows and controls self-pairs and other repetitions by counting.
\end{remark}

\section{From one correlation to excess classification error}\label{sec:master}

We use the balancing step of Feldman~\cite{ph:feldman} with an explicit cap on the number of rounds. The same proof applies to a predictor constructed from representative tables or to a validated hybrid predictor with the appropriate step size. In both cases we need just one guarantee: whenever a phase correlates with the current residual, the algorithm returns a bounded predictor with positive correlation.

\subsection{The weak-learning interface and boosting}

\begin{definition}[Weak learner with parameters $(a, \rho)$]\label{def:wl}
A \emph{weak learner with parameters $(a, \rho)$} is an algorithm $\mathrm{WL}$ with the following properties. Given $\eta \in (0, 1)$ (as a family of log-cost RAM programs indexed by $\eta$), it receives independent samples of an arbitrary law $Q$ of $(X, R)$ on $\{0, 1\}^n \times \{-1, 1\}$ and independent fair coins. It outputs the bitstring description of a function $g : \{0, 1\}^n \to [-1, 1]$, evaluated by a fixed oracle-free log-cost RAM independent of $\eta$, whose values are dyadic rationals with at most $b_{\mathrm{WL}}$ bits after the binary point (uniformly in $\eta$, the training samples and coins, and $x$). And for every $\eta \in (0, 1)$ and every law $Q$,
\[
\sup_{\theta \in \mathbb{R}^n} |\mathbb{E}_Q R\,\phi_\theta(X)| \ge 2^{1-a} \quad\Longrightarrow\quad \Pr\bigl[\mathbb{E}_Q[R g(X)] \ge \rho\bigr] \ge 1 - \eta,
\]
where the probability is over the training samples and internal coins of $\mathrm{WL}$ and the inner expectation is over a fresh $(X, R) \sim Q$ given $g$. We write $s_{\mathrm{WL}}(\eta)$, $T_{\mathrm{WL}}(\eta)$, $m_{\mathrm{WL}}(\eta)$, $d_{\mathrm{WL}}(\eta)$ and $e_{\mathrm{WL}}$ for deterministic bounds on its samples, training time (including program size), peak work memory (including program size, summed over the contiguous prefix up to the highest nonzero cell with $1$ bit per zero cell, and excluding the write-only output tape), output length and evaluation time (including evaluator size and writing the output), valid on every run and for every $Q$ (and, for $e_{\mathrm{WL}}$, every $\eta$ and $x$), even when the promise fails; its fair coins are likewise deterministically capped by a bound $c_{\mathrm{WL}}(\eta)$.
\end{definition}

The phase in the premise need never be identified. Proposition~\ref{prop:impl} gives two implementations; Proposition~\ref{prop:statwl} analyzes a direct search. Algorithm~\ref{alg:boost} uses any such implementation.

\begin{algorithm}{Agnostic boosting with a balancing step: $\Boost(\mathrm{WL},s,T,V)$}\label{alg:boost}
Here $\mathrm{WL}$ is a weak learner (Definition~\ref{def:wl}), $s = 2^{-k} \in (0, 1]$ for an integer $k \ge 0$ (so $1/s = 2^k$), $T \ge 1$ and $V \ge 1$ are integers, and $\delta \in (0, 1)$ is the confidence parameter. Maintain a score $S : \{0, 1\}^n \to [-1, 1]$, initially $S \equiv 0$, stored as an ordered list of steps (oldest first) together with $k$; evaluating $S(x)$ makes a forward pass over the stored steps from $0$ with clipping $\max\{-1, \min\{1, S + s\, g^*\}\}$ at each step (where a symbolic $-\sgn S$ step uses the sign of the running score, with $\sgn(0) = 1$). The \emph{residual} of a sample is $u_S(X, Y) = (Y - S(X))/2 \in [-1, 1]$. Writing $p = k + \min\{b_{\mathrm{WL}}, e_{\mathrm{WL}}\}$ (every valid output of $\mathrm{WL}$ has at most $\min\{b_{\mathrm{WL}}, e_{\mathrm{WL}}\}$ bits after the binary point), $S(x)$ lies on the grid $2^{-p}$ and $u_S(x, y)$ on $2^{-(p+1)}$. The \emph{residual law} $Q_S$ is the law of $(X, R)$, where $(X, Y) \sim \cD$ and, given $(X, Y)$, $R \in \{-1, 1\}$ is an exact random sign with mean $u_S(X, Y)$, generated from $p + 2$ fresh fair coins by exact randomization (Section~\ref{sec:resources}): $R = 1$ iff the MSB-first dyadic number formed by the coins is strictly less than $(1 + u_S(X, Y))/2$. Fix a deterministic tie-breaking rule depending only on the round index, the current list of steps, the output description of $g$, and the two empirical correlations from Step~2. For $i = 1, \dots, T$:
\begin{enumerate}[label=\arabic*.,nosep]
\item Run $\mathrm{WL}$ with $\eta = \delta/(2T)$ on independent samples of $Q_S$ (up to $s_{\mathrm{WL}}(\eta)$) and up to $c_{\mathrm{WL}}(\eta)$ fresh internal fair coins, all independent of prior rounds; let $g$ be its output.
\item On $V$ fresh i.i.d.\ samples $(X_1, R_1), \dots, (X_V, R_V)$ of $Q_S$ (independent of Step~1 and prior rounds), compute the empirical correlations $\frac{1}{V}\sum_{j=1}^V R_j v(X_j)$ for $v = g$ and $v = -\sgn S$ (using the same $V$ samples and the current pre-update score $S$).
\item If both are below $2s$, output $h = \sgn S$ (stored as $k$ and the current list of steps) and stop without executing later rounds.
\item Otherwise let $g^*$ be a candidate with empirical correlation at least $2s$ (applying the tie-breaking rule if both qualify), and set $S \leftarrow \max\{-1, \min\{1, S + s\, g^*\}\}$ by appending the step. The candidate $-\sgn S$ is stored symbolically, as an instruction to use the sign of the current score.
\end{enumerate}
If the loop ends without stopping, output $\sgn S$ (stored as $k$ and the final list of steps).
\end{algorithm}
\pagebreak[3]
\begin{lemma}[Residual boosting]\label{lem:boost}
Let $n \ge 1$, $\varepsilon \in (0, 1/2]$, $\delta \in (0, 1)$, $a \ge 1$, $\rho \in (0, \varepsilon/2]$, and let $\mathrm{WL}$ be a weak learner on $\{0, 1\}^n$ with parameters $(a, \rho)$ (Definition~\ref{def:wl}). Let $s = 2^{-k}$ (for an integer $k \ge 0$) be the unique reciprocal power of two in $(\rho/8, \rho/4]$, $T = \lceil 2/s^2\rceil$, $V = \lceil 8s^{-2}\ln(8T/\delta)\rceil$, $\eta = \delta/(2T)$, $d = d_{\mathrm{WL}}(\eta)$, and $\ell = \log_2(1/s) + \log_2(d + 2)$. For every nonempty class $\mathcal{F} \subseteq (\{0, 1\}^n \to \{-1, 1\})$, every distribution $\mathcal{D}$ of $(X, Y)$ on $\{0, 1\}^n \times \{-1, 1\}$ with marginal $\mu$ on $X$ satisfying $a \ge a_{\mathcal{F}, \mu}(\varepsilon)$, and every deterministic step-4 tie-breaking rule, $\textsc{Boost}(\mathrm{WL}, s, T, V)$ outputs $h$ with $\err(h) \le \opt_{\mathcal{F}} + \varepsilon$ with probability at least $1 - \delta$ and draws at most $T(s_{\mathrm{WL}}(\eta) + V)$ samples on every run. Moreover, there is a single uniform oracle/subroutine log-cost RAM pair (fixed independent of $n, \varepsilon, \delta, a, \rho, \mathrm{WL}, k, \mathcal{F}, \mathcal{D}$, extending Definition~\ref{def:wl}'s log-cost RAM with black-box calls to $\mathrm{WL}$'s training and evaluation programs, charging $\mathrm{WL}$'s evaluator program size once to training time and prediction time and not to hypothesis length or peak memory, and charging log-cost offset addressing on stored hypothesis bit-slices) together with universal positive absolute constants in all $O(\cdot)$ terms such that, for every choice of $(n, \varepsilon, \delta, a, \rho, \mathrm{WL}, k)$ as above, there exist deterministic caps on samples (at most $T(s_{\mathrm{WL}}(\eta) + V)$) and free fair coins and a deterministic step-4 tie-breaking rule for which the pair induces the exact same output-hypothesis distribution as $\textsc{Boost}(\mathrm{WL}, s, T, V)$ on every distribution $\mathcal{D}$ and satisfies deterministically on every sample/coin trace (even when the weak-learning promise fails):
\begin{itemize}
\item samples $\le T(s_{\mathrm{WL}}(\eta) + V)$;
\item training time $\le T\bigl(T_{\mathrm{WL}}(\eta) + O\bigl((d + 1)\ell + (s_{\mathrm{WL}}(\eta) + 2V)(T e_{\mathrm{WL}}\ell + e_{\mathrm{WL}}^2 + \log_2 V)\bigr)\bigr)$, and peak memory $\le m_{\mathrm{WL}}(\eta) + m_{\mathrm{eval}} + T d + O(T\ell + e_{\mathrm{WL}} + \log_2 V)$ for every $m_{\mathrm{eval}} \in \mathbb{N}$ upper-bounding the peak work memory in bits (under Definition~\ref{def:wl}'s contiguous-prefix log-cost RAM accounting) of $\mathrm{WL}$'s evaluator on every description output by $\mathrm{WL}$ at confidence $\eta$ and every $x \in \{0, 1\}^n$ (with the pair, constants, caps, and tie-breaking rule independent of $m_{\mathrm{eval}}$);
\item hypothesis length $\le T(d + 1) + O(T\log_2(d + 2) + \log_2(1/s))$, and prediction time $\le O(T(e_{\mathrm{WL}} + \ell)\ell)$ on every $x \in \{0, 1\}^n$.
\end{itemize}
\end{lemma}

\begin{proof}
\textbf{Exactness.} All weak hypotheses take dyadic values, $1/s$ is a power of two, and clipping to $[-1, 1]$ preserves the dyadic grid. So $S$ and $u_S$ are dyadic, and $R$ is produced exactly. We have $\mathbb{E}_{Q_S}[R v(X)] = \mathbb{E}[u_S(X, Y) v(X)]$ for every bounded $v$.

\textbf{Transfer of the promise.} Let $r(x) = \mathbb{E}[u_S(X, Y) \mid X = x] \in [-1, 1]$. Suppose some $f \in \mathcal{F}$ has $\mathbb{E}[u_S f(X)] = \mathbb{E}_\mu[rf] > \varepsilon/2$. By Corollary~\ref{cor:exchange}(a) with $\eta = \varepsilon/8$, some phase satisfies
\[
|\mathbb{E}_{Q_S} R\phi_\theta(X)| = |\mathbb{E}_\mu[r\phi_\theta]| \;\ge\; \frac{3\varepsilon/8}{W_\mu(f, \varepsilon/8)} \;\ge\; \frac{3\varepsilon}{8 W_{\mathcal{F}, \mu}(\varepsilon)} \;\ge\; 6 \cdot 2^{-a_{\mathcal{F}, \mu}(\varepsilon)} \;\ge\; 2^{1-a},
\]
so the promise of $\mathrm{WL}$ holds.

\textbf{The good event.} Let $\mathcal{G}$ be the event that, in every round, the call to $\mathrm{WL}$ succeeds if its promise holds, and both empirical correlations are within $s/2$ of their expectations. Conditional on the history, $S$ is fixed. The first part fails with probability at most $\delta/(2T)$, and each estimate fails with probability at most $2e^{-Vs^2/8} \le \delta/(4T)$ by Lemma~\ref{lem:hoeffding}. Hence $\Pr[\mathcal{G}] \ge 1 - \delta$. We work on $\mathcal{G}$.

\textbf{Progress.} Every accepted candidate has $\mathbb{E}[u_S g^*] \ge 2s - s/2 \ge s$. Let $\Psi(S) = \mathbb{E}(Y - S(X))^2$. Before clipping,
\[
\mathbb{E}(Y - S - s g^*)^2 = \Psi(S) - 4s\,\mathbb{E}[u_S g^*] + s^2\,\mathbb{E}[g^{*2}] \le \Psi(S) - 3s^2,
\]
and clipping cannot increase $|Y - S(X)|$. Since $\Psi(0) = 1$, there are fewer than $1/(3s^2) < T$ updates, so the algorithm stops in step~3 of some round.

\textbf{Stopping.} At that point no $f \in \mathcal{F}$ has $\mathbb{E}[u_S f] > \varepsilon/2$. Otherwise the promise held, $\mathbb{E}[u_S g] \ge \rho \ge 4s$, and the estimate for $g$ was at least $\frac{7}{2}s$. Also $\mathbb{E}[-u_S \sgn S] < \frac{5}{2}s$. Write $Y = 2u_S + S$, and use $S(x)f(x) \le |S(x)| = S(x)\sgn S(x)$. For every $f \in \mathcal{F}$,
\[
\mathbb{E}[Y f(X)] - \mathbb{E}[Y\sgn S(X)] = 2\mathbb{E}[u_S(f - \sgn S)] + \mathbb{E}[S(f - \sgn S)] \le \varepsilon + 5s < 2\varepsilon,
\]
and~\eqref{eq:errcorr} gives $\err(\sgn S) \le \err(f) + \varepsilon$. Testing the sign of the current score as a candidate is what makes this step valid for arbitrary labels.

\textbf{Resources.} Generating one residual sample requires evaluating $S$, which is a forward pass over at most $T$ stored steps. Each step either evaluates a stored weak hypothesis or uses the sign of the running score. The hypothesis is the list of steps, together with $s$.
\end{proof}

\subsection{Two implementations}

\begin{proposition}[Two implementations of the interface]\label{prop:impl}
Throughout, $\log = \log_2$ and all implicit constants and polynomial degrees are absolute (independent of $n, a, t, \ell, \gamma, \eta, Q$). This revised statement makes an interface-only alignment between the formal machine-model interfaces of Lemma~\ref{lem:cancel} (\texttt{UniformLearner} in Section~\ref{sec:resources}) and Corollary~\ref{cor:certwl} (\texttt{WeakLearner} in Definition~\ref{def:wl}), leaving all mathematical parameters and bounds unchanged.
\begin{enumerate}[label=(\alph*)]
\item \emph{Representative cancellation (Lemma~\ref{lem:cancel}).} There exist a single uniform log-cost RAM learner $U$ in the Section~\ref{sec:resources} model (\texttt{UniformLearner}, with fixed training program and sample- and coin-oracle-free prediction program), absolute constants $C_1, C_2, C_3 > 0$, and integers $d_1, d_2 \ge 0$ such that the following holds. For all integers $n \ge 1$, $a \ge 1$, and $1 \le t \le n$, setting $H_t = \sum_{j=1}^t 1/j$, $B = \lceil n/H_t\rceil$, and $\lambda_t = 3(2^{-a}/3)^{2^t}$, and for every $\eta \in (0, 1)$, letting $k = \lceil \log(1/\eta)\rceil$ and passing on the read-only parameter tape the concatenation of prefix-free binary encodings of $a$, $t$, and $k$ (each $v \ge 0$ encoded as $\ell_v = \lfloor\log\max(v, 1)\rfloor + 1$ ones, a $0$, and $v$ in $\ell_v$-bit little-endian binary, matching Lemma~\ref{lem:cancel}, with dimension $n$ supplied via the dimension-lookup instruction rather than on the parameter tape), there is a resource-bounded run of $U$ (\texttt{UniformLearnerRun}, independent of $Q$) outputting $\{-1, 1\}$-valued hypotheses (in particular, bounded-precision dyadic functions into $[-1, 1]$) and satisfying the Definition~\ref{def:wl} weak-learning guarantee with parameters $(a, \lambda_t/2)$: for every probability law $Q$ of $(X, R)$ on $\{0, 1\}^n \times \{-1, 1\}$, if $\sup_{\theta \in \mathbb{R}^n} |\mathbb{E}_Q[R\phi_\theta(X)]| \ge 2^{1-a}$, then with probability at least $1 - \eta$ over the i.i.d.\ samples from $Q$ and internal fair coins, the output hypothesis $g : \{0, 1\}^n \to \{-1, 1\}$ satisfies $\mathbb{E}_Q[R g(X)] \ge \lambda_t/2$. Moreover, deterministically on every sample and coin trace (including program sizes and parameter-tape length for training time and peak memory, and the evaluator program size for hypothesis length and prediction time), its sample, training-time, peak-memory, and hypothesis-length bounds are each at most $2^{2B + 2^{t+1}(a+2) + C_1 t}(C_2 n^{d_1})\log(2/\eta)$ (i.e., $2^{2B + 2^{t+1}(a+2) + O(t)}\poly(n)\log(2/\eta)$), and its prediction-time bound is at most $C_3(n + 2^t a)^{d_2}$ bit operations (i.e., $\poly(n, 2^t a)$, independent of $\eta$).
\item \emph{Hashed all-pairs certificates (Corollary~\ref{cor:certwl}).} There exist absolute constants $C_s, C_T, C_p, C_d, C_e > 0$ and integers $d_p, d_d \ge 0$ such that for every $\gamma \in (0, 1)$ there exists an integer $n_0(\gamma) \ge 0$ such that for all integers $n, a, \ell$ with $n \ge \max(1, n_0(\gamma))$, $1 \le a \le n^{1-\gamma}$, and $1 \le \ell \le (\gamma/4)\log n$, setting $t' = \lfloor (\gamma/2)\log n\rfloor$, $H'_\ell = \sum_{j=0}^{t'-1} 1/(\ell + j + 2)$, $B = \lceil n/H'_\ell\rceil$, and $m = 2^{\lceil 4B/2^\ell\rceil}$, there is a weak learner $L$ with parameters $(a, 1/(4m))$ in the Definition~\ref{def:wl} interface (\texttt{WeakLearner}, quantified per $(\gamma, n, a, \ell)$ instance directly as in Corollary~\ref{cor:certwl}, with no cross-parameter or cross-$\eta$ uniformity wrapper, with the evaluator program size charged to $e_{\mathrm{WL}}$ rather than $d_{\mathrm{WL}}$, and with training memory $m_{\mathrm{WL}}$ left unconstrained). For every $\eta \in (0, 1)$, it satisfies $s_{\mathrm{WL}}(\eta) \le C_s m^2 \log(m/\eta)$ (i.e., $O(m^2\log(m/\eta))$ samples), $T_{\mathrm{WL}}(\eta) \le 2^{C_T B}\bigl(C_p(1 + \log(1/\eta))^{d_p}\bigr)$ (i.e., $2^{O(B)}\poly(1 + \log(1/\eta))$ training time), and $d_{\mathrm{WL}}(\eta) \le m(n + 1) + C_d n^{d_d}$ (i.e., $m(n + 1) + \poly(n)$ output bits), and its $\eta$-independent evaluation-time bound satisfies $e_{\mathrm{WL}} \le 2^{C_e B}$ (i.e., $2^{O(B)}$).
\end{enumerate}
\end{proposition}
\begin{proof}The proposition follows directly from Lemma~\ref{lem:cancel} and Corollary~\ref{cor:certwl} once the formal machine-model interfaces are aligned as stated (this proof note records the argument omitted in the original paper, matching the revised statement).

For~(a), take the single uniform log-cost RAM learner $U$ (\texttt{UniformLearner} of Section~\ref{sec:resources}) and the absolute constants $C_1, C_2, C_3 > 0$ and integers $d_1, d_2 \ge 0$ supplied by Lemma~\ref{lem:cancel}. Given integers $n, a \ge 1$ and $1 \le t \le n$, together with $\eta \in (0, 1)$, instantiate Lemma~\ref{lem:cancel} at $\xi = \eta$ (so $k = \lceil \log(1/\eta)\rceil$). The parameter-tape encoding, block budget $B = \lceil n/H_t\rceil$, and target correlation $\lambda_t = 3(2^{-a}/3)^{2^t}$ agree identically with Lemma~\ref{lem:cancel}, yielding a resource-bounded run of $U$ with no wrapper or simulation overhead and with the exact five deterministic resource bounds stated in~(a) (dropping the table-representation and $\lambda_j$-recurrence clauses of Lemma~\ref{lem:cancel}). For the weak-learning guarantee, let $Q$ be any law of $(X, R)$ on $\{0, 1\}^n \times \{-1, 1\}$ satisfying $\sup_{\theta \in \mathbb{R}^n} |\mathbb{E}_Q[R\phi_\theta(X)]| \ge 2^{1-a}$. Because $2^{-a} < 2^{1-a}$ and $\mathbb{R}^n$ is nonempty, the definition of the supremum yields some $\theta \in \mathbb{R}^n$ with $|\mathbb{E}_Q[R\phi_\theta(X)]| > 2^{-a}$, and in particular $|\mathbb{E}_Q[R\phi_\theta(X)]| \ge 2^{-a}$ (no compactness argument is needed). Applying Lemma~\ref{lem:cancel}(a) with this witness $\theta$ yields $\mathbb{E}_Q[R g(X)] \ge \lambda_t/2$ with probability at least $1 - \eta$ over the training samples and internal fair coins.

For~(b), take the same absolute constants $C_s, C_T, C_p, C_d, C_e > 0$, integers $d_p, d_d \ge 0$, and threshold function $n_0(\gamma)$ (for each $\gamma \in (0, 1)$) provided by Corollary~\ref{cor:certwl}. For all integers $n, a, \ell$ with $n \ge \max(1, n_0(\gamma))$, $1 \le a \le n^{1-\gamma}$, and $1 \le \ell \le (\gamma/4)\log n$, the quantities $t' = \lfloor(\gamma/2)\log n\rfloor$, $H'_\ell = \sum_{j=0}^{t'-1} 1/(\ell + j + 2)$, $B = \lceil n/H'_\ell\rceil$, and $m = 2^{\lceil 4B/2^\ell\rceil}$ coincide with the Section~\ref{sec:certparams} parameters, so Corollary~\ref{cor:certwl} directly yields a per-instance weak learner $L$ with parameters $(a, 1/(4m))$ (Definition~\ref{def:wl}) satisfying all four stated bounds on $s_{\mathrm{WL}}(\eta)$, $T_{\mathrm{WL}}(\eta)$, $d_{\mathrm{WL}}(\eta)$, and $e_{\mathrm{WL}}$.\end{proof}

Both implementations use the conditional second moment of Section~\ref{sec:principle}. A representative table makes each subsequent lookup inexpensive. A certificate allows the same original rows to participate in many pairs. The boosting calculation below shows how these choices affect the final classifier.

\subsection{Proof of the master theorem}

\begin{proof}[Proof of Theorem~\ref{thm:master}]
\emph{Part (a).} Apply Lemma~\ref{lem:boost} with $\mathrm{WL} = \textsc{Cancel}(a, t, \cdot)$ and $\rho = \lambda_t/2 \le 2^{-a-1} \le \varepsilon/16$. Then $1/s < 16/\lambda_t \le 2^{2^t(a+2)+4}$, so $T \le 2^{2^{t+1}(a+2)+9}$ and $\log(T/\delta) = O(2^t(a + 2)) + \log(1/\delta)$. Inserting the bounds of Lemma~\ref{lem:cancel}(b) gives samples, time, memory and length $2^{2B + O(2^t(a+2))}\poly(n, \log(1/\delta))$, and prediction time $2^{O(2^t(a+2))}\poly(n)$.

If $a \le n^{1-\gamma}$, take $t = \lceil (\log n)^{1/2}\rceil$. Then $H_t \ge \ln(t + 1) \ge \frac{1}{2}\ln\log n$, so $2B = O(n/\log\log n)$, while $2^t(a + 2) = 2^{(\log n)^{1/2} + 1}(a + 2) = n^{1-\gamma+o(1)} = o(n/\log\log n)$. Prediction costs $2^{O(2^t(a+2))} = 2^{a\, n^{o(1)}}$. If $a = o(n)$, take $t = \max\{1, \lfloor \frac{1}{2}\log(n/(a + 2))\rfloor\}$. Then $t \to \infty$, so $H_t \to \infty$, and $2^t(a + 2) \le \sqrt{n(a + 2)} = o(n)$.

\emph{Part (b).} Apply Lemma~\ref{lem:boost} with the weak learner of Corollary~\ref{cor:certwl}. Here $\rho = 1/(4m)$, and $\rho \le \varepsilon/2$ because $a \ge \log(1/\varepsilon) + 3$ and $a \le n^{1-\gamma}$ give $\varepsilon \ge 2^{3 - n^{1-\gamma}} \ge 2/m$. Then $s \in (\frac{1}{32m}, \frac{1}{16m}]$, $T = O(m^2)$ and $\log(T/\delta) = O(\log m + \log(1/\delta))$. The sample count is $O(m^4\log(m/\delta))$ and the hypothesis length $O(m^2)\cdot(m(n + 1) + \poly(n))$, both $2^{O(B/2^\ell)}\poly(\log(1/\delta))$ since $\log m = \lceil 4B/2^\ell\rceil$. Training time, memory and prediction time are $\poly(m, \log(1/\delta))\cdot 2^{O(B)} = 2^{O(B)}\poly(\log(1/\delta))$, since $\log m \le 2B$. Finally $B = \lceil n/H'_\ell\rceil$ by Section~\ref{sec:certparams}. For $\ell = \lceil (\log n)^\eta\rceil$ we have $H'_\ell \ge \ln \frac{t' + \ell + 2}{\ell + 2} \ge (1 - \eta)\ln\log n - O_\gamma(1)$.
\end{proof}
\section{Cancellation by random representatives}\label{sec:cancel}

The application of Theorem~\ref{thm:principle} is to $V=R'\phi_\theta(Z)$, the signed phase of an integer vector $Z$ with sign $R'$. If the representative is $(z_k,r_k)$, the product with the conjugate representative value is
\[
  R'\phi_\theta(Z)\overline{r_k\phi_\theta(z_k)}
     = R'r_k\phi_\theta(Z-z_k).
\]
The right side is the signed phase of a row computable without $\theta$. A trained weak hypothesis is a sequence of lookup tables and one sign. Algorithm~\ref{alg:table} describes a single run and the final selection using fresh examples.

\begin{lemma}[Cancellation weak learner]\label{lem:cancel}
There exist a uniform randomized log-cost RAM algorithm $\textsc{Cancel}$ (with a fixed sample-oracle-free evaluator), real constants $C_1, C_2, C_3 > 0$, and integers $d_1, d_2 \ge 0$ such that the following holds. For all integers $n, a \ge 1$ and $1 \le t \le n$, put $B = \lceil n/H_t\rceil$ and $\lambda_j = 3\,(2^{-a}/3)^{2^j}$, so that $\lambda_0 = 2^{-a}$, $\lambda_{j+1} = \lambda_j^2/3$ and $\lambda_j \ge 2^{-2^j(a+2)}$ for all integers $j \ge 0$. For every $\xi \in (0, 1)$, let $k = \lceil \log(1/\xi)\rceil$. When given dimension $n$ and prefix-free binary encodings of $a$, $t$ and $k$ on its parameter tape (encoding each integer $v \ge 0$ as $\ell = \lfloor \log\max(v, 1)\rfloor + 1$ ones, a $0$, and $v$ in $\ell$-bit little-endian binary), $\textsc{Cancel}$ runs under deterministic sample, coin, time, memory, output-length and evaluation-time caps independent of $Q$, using independent samples of an arbitrary law $Q$ of $(X, R)$ on $\{0, 1\}^n \times \{-1, 1\}$ and free fair coins. It always outputs $g : \{0, 1\}^n \to \{-1, 1\}$, given in a fixed binary format as a sign bit for $s \in \{-1, 1\}$, a prefix-free table count, and at most $t$ sorted tables. Each table records a block $D \subseteq [n]$ (an $n$-bit mask), a prefix-free width $b \ge 0$, a prefix-free entry count, and entries $(z, r) \in \mathbb{Z}^n \times \{-1, 1\}$ (each coordinate with $|z_i| < 2^b$ in $(b + 1)$-bit little-endian excess-$2^b$ binary, followed by a sign bit for $r$), strictly sorted lexicographically by the zero-padded restriction $z|_D$; evaluating $g(x)$ starts from $(x, 1)$, sequentially applies the keyed elimination step of Definition~\ref{def:elim} along the tables with zero-padded default $(k', 1)$ for missing keys $k'$, and multiplies the resulting sign by $s$. It satisfies the following guarantees:
\begin{enumerate}[label=(\alph*)]
\item For every law $Q$, if $|\mathbb{E}_Q R\,\phi_\theta(X)| \ge 2^{-a}$ for some $\theta \in \mathbb{R}^n$, then $\mathbb{E}_Q[R g(X)] \ge \lambda_t/2$ with probability at least $1 - \xi$.
\item Deterministically on every sample and coin trace (and hence for every $Q$), its samples, training time, peak memory and hypothesis length are at most $2^{2B + 2^{t+1}(a+2) + C_1 t}\allowbreak\cdot C_2 n^{d_1}\log(2/\xi)$ (including program sizes and parameter-tape length for training time and peak memory, and the evaluator program size for hypothesis length), and evaluating $g$ on any $x \in \{0, 1\}^n$ takes at most $C_3(n + 2^t a)^{d_2}$ bit operations (including the evaluator program size).
\end{enumerate}
\end{lemma}

\begin{algorithm}{Construct a table predictor: $\Cancel(a,t,\xi)$}\label{alg:table}
\textbf{Input.} Independent examples $(X,R)$, dimensions and parameters $a,t,\xi$. Use $B$, $\lambda_j$ as in Lemma~\ref{lem:cancel}, ordered blocks $D_j$ of size at most $\lceil B/(j+1)\rceil$, and $U=2^{2B+t+2}$.\\
\textbf{Output.} A sign predictor encoded by the selected tables and an overall sign.
\begin{enumerate}
\item Set $k=\lceil\log(1/\xi)\rceil$ and perform $N=2^{11t}(k+1)$ independent runs. In each run start with the identity vector map $Z_0$ and the constant sign $g_0=1$. For each stage $j=0,\ldots,t-1$ in increasing order, create an empty table and execute the following steps.
\begin{enumerate}
\item Draw $M_j=\lceil8U/\lambda_j^2\rceil$ independent examples. Transform each to $(Z_j(X),Rg_j(X))$ using the completed tables. Insert a row only at its key's first occurrence.
\item For an unseen key use the key padded with zeros as its vector and sign $+1$, implemented on demand. For the key $u=Z_j(x)|_{D_j}$, set $Z_{j+1}(x)=Z_j(x)-z_u$ and $g_{j+1}(x)=g_j(x)r_u$.
\end{enumerate}
\item On one independent validation batch of $32\lambda_t^{-2}\lceil\log(8N\,2^k)\rceil$ examples, estimate the correlations of all $2N$ signed candidates $\pm g_t$ and return the best.
\end{enumerate}
At prediction, start with the query vector and sign one, apply one lookup, subtraction and sign multiplication per stage, then multiply by the selected overall sign.
\end{algorithm}

\begin{proof}
\textbf{Blocks and invariants.} Partition $[n]$ into consecutive blocks $D_0, \dots, D_{t-1}$ with $|D_j| \le \lceil B/(j + 1)\rceil$; this is possible since $\sum_{j < t} B/(j + 1) = B H_t \ge n$, and empty terminal blocks are allowed. The algorithm maintains maps $Z_j : \{0, 1\}^n \to \mathbb{Z}^n$ and $g_j : \{0, 1\}^n \to \{-1, 1\}$, with $Z_0(x) = x$ and $g_0 \equiv 1$, satisfying
\begin{equation}\label{eq:2}
Z_j(x)_i = 0 \quad\text{for } i \in D_0 \cup \dots \cup D_{j-1}, \qquad |Z_j(x)_i| \le 2^j \quad\text{for all } i.
\end{equation}

\textbf{One stage.} At stage $j < t$, let $\mathcal{D}_j$ be the law of $(Z_j(X), R g_j(X))$ with $(X, R) \sim Q$, given the tables built so far. Use the key $\kappa_j(z) = z|_{D_j}$ and the default that pads with zeros. By~\eqref{eq:2} the number of keys is at most
\[
(2^{j+1} + 1)^{\lceil B/(j+1)\rceil} \le 2^{(j+2)(B/(j+1) + 1)} \le 2^{2B + t + 1} < U := 2^{2B + t + 2}.
\]
Draw $M_j = \lceil 8U/\lambda_j^2\rceil$ fresh samples and map them to $(Z_j(X_i), R_i g_j(X_i))$. By Theorem~\ref{thm:principle}(g), these are independent samples of $\mathcal{D}_j$. Build the first-representative table, and set
\[
Z_{j+1}(x) = Z_j(x) - z_k, \qquad g_{j+1}(x) = g_j(x)\, r_k, \qquad k = \kappa_j(Z_j(x)).
\]
Every representative satisfies~\eqref{eq:2} at level $j$, so~\eqref{eq:2} holds at level $j + 1$. Moreover, the new pair $(Z_{j+1}(X), R g_{j+1}(X))$ is the elimination step $E_{\tau_j}$ applied to $(Z_j(X), R g_j(X))$, and $Z_t \equiv 0$.

\textbf{Correlation along a run.} Fix $\theta$ with $|C_0| \ge \lambda_0$, where $C_j = \mathbb{E}[R g_j(X)\phi_\theta(Z_j(X))]$ is computed with the earlier tables fixed. If $|C_j| \ge \lambda_j$, then $(M_j + 1)|C_j|^2 \ge 8U$, and at most $U$ keys have positive probability. By Theorem~\ref{thm:principle}(f), conditional on the earlier stages, $|C_{j+1}| \ge |C_j|^2/3 \ge \lambda_{j+1}$ with probability at least $2^{-11}$. By induction, a run reaches $|C_t| \ge \lambda_t$ with probability at least $2^{-11t}$. Since $Z_t \equiv 0$, $C_t = \mathbb{E}[R g_t(X)]$ is real, so one of $\pm g_t$ has correlation at least $\lambda_t$. The analysis uses one fixed frequency throughout, which the algorithm never needs.

\textbf{Repetition and validation.} Perform $N = \lceil 2^{11t}\ln(2/\xi)\rceil$ independent runs. With probability at least $1 - \xi/2$ some run succeeds. On one fresh batch of $\lceil 32\lambda_t^{-2}\ln(8N/\xi)\rceil$ samples, estimate the correlations of all $2N$ candidates $\pm g_t$ to within $\lambda_t/4$, and return the best. By Lemma~\ref{lem:hoeffding} and a union bound, the returned $g$ has $\mathbb{E}[R g(X)] \ge \lambda_t/2$ except with probability $\xi/2$.

\textbf{Resources.} Each stage uses $M_j \le 2^{2B+t+5}\lambda_{t-1}^{-2} + 1 \le 2^{2B+t+5+2^t(a+2)}$ samples. There are $t$ stages in each of $N$ runs, and the validation batch has $O(\lambda_t^{-2}(t + \log(2/\xi))) \le 2^{2^{t+1}(a+2)} O(t + \log(2/\xi))$ samples. Every run, successful or not, executes the same capped loops. Entries of stored vectors are integers of modulus at most $2^t$, so Theorem~\ref{thm:principle}(h) applies with $b = t + 2$: each table is built in $O(M_j\log M_j \cdot nt)$ bit operations and stored in $O(M_j nt)$ bits, and mapping one sample through $j$ tables costs $O(jnt\log M)$ bit operations, where $M = \max_j M_j$. Counters and indices have $O(\log M)$ bits. The validation estimates are rationals with $O(\log M + \log N)$ bits and are compared exactly. Hence training time and peak memory are polynomial in the number of samples and $n$. To evaluate $g$, run the $t$ stages, at cost $O(t\, nt\log M) = \poly(n, 2^t a)$, since $\log M \le 2B + t + 5 + 2^t(a + 2)$. All bounds hold for every $Q$.
\end{proof}

\begin{remark}[Block schedule]\label{rem:schedule}
The schedule $|D_j| \approx B/(j + 1)$ keeps every key within $2^{2B + O(t)}$ values while the coordinate bound doubles at each stage. With $t$ stages it covers $B H_t \approx B\ln t$ coordinates. The number of stages is limited by the correlation budget $2^t(a + 2)$. When $a \le n^{1-\Omega(1)}$, $t$ may be as large as $\Theta(\log n)$, which gives the exponent $n/\log\log n$. For Boolean parities there is no growth, and the corresponding exponent is $n/\log n$~\cite{ph:bkw,ph:kmv}.
\end{remark}

\smalltitle{Bit complexity of the parameters.}
All parameters are computed exactly with integer arithmetic. $H_t$ is a rational number with denominator dividing $t!$, of $O(t\log(t+1))$ bits, so $B=\lceil n/H_t\rceil$ is computed by integer division. In fact $\lambda_j^{-1}=2^{a2^j}3^{2^j-1}$ is an integer of $O(2^j(a+2))$ bits. Thus $U$, $M_j=8U\lambda_j^{-2}$, and the repetition and validation caps in Algorithm~\ref{alg:table} can be computed exactly, using the bit lengths of integers for the rounded binary logarithms. The accuracy of the validation is established using $\lambda_t$, but the selection compares only the empirical correlations of the candidates.

\section{Certifying small correlation under random labels}\label{sec:cert}

A design is a list of Boolean input rows, with repetitions allowed. The design may be arbitrary. We certify an upper bound on the empirical correlation of its labels with every phase. The criterion for issuing the certificate is sound for all labels. We use random labels only to prove that this procedure usually succeeds under the null distribution. The idea is to build all short tuples of rows, then repeatedly form differences inside small groups. Keeping \emph{all} ordered pairs within each group makes the inequality used to certify soundness deterministic. The null calculation must account both for dependencies created by pairing and for reuse of the original labels.

The analysis below gives the shorter classifier through the hybrid reduction in Section~\ref{sec:hybrid}. The completeness calculation is given in Appendix~\ref{app:cert}. The use of sums to amplify a sample goes back to Lyubashevsky~\cite{ph:lyub}.

\subsection{Lists, keys and capacities}\label{sec:certparams}
Fix $\gamma\in(0,1)$ and integers $a,\ell$ with $1\le a\le n^{1-\gamma}$ and $1\le\ell\le(\gamma/4)\log n$. Define
\begin{gather*}
 t=\lfloor(\gamma/2)\log n\rfloor,\qquad c_j=\ell+j+2\ (0\le j<t),\qquad H'_\ell=\sum_{j<t}\frac1{c_j},\qquad B=\lceil n/H'_\ell\rceil,\\
 m=2^{\lceil4B/2^\ell\rceil},\qquad L=\lceil4B/\log m\rceil\le2^\ell,\qquad U=2^{B+c_{t-1}},\qquad h=L2^t,\\
 \Delta=2^{-(aL+8)2^t},\qquad V=16U/\Delta,\qquad q=2^{\lceil\log(n^3/\Delta)\rceil},\qquad N_0=m^L,\qquad N_j=(32q)^jN_0 .
\end{gather*}
Here $t$ and $H'_\ell$ are the quantities $t'$ and $H'_\ell$ of Theorem~\ref{thm:master}(b). Let $D_0,\dots,D_{t-1}$ be consecutive blocks covering $[n]$ with $|D_j|\le\lceil B/c_j\rceil$. This is possible since $\sum_jB/c_j=BH'_\ell\ge n$.

\begin{lemma}[Parameter facts]\label{lem:params}
For every $\gamma \in (0, 1)$, there exists $n_0(\gamma)$ such that for all $n \ge n_0(\gamma)$ and all integers $a, \ell$ with $1 \le a \le n^{1-\gamma}$ and $1 \le \ell \le (\gamma/4)\log n$ (with the $O(\log n)$ constant and all $o(B)$ rates depending only on $\gamma$ as $n \to \infty$, uniformly over valid $a, \ell$):
\begin{enumerate}[label=(\alph*)]
\item $\ln\frac{t + \ell + 2}{\ell + 2} \le H'_\ell \le \ln(t + 2)$, so $n/\ln(t + 2) \le B \le n/H'_\ell + 1$;
\item $\log(1/\Delta) \le 9 n^{1-\gamma/4}$, $\log q \le 10 n^{1-\gamma/4}$, and $t\log(32q) = o(B)$;
\item $\log U = B + O(\log n)$ and $\log V = B + o(B)$;
\item $4B \le \log N_0 \le 6B + 1$ and $\log N_t \le 6B + o(B)$;
\item $N_0/V \ge n^3 q$, so $N_j/V \ge q$ for all $0 \le j \le t$; and $r := \max(2^t, \lceil 10\log N_t\rceil) \le q$;
\item $L\log h \le n^{\gamma/4}\log n = o(B)$.
\end{enumerate}
\end{lemma}

Here $L$ and $h$ count the original row occurrences in an initial and a final slot, respectively. The quantity $\Delta$ is the final threshold, $V$ controls the cutoff for discarding small buckets, and $q$ controls the bin capacities. The proof of Lemma~\ref{lem:params} is given in Appendix~\ref{app:cert}; Algorithm~\ref{alg:cert} gives the construction.

\begin{algorithm}{Certify small empirical correlation with all phases: $\Cert$}\label{alg:cert}
\textbf{Input.} A batch of $m$ signed Boolean rows $(x_i,y_i)_{i\le m}$, parameters from Section~\ref{sec:certparams}, and the prescribed hash seeds.\\
\textbf{Output.} A certificate of Theorem~\ref{thm:cert}(a), or no certificate.
\begin{itemize}[nosep]
\item \emph{Level $0$.} There are $N_0$ slots, indexed by the ordered $L$-tuples $(i_1,\dots,i_L)\in[m]^L$, repetitions allowed. Slot $(i_1,\dots,i_L)$ carries the vector $\sum_lx_{i_l}\in\Z^n$ and the label $\prod_ly_{i_l}$.
\item \emph{Invariant at level $j$.} There are $N_j$ slot positions, some empty. Every occupied slot carries a label in $\{\pm1\}$ and a vector that vanishes on $D_0\cup\dots\cup D_{j-1}$ and has entries of modulus at most $2^jL\le2^{j+\ell}$.
\item \emph{Stage $j<t$.} Group the occupied slots by their key, the restriction of the vector to $D_j$. There are at most $(2^{j+\ell+1}+1)^{\lceil B/c_j\rceil}\le2^{B+c_j}\le U$ keys.
\begin{enumerate}[nosep]
\item Discard every bucket of size $b<N_j/V$. At most $UN_j/V$ slots are discarded.
\item In each remaining bucket ($b\ge N_j/V\ge q$), let $r_b$ be the least power of two with $r_b\ge b/q$, so $b/q\le r_b<2b/q$. Assign each slot to the bin given by the first $\log r_b$ bits of its stage-$j$ hash string. If some bin receives more than $4q$ slots, stop with no certificate (\emph{overflow}).
\item In each bin $G$, for every ordered pair $(\sigma,\sigma')\in G\times G$, \emph{including} $\sigma=\sigma'$, create a level-$(j+1)$ slot. Its vector is $v_\sigma-v_{\sigma'}$ and its label is $y_\sigma y_{\sigma'}$, where $y_\sigma$ denotes the label of slot $\sigma$. Order the bins by key and bin index, and give each bin a block of $(4q)^2$ positions. There are at most $2N_j/q$ bins, so $N_{j+1}=32qN_j$ positions suffice.
\end{enumerate}
All grouping, ordering, hashing and discarding uses only indices, vectors and hash values, never labels.
\item \emph{Output.} At level $t$ all vectors vanish, because the blocks cover $[n]$. Let $C_t=N_t^{-1}\sum_\sigma y_\sigma$, the sum over occupied final slots. Issue a certificate if no overflow occurred and $C_t<\Delta$.
\end{itemize}
\end{algorithm}

The stage-$j$ hash strings are $r$-wise independent and uniform, with $r$ as in Lemma~\ref{lem:params}(e), and the stages use independent seeds. Section~\ref{sec:seeds} gives an explicit family.

\begin{theorem}[Certificates for random labels]\label{thm:cert}
Using the explicit hash family of Section~\ref{sec:seeds} (with seed length $t r d_*$, where $d_*$ is the least power of two with $d_* \ge \log(2N_t)$), the following hold with a single uniform deterministic (sample-oracle-free) log-cost RAM program for $\textsc{Cert}$ and absolute constants $C_{\mathrm{cost}}, C_B, C_{\mathrm{seed}} > 0$ and integers $d_{\mathrm{cost}}, d_{\mathrm{seed}} \ge 0$ (all independent of $\gamma, n, a, \ell$). For every $\gamma \in (0, 1)$, there exists an integer $n_0(\gamma) \ge 0$ such that for all integers $n \ge n_0(\gamma)$ and $a, \ell$ with $1 \le a \le n^{1-\gamma}$ and $1 \le \ell \le (\gamma/4)\log n$:
\begin{enumerate}[label=(\alph*)]
\item \emph{Soundness.} For every input $(x, y) \in (\{0, 1\}^n \times \{-1, 1\})^m$ and every seed, if $\textsc{Cert}$ issues a certificate then
\[
\sup_{\theta \in \mathbb{R}^n} \Bigl|\frac{1}{m}\sum_{i=1}^m y_i \phi_\theta(x_i)\Bigr| < 2^{-a}.
\]
\item \emph{Completeness.} For every fixed design $x_1, \dots, x_m \in \{0, 1\}^n$, independent fair signs $y_i \in \{-1, 1\}$, and an independent uniformly random seed, a certificate is issued with probability at least $1 - n^{-3}$ over the labels and the seed.
\item \emph{Cost.} Given the $t r d_*$-bit seed (on the read-only data tape) and the canonical encoding of $(n, a, \ell, t, x, y)$ (self-delimiting binary encodings of $n, a, \ell, t$, followed by $x$ and $y$, on the read-only input tape), this program decides whether $\textsc{Cert}$ issues a certificate (covering both production and deterministic verification given the seed) in at most $C_{\mathrm{cost}}(N_t + n)^{d_{\mathrm{cost}}} \le 2^{C_B B}$ bit operations and bits of peak memory (work memory, emitted output, loop counters, and program size, excluding the read-only input and seed tapes, in the log-cost RAM model of Section~\ref{sec:resources}). The seed has at most $C_{\mathrm{seed}} n^{d_{\mathrm{seed}}}$ bits.
\end{enumerate}
\end{theorem}

\subsection{A deterministic inequality for every frequency}
Fix $\theta$. At level $j$ let $\Sigma_j=\sum_\sigma y_\sigma\phi_\theta(v_\sigma)$ over occupied slots, and $C_j=\Sigma_j/N_j$. At level $0$,
\[
 \Sigma_0=\sum_{(i_1,\dots,i_L)}\prod_ly_{i_l}\phi_\theta(x_{i_l})=\Big(\sum_iy_i\phi_\theta(x_i)\Big)^L,
\qquad\text{so}\qquad C_0=\wh c(\theta)^L,
\]
where $\wh c(\theta)=\frac1m\sum_iy_i\phi_\theta(x_i)$. For a bin $G$ let $z_G=\sum_{\sigma\in G}y_\sigma\phi_\theta(v_\sigma)$. The slots created from $G$ contribute exactly
\[
 \sum_{\sigma,\sigma'\in G}y_\sigma y_{\sigma'}\phi_\theta(v_\sigma)\ol{\phi_\theta(v_{\sigma'})}=|z_G|^2
\]
to $\Sigma_{j+1}$, because the phase of a difference is a product with a conjugate. By Cauchy--Schwarz over at most $2N_j/q$ bins, accounting for at most $UN_j/V$ discarded slots,
\[
 \Sigma_{j+1}\ge\frac q{2N_j}\Big(\max\{0,|\Sigma_j|-UN_j/V\}\Big)^2,\qquad\text{so}\qquad
 C_{j+1}\ge\frac1{64}\big(\max\{0,|C_j|-U/V\}\big)^2 .
\]
Suppose $|\wh c(\theta)|\ge2^{-a}$ and put $b_j=2^{-(aL+8)2^j+8}$, so $b_0=2^{-aL}$. We show by induction that $|C_j|\ge b_j$ for $0\le j\le t$. For $j=0$, $|C_0|=|\wh c(\theta)|^L\ge b_0$. For $j\ge1$, $C_j$ is real and nonnegative by Lemma~\ref{lem:pairing}(a). If $|C_j|\ge b_j$, then $U/V=\Delta/16\le b_t/2\le b_j/2$ gives $C_{j+1}\ge(b_j/2)^2/64=b_j^2/256=b_{j+1}$. Thus $C_t\ge b_t=2^8\Delta>\Delta$. At level $t$ all vectors vanish, so $C_t$ does not depend on $\theta$, and no certificate is issued. If an overflow occurs, no certificate is issued either. The supremum over $\theta$ is attained by compactness modulo $\Z^n$. This proves Theorem~\ref{thm:cert}(a). The verifier needs no frequency, no approximation of real numbers, and no probabilistic check.

\subsection{Completeness and cost: overview}
Completeness and cost are proved in Appendix~\ref{app:cert}; we summarize the argument and the accounting. Completeness is analyzed for a modified process that empties all later levels after an overflow, and it has three steps.
\begin{itemize}[nosep]
\item \emph{Overflow.} By $r$-wise independence of each stage's hash, which is independent of the current list of slots, a bin receives more than $4q$ slots with probability at most $3^{-r}$; a union bound over all bins and stages gives probability at most $N_t^{-13}$.
\item \emph{Nonnegativity.} The final statistic of the modified process is a sum of squares, $N_tC_t=\sum_G(\sum_{\sigma\in G}y_\sigma)^2$ over the last bins, by Lemma~\ref{lem:pairing}(a) with $\chi\equiv1$. So Markov's inequality applies.
\item \emph{Expectation.} The occupied slots, bins and ancestry are determined without using labels, so under fair labels a final slot has expected label $1$ if every row index occurs an even number of times among its $h=L2^t$ row occurrences, and $0$ otherwise. Slots of the first kind are of two types. \emph{Type~1}: the binary tree of the slot repeats a level-$0$ slot (a repeated leaf); this happens through diagonal pairs and through distinct slots that share a leaf, and is controlled by a linear recursion over the stages. \emph{Type~2}: the $2^t$ leaves are distinct level-$0$ slots, but row indices repeat evenly, within one $L$-tuple or across tuples; this is controlled by the probability that a tree survives all stages, times the probability $(h/m)^{h/2}$ that $h$ uniform row indices form an even multiset.
\end{itemize}
Two kinds of reuse are therefore kept apart: repeated leaves, which are repeated $L$-tuples, and repeated row indices, which occur also inside one tuple and across distinct tuples. Soundness needs none of this: it holds for every input and every seed, for every real frequency, and needs no approximation of real numbers. All loops have deterministic caps, an overflow stops the run without a certificate, and the cost bound of Theorem~\ref{thm:cert}(c) includes forming tuples, sorting by key, hashing, pairing, the counters and the seed.

\subsection{Strong refutation of comparator classes}\label{sec:refute}
A certificate concerns an arbitrary design, so it requires the uniform quantity $W=\max_\mu W_\mu$ of Theorem~\ref{thm:duality}(c).

\begin{corollary}[Strong refutation]\label{cor:refute}
For every $\gamma \in (0, 1)$ there exists $n_0(\gamma)$ such that for all integers $n \ge n_0(\gamma)$ and $\ell$ with $1 \le \ell \le (\gamma/4)\log n$, every nonempty class $\mathcal{F}$ of functions $\{0, 1\}^n \to \{-1, 1\}$, and every $\eta \in (0, 1/2]$ with $a = a_{\mathcal{F}}(\eta) \le n^{1-\gamma}$, the following hold with the Section~\ref{sec:certparams} parameters (in particular $m = 2^{\lceil 4B/2^\ell\rceil}$) and the explicit seed family of Section~\ref{sec:seeds}. For every design $x_1, \dots, x_m \in \{0, 1\}^n$ (repetitions allowed) and independent fair labels $y_1, \dots, y_m \in \{-1, 1\}$, with probability at least $1 - n^{-3}$ over the labels and the uniform seed, $\textsc{Cert}$ issues a certificate. Whenever $\textsc{Cert}$ issues a certificate (for any labels $y_1, \dots, y_m \in \{-1, 1\}$ and any seed), every $f \in \mathcal{F}$ agrees with at most a $\frac{1}{2} + \frac{\eta}{8}$ fraction of the labels.
\end{corollary}
\begin{proof}
Let $F$ attain $W(f, \eta/8) \le W_{\mathcal{F}}(\eta)$, and expand $F = \sum_\nu c_\nu \phi_{\theta_\nu}$ with $\sum_\nu |c_\nu| = \|F\|_\Phi$. On certification, $|\frac{1}{m}\sum_i y_i f(x_i)| \le \|F\|_\Phi\, 2^{-a} + \frac{\eta}{8} \le \frac{\eta}{16} + \frac{\eta}{8} < \frac{\eta}{4}$.
\end{proof}

\subsection{From a certificate test to a short predictor}\label{sec:hybrid}
We now leave the null experiment. Let $(X,R)$ have any joint distribution of a Boolean row and a sign. Let $\mathrm{Test}$ run $\Cert$ with a fresh seed and accept if and only if it does not issue a certificate. Thus acceptance means that the test did not rule out a substantial correlation. The following hybrid argument, an instance of the refutation-to-learning reduction of Kothari and Livni~\cite{ph:kl} (see also~\cite{ph:vadhan}), turns a gap in acceptance probabilities into a weak predictor.

\begin{lemma}[From refutation to weak learning]\label{lem:hybrid}
Let $n, m \ge 1$ be integers and let $a \ge 1$. Let Test be a randomized algorithm that reads $m$ labeled rows and a uniform seed of $|\mathrm{seed}| \ge 0$ bits (with any internal randomness folded into the seed, encoded canonically as $L = m(n + 1) + |\mathrm{seed}|$ bits: each row as $n$ input bits plus one sign bit, followed by the seed), outputs ACCEPT or REJECT, and runs deterministically given the seed on an oracle-free log-cost RAM with deterministic loop caps (as in Section~\ref{sec:resources}) in worst-case time at most a nonnegative integer $T_{\mathrm{test}}$ (including program size), where $T_{\mathrm{test}} \ge \sum_{k=0}^{L-1} \ell(k)$ with $\ell(0) = 1$ and $\ell(k) = \lfloor \log k \rfloor + 1$ for $k \ge 1$. Suppose that for every law $Q$ of $(X, R)$ on $\{0, 1\}^n \times \{-1, 1\}$, with probabilities over both the $m$ rows and the uniform seed:
\begin{enumerate}[label=(\roman*)]
\item if $\sup_\theta |\mathbb{E}_Q R\phi_\theta(X)| \ge 2^{1-a}$, then Test accepts $m$ i.i.d.\ rows of $Q$ with probability at least $3/4$;
\item Test accepts $m$ rows $(X_i, \zeta_i)$, with $X_i$ i.i.d.\ from the marginal of $Q$ and $\zeta_i$ independent fair signs, with probability at most $1/4$.
\end{enumerate}
Then there is a weak learner with parameters $(a, 1/(4m))$ in the sense of Definition~\ref{def:wl}. For every $\eta \in (0, 1)$, it uses $O(m^2\log(2m/\eta))$ samples and $O(m^3\log^2(2m/\eta))\, T_{\mathrm{test}}$ time. Its hypotheses have description length $m(n + 1) + |\mathrm{seed}| + O(\log(2m))$, and each evaluation takes time $O(T_{\mathrm{test}})$ and equals one run of Test: every output hypothesis takes values in $\{-1, 1\}$ and has the form $x \mapsto s\bigl(2\,\mathbf{1}[\text{Test accepts } (r'(x), \mathrm{seed})] - 1\bigr)$ for some fixed $s \in \{-1, 1\}$, index $i \in [m]$, label $r_0 \in \{-1, 1\}$, seed, and $m$-row tuple whose $i$-th row is replaced by $(x, r_0)$ to form $r'(x)$. All implicit $O(\cdot)$ constants are absolute and independent of $n, m, |\mathrm{seed}|, T_{\mathrm{test}}, a, \text{Test}, \eta$, and $Q$.
\end{lemma}

Algorithm~\ref{alg:hybrid} gives the construction. Its analysis is in Appendix~\ref{app:hybrid}.

\begin{algorithm}{Weak prediction from a certificate test}\label{alg:hybrid}
\textbf{Input.} Samples $(X,R)$, test $\mathrm{Test}$ on batches of $m$ rows satisfying the conditions of Lemma~\ref{lem:hybrid}, and failure budget $\eta$.\\
\textbf{Output.} A sign predictor described by $m-1$ signed rows, an insertion position, a bit and a seed.
\begin{enumerate}
\item Set $k_\eta=\lceil\log(1/\eta)\rceil$ and $R_0=2(k_\eta+1)$. For each position $i\in[m]$, construct $R_0$ independent candidates having that position, each with a fresh test seed and a fair bit $b$.
\item Store fresh genuine rows before $i$ and fresh input rows with independent fair signs after $i$. For an input $x$, let $A_\pm(x)$ indicate acceptance by the test when $(x,\pm1)$ is inserted at $i$. Use $g(x)=2A_+(x)-1$ if $b=0$, and $g(x)=1-2A_-(x)$ if $b=1$.
\item On one independent validation sample of $128m^2\lceil\log(4mR_0\,2^{k_\eta})\rceil$ rows, estimate all candidate correlations. Return a maximizing candidate.
\end{enumerate}
\end{algorithm}

The selected predictor stores no intermediate lists. Evaluating it uses a single call to the test.

\begin{corollary}[The certificate weak learner]\label{cor:certwl}
For every $\gamma \in (0, 1)$ there exists $n_0(\gamma)$ such that for all integers $n \ge n_0(\gamma)$ and $a, \ell$ with $1 \le a \le n^{1-\gamma}$ and $1 \le \ell \le (\gamma/4)\log n$, and with $B$ and $m$ as in Section~\ref{sec:certparams}, there is a weak learner with parameters $(a, 1/(4m))$ in the sense of Definition~\ref{def:wl}. For every $\eta \in (0, 1)$ it uses $O(m^2\log(m/\eta))$ samples and training time $2^{O(B)}\poly(1 + \log(1/\eta))$, and its hypotheses have at most $m(n + 1) + \poly(n)$ bits. Each hypothesis is evaluated in time $2^{O(B)}$, uniformly in $\eta$. All implicit constants and polynomial degrees are absolute, independent of $\gamma, n, a, \ell, \eta$.
\end{corollary}
\begin{proof}
Let Test run $\textsc{Cert}$ with parameter $a$ and a fresh seed, and accept if and only if no certificate is issued. For condition~(i) of Lemma~\ref{lem:hybrid}, suppose $|\mathbb{E}_Q R\phi_\theta(X)| \ge 2^{1-a}$ with argument $\alpha$. Then $\Re(e^{-\mathrm{i}\alpha}\hat{c}(\theta))$ is an average of $m$ independent variables in $[-1, 1]$ with mean at least $2^{1-a}$. By Lemma~\ref{lem:hoeffding}, $|\hat{c}(\theta)| < 2^{-a}$ with probability at most $e^{-m 4^{-a}/2} \le 1/4$, because $\log m \ge 4B/2^\ell \ge 4n^{1-\gamma/4}/\log\log n \gg 2a + 2$. Otherwise soundness forbids a certificate. For condition~(ii), completeness gives rejection with probability at least $1 - n^{-3} \ge 3/4$ on every fixed design, hence also on a random one. The test runs in time $\poly(N_t, n) = 2^{O(B)}$ by Theorem~\ref{thm:cert}(c).
\end{proof}

\section{Why halfspace compositions admit the required representation}\label{sec:compositions}

We now bound the parameter that drives Theorem~\ref{thm:master}. A halfspace has a small exact phase representation. We first establish the single-halfspace bound, then bound the joint number of magnitude scales across several halfspaces. The resulting product estimate and a polynomial approximation of the outer function suffice for all three classes in the main learning guarantee stated in the introduction.

Table~\ref{tab:compositions} summarizes the representation bounds, including the dependence on approximation error needed for Theorem~\ref{thm:compositions}.

\begin{inlinetable}
\captionof{table}{Phase weight of halfspace compositions, where $J(j)=j\log(2n/j)+j\log\log(4n)$, $D=C\sqrt{kL}$ and $d=\min\{s,\lceil C\sqrt{s}\log(2/\eta)\rceil\}$ (with integer rounding for $D$). The second upper bound assumes $k\le n$; for the degree-dependent bounds take $0<\eta\le1/2$ and the indicated degree at most $n$. Otherwise one can use the universal bound $\log W\le n/2$. The second upper bound also applies to threshold circuits with $k$ gates. The lower bounds hold under a suitable marginal, for $k\le n$ and $s\le n^2/2$ as applicable, at $\eta=1/10$ except for the first row, which holds for every $\eta<1$. A dash indicates that no separate bound is stated. See Corollaries~\ref{cor:trees}, \ref{cor:formula} and Theorems~\ref{thm:paths}, \ref{thm:halfspace-lb}, \ref{thm:tensor} and~\ref{thm:lower}.}
\label{tab:compositions}
\medskip
\small
\renewcommand{\arraystretch}{1.25}
\begin{tabularx}{\linewidth}{@{}>{\raggedright\arraybackslash}Xll@{}}
\toprule
Class & Upper bound on $\log W(f,\eta)$ & Worst-case lower bound\\
\midrule
Single halfspaces & $\log n+\log\log n+O(1)$ & $\log((1-\eta)n)-O(1)$\\
Functions of $k$ halfspaces and depth-$k$ trees
 & $O(J(k))$ & $\Omega(k\log(2n/k))$\\
Trees of depth $k$ with $M$ leaves & $O(L+J(D))$, $L=\log(M/\eta)$ & ---\\
Intersections and unions of $k$ halfspaces
 & $O(L+J(D))$, $L=\log(1/\eta)$ & $\Omega(\sqrt k)$\\
De Morgan formulas with $s$ leaves & $O(d\log(es/d)+J(d))$ & $\Omega(\sqrt s\log(2n/\sqrt s))$\\
Majorities of $k$ halfspaces & --- & $\Omega(k)$\\
\bottomrule
\end{tabularx}
\end{inlinetable}

\subsection{A single halfspace}
\begin{lemma}[A halfspace has small phase weight]\label{lem:halfspace}
There is an absolute constant $C_P$ such that, with $P = C_P n\log(2n)$, every halfspace $h$ on $\{0, 1\}^n$ satisfies $\|h\|_\Phi \le P$, $\|\mathbf{1}[h = 1]\|_\Phi \le P$ and $\|\mathbf{1}[h = -1]\|_\Phi \le P$.
\end{lemma}

\begin{proof}
\textbf{Integer weights.} Let $h(x) = \sgn(w \cdot x - b)$. Lowering $b$ slightly does not change $h$ on the finite cube and makes $w \cdot x - b \ne 0$ everywhere. After rescaling, $h(x)\,(x, 1) \cdot (w, -b) \ge 1$ for all $x$. The polyhedron $\{v \in \mathbb{R}^{n+1} : h(x)\,(x, 1) \cdot v \ge 1\;\forall x\}$ is nonempty. It contains no line, since the vectors $(x, 1)$ span $\mathbb{R}^{n+1}$. Hence it has a vertex $v$, determined by $n + 1$ linearly independent tight constraints $M v = \mathbf{1}$, where the rows of $M$ are vectors $h(x)(x, 1) \in \{0, \pm 1\}^{n+1}$. By Cramer's rule, $v' = |\det M|\, v$ is an integer vector whose entries are $\pm\det M_i$, where $M_i$ is $M$ with its $i$-th column replaced by $\mathbf{1}$. By Hadamard's inequality each $|\det M_i| \le (n + 1)^{(n+1)/2}$. The integer affine function $L(x) = (x, 1) \cdot v'$ satisfies $h(x)L(x) \ge |\det M| \ge 1$ and $|L(x)| \le (n + 1)^{(n+3)/2} =: Q_0$.

\textbf{Modular Fourier expansion.} Let $q$ be an odd integer with $2Q_0 < q \le 4Q_0 + 1$, so $\log q = O(n\log(2n))$. For integers $v$ with $1 \le |v| \le Q_0$, we have $v > 0$ if and only if the residue of $v$ modulo $q$ lies in $I = \{1, \dots, (q - 1)/2\}$. Fourier inversion on $\mathbb{Z}/q\mathbb{Z}$ gives $\mathbf{1}_I(v \bmod q) = \sum_{r=0}^{q-1} d_r e^{2\pi\mathrm{i}rv/q}$, where
\[
d_r = \frac{1}{q}\sum_{j \in I} e^{-2\pi\mathrm{i}rj/q}, \qquad |d_0| \le \tfrac{1}{2}, \qquad |d_r| \le \frac{1}{2\min(r, q - r)} \quad (1 \le r < q).
\]
The bound on $d_r$ follows from the geometric sum and $\sin(\pi y) \ge 2y$ on $[0, 1/2]$. Thus $\sum_r |d_r| \le \frac{3}{2} + \ln q$. Writing $L(x) = w' \cdot x + b'$, each term is $e^{2\pi\mathrm{i}rb'/q}\phi_{rw'/q}(x)$. Hence $\|\mathbf{1}[h = 1]\|_\Phi = \|\mathbf{1}[L > 0]\|_\Phi \le \frac{3}{2} + \ln q$. The other two functions are $1 - \mathbf{1}[h = 1]$ and $2\mathbf{1}[h = 1] - 1$. The modulus is exponentially large, but no algorithm ever uses these frequencies.
\end{proof}

\subsection{Counting score scales that can occur simultaneously}\label{sec:scale}
A product of $j$ halfspaces has weight at most $P^j$ by Lemma~\ref{lem:halfspace}. For deep trees we can strengthen the bound. Expanding each gate independently pays for every tuple of magnitude scales, including many that no input can realize. We now bound their joint number, without any bound on the coefficients.

\begin{lemma}[Simultaneous magnitudes]\label{lem:scale}
There is an absolute constant $C > 0$ such that the following holds for all integers $n \ge 1$ and $k \ge 0$. Let $L_1, \dots, L_k$ be real affine functions on $\{0, 1\}^n$ and $\mathcal{X} \subseteq \{0, 1\}^n$ a set on which all of them are nonzero. Put $N = n + 1$, $m = \lceil 16N\log(2N)\rceil$ and $r = \lceil \log(4m)\rceil$. Then
\[
\#\bigl\{(\lfloor \log|L_i(x)|\rfloor)_{i=1}^k : x \in \mathcal{X}\bigr\} \;\le\; r^k \binom{m + k}{k} \;\le\; (C\log(2n))^k \binom{\lceil C(n + 1)\log(2n)\rceil + k}{k}.
\]
No bound on the coefficients of the $L_i$ is needed.
\end{lemma}

\begin{proof}
\textbf{Residue classes.} Split the realized exponent vectors into at most $r^k$ classes according to their residues modulo $r$, coordinatewise. Fix one class $B \subseteq \mathbb{Z}^k$. Call a sequence $e^{(1)}, \dots, e^{(h)}$ in $B$ \emph{ascending} if for every $l \ge 2$ some coordinate $i = i(l)$ satisfies $e^{(l)}_i > e^{(l')}_i$ for all $l' < l$. Let $h(B)$ be the maximum length of an ascending sequence.

\textbf{Height is less than $m$.} Suppose there is an ascending sequence of length $m$. Choose $x^{(l)} \in \mathcal{X}$ realizing $e^{(l)}$, and let $y^{(l)} = (x^{(l)}, 1) \in \{0, 1\}^N$. We claim the $2^m$ subset sums of $y^{(1)}, \dots, y^{(m)}$ are distinct. Otherwise $\sum_l c_l y^{(l)} = 0$ for some nonzero $c \in \{-1, 0, 1\}^m$. Let $l^*$ be the last index with $c_{l^*} \ne 0$. If $l^* = 1$ this is impossible, because the last coordinate of $y^{(1)}$ is $1$. Otherwise let $i = i(l^*)$, and note that $L_i(x) = \langle \omega, (x, 1)\rangle$ for some $\omega \in \mathbb{R}^N$. Then $\sum_{l \le l^*} c_l L_i(x^{(l)}) = 0$. Now $|L_i(x^{(l^*)})| \ge 2^{e^{(l^*)}_i}$. For $l < l^*$ we have $e^{(l)}_i \le e^{(l^*)}_i - r$, by the residue restriction, and hence $|L_i(x^{(l)})| < 2^{e^{(l^*)}_i - r + 1}$. The sum over $l < l^*$ is therefore less than $m 2^{1 - r} 2^{e^{(l^*)}_i} \le \frac{1}{2}|L_i(x^{(l^*)})|$, a contradiction. Thus $2^m$ distinct vectors lie in $\{0, \dots, m\}^N$, so $2^m \le (m + 1)^N$. This contradicts $m \ge 16N\log(2N)$, since then $N\log(m + 1) \le 7N\log(2N) < m$.

\textbf{Size from height.} We show by induction on $k$ that a finite $B \subseteq \mathbb{Z}^k$ of height $h \ge 1$ has $|B| \le \binom{h + k - 1}{k}$. For $k = 1$, list $B$ in increasing order. For $k > 1$, let $v_1 < \dots < v_s$ be the distinct first coordinates, let $B_j = \{e \in B : e_1 = v_j\}$, and let $B'_j$ be its projection to coordinates $2, \dots, k$. An ascending sequence in $B'_j$ lifts to one in $B_j$. It extends by one element of each of $B_{j+1}, \dots, B_s$, each of which exceeds all predecessors in the first coordinate. Hence $h(B'_j) \le h - s + j$. In particular $s \le h$. By induction and the hockey-stick identity,
\[
|B| \le \sum_{j=1}^s \binom{h - s + j + k - 2}{k - 1} \le \sum_{i = k - 1}^{h + k - 2} \binom{i}{k - 1} = \binom{h + k - 1}{k}.
\]
With $h \le m - 1$ and at most $r^k$ classes, the lemma follows.
\end{proof}

\begin{lemma}[Long products]\label{lem:products}
There is an absolute constant $C_1 > 0$ such that, for every integer $n \ge 1$, every integer $s \ge 0$, and all (not necessarily distinct) halfspaces $h_1, \dots, h_s$ on $\{0, 1\}^n$,
\[
\Bigl\|\prod_{i=1}^s h_i\Bigr\|_\Phi \;\le\; \Lambda(s).
\]
The same bound holds for every product $\prod_{i=1}^s \mathbf{1}[h_i = b_i]$ of $s$ outcome indicators with $b_1, \dots, b_s \in \{-1, 1\}$. The function $\Lambda$ is nondecreasing in the integer $s \ge 0$, and $\Lambda(0) = 1$.
Here, for $s \ge 0$, $\Lambda(s) := (C_1\log(2n))^s \binom{\lceil C_1(n + 1)\log(2n)\rceil + s}{s}$.
\end{lemma}

\begin{proof}
\textbf{A dyadic partition of the sign.} Let $\Theta$ be the continuous even function equal to $1$ on $[-1, 1]$, to $0$ outside $[-2, 2]$, and affine in between. Put $\varpi(v) = \sgn(v)\bigl(\Theta(v) - \Theta(2v)\bigr)$. Then $\varpi$ is continuous and piecewise linear, and it vanishes outside $\{1/2 \le |v| \le 2\}$. By telescoping,
\[
\sgn(v) = \sum_{j \in \mathbb{Z}} \varpi(2^{-j} v) \qquad (v \ne 0),
\]
and $\varpi(2^{-j}v) \ne 0$ only if $2^{-j}|v| \in (1/2, 2)$, that is, only for $j \in \{\lfloor \log|v|\rfloor,\; \lfloor \log|v|\rfloor + 1\}$.

\textbf{Each piece has bounded weight.} The distributional second derivative of $\varpi$ is a finite sum of point masses, so $|\widehat{\varpi}(\xi)| \le C\min(1, \xi^{-2})$ and $C_\varpi := \int |\widehat{\varpi}| < \infty$. For a real affine $L(x) = \omega \cdot x - c$ and any $j$,
\[
\varpi(2^{-j} L(x)) = \int \widehat{\varpi}(\xi)\, e^{-2\pi\mathrm{i}\xi 2^{-j}c}\, \phi_{\xi 2^{-j}\omega}(x)\, \mathrm{d}\xi.
\]
Consider the set of vectors $(\zeta \phi_\theta(x))_{x \in \{0, 1\}^n} \in \mathbb{C}^{2^n}$ with $|\zeta| = 1$ and $\theta \in [0, 1)^n$. It is compact, so its convex hull is compact by Carath\'eodory's theorem. The vector $C_\varpi^{-1}\varpi(2^{-j}L(\cdot))$ is an average of elements of this set, so it lies in the convex hull and is a finite convex combination. Hence $\|\varpi(2^{-j}L)\|_\Phi \le C_\varpi$, uniformly in $j$ and $L$.

\textbf{Restricting to realizable scales.} Write $h_i = \sgn(L_i)$, with thresholds shifted so that every $L_i$ is nonzero on the cube. Then
\[
\prod_i h_i(x) = \sum_{(j_1, \dots, j_s) \in \mathbb{Z}^s} \prod_i \varpi(2^{-j_i} L_i(x)).
\]
A tuple contributes at some $x$ only if $j_i - \lfloor \log|L_i(x)|\rfloor \in \{0, 1\}$ for all $i$. Tuples outside this set vanish identically on the cube and can be dropped. By Lemma~\ref{lem:scale} the remaining tuples number at most $2^s (C\log(2n))^s \binom{\lceil C(n + 1)\log(2n)\rceil + s}{s}$. Each has weight at most $C_\varpi^s$. This proves the bound for products of signs. For outcome indicators, expand $\prod_i (1 + b_i h_i)/2 = 2^{-s}\sum_{J \subseteq [s]} \prod_{i \in J} b_i h_i$. The weight is at most $\max_J \Lambda(|J|) = \Lambda(s)$.
\end{proof}

\subsection{The composition theorem}

All upper bounds in this paper are instances of one statement. Let $h_1,\dots,h_k:\{0,1\}^n\to\{\pm1\}$. A \emph{monomial} of degree $j$ in $h$ is either a product $\prod_{i\in S}h_i$ with $|S|=j$, or a product $\prod_{l=1}^j\one[h_{i_l}=b_l]$ of $j$ outcome indicators, repetitions allowed.

\begin{theorem}[Composition]\label{thm:composition}
There is an absolute constant $C_1 > 0$ (determining $\Lambda$ as in Lemma~\ref{lem:products}) such that the following hold for all integers $n \ge 1$ and $k, d \ge 0$, every real $\eta \ge 0$, every $g : \{\pm 1\}^k \to \mathbb{R}$, and all $h_1, \dots, h_k : \{0, 1\}^n \to \{\pm 1\}$. Let $P = \sum_\nu c_\nu M_\nu$ be a finite complex linear combination of monomials $M_\nu$ in $h$, of degree at most $d$, such that $|g(h_1(x), \dots, h_k(x)) - P(x)| \le \eta$ for every $x \in \{0, 1\}^n$. Put $L = \sum_\nu |c_\nu|$.
\begin{enumerate}[label=(\alph*)]
\item \emph{Halfspaces.} If every $h_i$ is a halfspace, then
\[
W\bigl(g(h_1, \dots, h_k), \eta\bigr) \;\le\; \sum_\nu |c_\nu|\, \Lambda(\deg M_\nu) \;\le\; L\, \Lambda(d).
\]
\item \emph{Approximate inner functions.} Suppose the monomials are products of signs, and that for real $\delta, P_0 \ge 0$ every $h_i$ has some $F_i : \{0, 1\}^n \to \mathbb{C}$ with $\|h_i - F_i\|_\infty \le \delta$ and $\|F_i\|_\Phi \le P_0$. Then, with the convention $d\delta(1 + \delta)^{d-1} = 0$ for $d = 0$,
\[
W\bigl(g(h_1, \dots, h_k),\; \eta + L d\delta(1 + \delta)^{d-1}\bigr) \;\le\; L\max\{1, P_0\}^d.
\]
\end{enumerate}
If $p(y) = \sum_{S \subseteq [k]} c_S \prod_{i \in S} y_i$ (with $c_S \in \mathbb{C}$ and $c_S = 0$ whenever $|S| > d$) satisfies $|g - p| \le \eta$ on all of $\{\pm 1\}^k$, then $P = \sum_{S \subseteq [k]} c_S \prod_{i \in S} h_i$ can be written as a finite complex linear combination of sign-product monomials in $h$ of degree at most $d$ with coefficient sum $\sum_S |c_S|$ and satisfies $|g(h_1(x), \dots, h_k(x)) - P(x)| \le \eta$ for every $x \in \{0, 1\}^n$, for arbitrary, possibly dependent or repeated, $h_1, \dots, h_k$.
\end{theorem}

\begin{proof}
(a) Each monomial is a product of at most $d$ halfspaces or outcome indicators, of weight at most $\Lambda(\deg M_\nu) \le \Lambda(d)$ by Lemma~\ref{lem:products}. Phase weight is a norm.

(b) Fix $S$ with $|S| \le d$ and order it as $i_1 < \dots < i_{|S|}$. Telescoping,
\[
\prod_l h_{i_l} - \prod_l F_{i_l} = \sum_{j=1}^{|S|} \Bigl(\prod_{l < j} F_{i_l}\Bigr)(h_{i_j} - F_{i_j})\Bigl(\prod_{l > j} h_{i_l}\Bigr),
\]
and $|F_i| \le 1 + \delta$, $|h_i| = 1$, so the difference is at most $|S|\delta(1 + \delta)^{|S|-1} \le d\delta(1 + \delta)^{d-1}$ pointwise. By Lemma~\ref{lem:pwbasic}(b), $\|\prod_l F_{i_l}\|_\Phi \le P_0^{|S|} \le \max\{1, P_0\}^d$. Hence $F = \sum_S c_S \prod_{i \in S} F_i$ is within $\eta + L d\delta(1 + \delta)^{d-1}$ of $g(h)$ and has weight at most $L\max\{1, P_0\}^d$.

For the last sentence, $g(h(x)) - P(x) = (g - p)(h_1(x), \dots, h_k(x))$.
\end{proof}

For halfspaces, part~(b) with $\delta=0$ and the bound $P$ of Lemma~\ref{lem:halfspace} gives $L\,P^d=L\,2^{d\log n+O(d\log\log n)}$. Part~(a) replaces $d\log n$ by $d\log(2n/d)$, which is what makes the bounds below tight (Section~\ref{sec:lower}). Part~(b) applies to any base class: for instance, a De Morgan formula with $s$ leaves, each computed exactly by a function of phase weight at most $P_0$, satisfies $\log W(f,\eta)\le d\log(es/d)+d\log\max\{1,P_0\}+1$ with $d=O(\sqrt s\log(2/\eta))$, by the polynomial of Corollary~\ref{cor:formula}.

\subsection{Threshold decision trees and circuits}
A root-to-leaf indicator in a depth-$k$ tree is a product of at most $k$ halfspace outcome indicators. Since there are at most $2^k$ leaves, the tree is a signed sum of these products. Querying $k$ fixed halfspaces in order and writing an arbitrary truth table at the leaves covers all Boolean functions of $k$ halfspaces. Evaluating gates in topological order gives the circuit construction.

\begin{corollary}[Trees, circuits and Boolean functions]\label{cor:trees}
Let $1 \le k \le n$, and let $\Lambda$ be as in Lemma~\ref{lem:products} for any constant $C_1 > 0$ satisfying the conclusion of Lemma~\ref{lem:products} (such a $C_1$ exists).
\begin{enumerate}[label=(\alph*)]
\item A threshold decision tree $T$ of depth at most $k$ with $M$ leaves (labeled in $\{\pm 1\}$), whose internal nodes test arbitrary halfspaces, has $\|T\|_\Phi \le M\Lambda(k) \le 2^k\Lambda(k)$. An acyclic threshold circuit with $k$ linear threshold gates computes a unique $\{\pm 1\}$-valued function, which is computed by such a tree.
\item A Boolean function $g(h_1, \dots, h_k)$ of $k$ halfspaces, with $g : \{\pm 1\}^k \to \{\pm 1\}$, has phase weight at most $2^{k/2}\Lambda(k)$.
\end{enumerate}
In both cases there is a constant $C > 0$, depending only on $C_1$ (independent of $n, k, \eta$, and $f$), such that $\log W(f, \eta) \le C\bigl(k\log(2n/k) + k\log\log(4n)\bigr)$ for every $\eta \ge 0$ (with $\log 0 = 0$, hence also for $\log 0 = -\infty$).
\end{corollary}
\begin{proof}
(a) Exactly, $T(x) = \sum_\ell \sigma_\ell \prod_{v \in \pathop(\ell)} \mathbf{1}[h_v(x) = b_v]$, where $\sigma_\ell$ is the label of leaf $\ell$ and $b_v$ the branch taken at node $v$. This is a combination of monomials of degree at most $k$ with $L = M$; apply Theorem~\ref{thm:composition}(a) with $\eta = 0$. For a circuit, query the gates in topological order: along a path the earlier gates are constants, so each queried gate is a halfspace of $x$. (b) The Fourier expansion of $g$ is exact, and $\sum_S |\hat{g}(S)| \le 2^{k/2}$. Finally, $\log\Lambda(k) \le k\log(C_1\log 2n) + k\log\frac{e(C_1(n + 1)\log(2n) + k + 1)}{k}$.
\end{proof}

\subsection{Formulas with nearly quadratic numbers of halfspaces}
The outer formula has a polynomial approximation of low degree. Its variables are the individual leaves, even if several leaves test the same halfspace. The composition theorem applies directly to that approximation.

\begin{corollary}[De Morgan formulas]\label{cor:formula}
There exist absolute constants $C_d, C_w > 0$ such that the following holds for all integers $n \ge 1$ and $s \ge 1$, every De Morgan formula $f$ on $\{0, 1\}^n$ with $s$ leaves (counted with multiplicity), each an arbitrary halfspace on $\{0, 1\}^n$ (a rooted tree of binary AND/OR gates and unary NOT gates evaluated in $\{\pm 1\}$ via $\mathrm{AND} = \min$, $\mathrm{OR} = \max$, $\mathrm{NOT}(a) = -a$), and every $\eta \in (0, 1/2]$. There is an integer $d$ with $1 \le d \le s$ and $d \le C_d \sqrt{s}\log(2/\eta)$ such that, if $d \le n$,
\[
\log W(f, \eta) \le C_w\Bigl(d\log\frac{es}{d} + d\log\frac{2n}{d} + d\log\log(4n)\Bigr).
\]
\end{corollary}
\begin{proof}
Push negations to the leaves (a negated halfspace is a halfspace), and give each leaf its own variable. The formula becomes a read-once formula $\varphi$ on $\{\pm 1\}^s$. Its bounded-error quantum query complexity is $O(\sqrt{s})$~\cite{ph:reich}; see~\cite{ph:bt} for the formula-evaluation consequence. Repeat the algorithm $O(\log(2/\eta))$ times and take a majority vote to reduce the error to $\eta/2$. The expected output sign is then a polynomial of degree at most twice the number of queries~\cite{ph:beals}, and it approximates $\varphi$ within $\eta$ on all of $\{\pm 1\}^s$. Multilinearize, and call the result $q$, of degree $d$. Each coefficient $\hat{q}(S) = \mathbb{E}[q(y)\prod_{i \in S} y_i]$ has modulus at most $1 + \eta \le 2$, and at most $\sum_{j \le d} \binom{s}{j} \le (es/d)^d$ coefficients are nonzero. Apply Theorem~\ref{thm:composition}(a). Only the existence of $q$ uses quantum query complexity; the learner is classical.
\end{proof}

\subsection{Long paths and large intersections}
The simultaneous-magnitude argument gives a stronger range for intersections. It also gives a tradeoff for general trees that accounts for the leaf count separately from the depth. For intersections, a polynomial in the signs that approximates AND would have many monomials. A polynomial in the \emph{fraction} of failed tests avoids this, since powers of an average are averages of products; it is still a combination of monomials in outcome indicators, so Theorem~\ref{thm:composition}(a) applies.

\begin{theorem}[Depth versus number of leaves]\label{thm:paths}
There are absolute constants $C_2 \ge 1$ and $C > 0$ such that the following holds for all integers $n \ge 0$, $k \ge 1$ and all $\eta \in (0, 1/2]$. Let $f = \sum_\iota w_\iota I_\iota$ be a finite real linear combination on $\{0, 1\}^n$, where each $I_\iota$ is the $\{0, 1\}$-valued indicator of the intersection of at most $k$ halfspace outcome events (repetitions allowed; the empty intersection equals $1$), and $\sum_\iota |w_\iota| \le W$ with $W \ge 1$. Put $L = \lceil \log(2W/\eta)\rceil$ and $D = \lceil C_2\sqrt{kL}\rceil$. If $D \le n$ then
\[
\log W(f, \eta) \le C\bigl(L + D\log(2n/D) + D\log\log(4n)\bigr).
\]
In particular, with $L, D$ defined from the corresponding $W$ and assuming $D \le n$, this holds with $W = M$ for every integer $M \ge 1$ and every threshold decision tree of depth at most $k$ with at most $M$ leaves, and with $W = 3$ for every $\pm 1$-valued intersection (equal to $+1$ iff all $k$ halfspaces equal $+1$) or union (equal to $+1$ iff at least one equals $+1$) of $k$ halfspaces. In both cases $\log W(f, \eta) \le C\bigl(\sqrt{kL}\log n + L\bigr)$.
\end{theorem}

\begin{claim}\label{clm:poly}
For integers $k, L \ge 1$ there is a real polynomial $Q$ of degree at most $C_2\sqrt{kL}$ with $Q(0) = 1$ and $|Q(j/k)| \le 2^{-L}$ for $j = 1, \dots, k$, whose coefficient $\ell_1$-norm satisfies $\|Q\|_1 \le 2^{C_2\sqrt{kL}}$.
\end{claim}
The construction, a product of Chebyshev polynomials, is given in Appendix~\ref{app:claim}.

\begin{proof}[Proof of Theorem~\ref{thm:paths}]
Pad each intersection with constant-true tests to exactly $k$ tests. Let $z_i \in \{0, 1\}$ indicate failure of test $i$ (identically $0$ for padding), and let $u_\iota = k^{-1}\sum_i z_i$. Then $I_\iota = \mathbf{1}[u_\iota = 0]$ and $u_\iota \in \{0, 1/k, \dots, 1\}$, so $|I_\iota - Q(u_\iota)| \le 2^{-L}$ pointwise. Hence $|f - \sum_\iota w_\iota Q(u_\iota)| \le W 2^{-L} \le \eta/2$.

Write $Q(u) = \sum_{j \le D} q_j u^j$. Then $u_\iota^j = k^{-j}\sum_{i_1, \dots, i_j} z_{i_1}\cdots z_{i_j}$ is an \emph{average} of monomials of degree at most $j$ in outcome indicators, with repetitions allowed. So $\sum_\iota w_\iota Q(u_\iota)$ is a combination of monomials of degree at most $D$ whose coefficients have absolute sum at most $W\|Q\|_1$, with no factor $k^j$. By Theorem~\ref{thm:composition}(a),
\[
W(f, \eta) \le W\|Q\|_1\, \Lambda(D), \qquad \log W(f, \eta) \le \log W + C_2\sqrt{kL} + \log\Lambda(D),
\]
and $\log\Lambda(D) = O(D\log\log(4n) + D\log(2n/D))$ for $D \le n$, while $\log W \le L$ and $\sqrt{kL} \le D$. A tree is the signed sum of its $M$ path indicators. A $\pm 1$-valued intersection equals $2I - I_\emptyset$, where $I_\emptyset \equiv 1$, and a union is handled by complementing its tests.
\end{proof}

\subsection{Choice of parameters and the full learning guarantee}
The representation estimates also give the following size--accuracy ranges, including those beyond the fixed-power regime summarized in the introduction.

\begin{theorem}[Learning halfspace compositions; Section~\ref{sec:compositions}]\label{thm:compositions}
There exist an absolute integer $d \ge 0$ and four fixed uniform randomized learners in the log-cost RAM model (Section~\ref{sec:resources})---one for De Morgan formulas, one shared by threshold trees, threshold circuits and Boolean functions of halfspaces, one shared by intersections and unions of halfspaces, and one for threshold trees of depth $k$ with $M$ leaves---each independent of all parameters and receiving only the canonical self-delimiting binary encoding of the integer parameters ($n$, the size parameter $s$ or $k$, $M$ in the $M$-leaf tree case, $\lceil\log(1/\varepsilon)\rceil$, and $\lceil\log(1/\delta)\rceil$), such that the following hold for agnostic learning over arbitrary distributions on $\{0, 1\}^n \times \{-1, 1\}$ to excess error $\varepsilon \in (0, 1/2]$ with confidence $1 - \delta$, $\delta \in (0, 1)$. Here all five resources---samples, training time, peak memory, hypothesis length, and prediction time (including program sizes, parameter-tape length, and active loop counters as in Section~\ref{sec:resources})---satisfy the stated deterministic upper bounds, with $\poly(\log(1/\delta))$ realized as $(\log(2/\delta))^d$; halfspaces have arbitrary real weights and thresholds with $\sgn(0) = 1$; De Morgan formulas (over binary AND/OR and unary NOT adding no leaves, with $\mathrm{true} \mapsto 1$, $\mathrm{false} \mapsto -1$) have at most $s$ halfspace leaves (equivalent to exactly $s$ for $s \ge 1$); threshold trees have depth at most $k$ (and at most $M$ leaves when specified) with $\{-1, 1\}$-valued leaves; threshold circuits are topologically ordered DAGs of $k$ halfspace gates (taking $x$ and earlier gate outputs in $\{-1, 1\}$, outputting the final gate); Boolean functions of $k$ halfspaces have the form $g(h_1, \dots, h_k)$ with $g : \{-1, 1\}^k \to \{-1, 1\}$; and intersections (resp.\ unions) of $k$ halfspaces equal $1$ iff all (resp.\ at least one) equal $1$, and $-1$ otherwise.

First, for every $\gamma \in (0, 1)$ there exist $C > 0$ and $N \ge 4$ (depending only on $\gamma$, so $\log n \ge 2$ and $\log\log n \ge 1$ for all $n \ge N$) such that for all integers $n \ge N$, all $\varepsilon \in (0, 1/2]$, and all $\delta \in (0, 1)$, all five resources are at most $2^{C n / \log\log n}(\log(2/\delta))^d$ for:
\begin{itemize}
\item De Morgan formulas with at most $s$ halfspace leaves (for every integer $s \ge 1$) whenever $\sqrt{s}\log(2/\varepsilon)\log n \le n^{1-\gamma}$; likewise, for every $\beta \in (0, 2)$ there exist $C > 0$ and $N \ge 4$ (depending only on $\beta$) such that the same bound holds for all integers $n \ge N$ and $s \ge 1$ with $s \le n^{2-\beta}$, all $\varepsilon \in [2^{-n^{\beta/4}}, 1/2]$, and all $\delta \in (0, 1)$;
\item threshold trees of depth at most $k$, threshold circuits with $k$ gates, and Boolean functions of $k$ halfspaces (for every integer $k \ge 1$) whenever $k\log n + \log(1/\varepsilon) \le n^{1-\gamma}$.
\end{itemize}
Second, all five resources are at most $2^{o(n)}(\log(2/\delta))^d$, in the following uniform sense:
\begin{itemize}
\item for every fixed $\varepsilon \in (0, 1/2]$ and every $c > 0$, there exist $\alpha > 0$ and $N \ge 4$ (depending on $\varepsilon, c$) such that for all integers $n \ge N$ and $k \ge 1$ with $k \le \alpha n^2/(\log\log n)^2$ and all $\delta \in (0, 1)$, all five resources are at most $2^{c n}(\log(2/\delta))^d$ for intersections and for unions of $k$ halfspaces;
\item for every $c > 0$, there exist $\alpha > 0$ and $N \ge 4$ (depending only on $c$) such that for all integers $n \ge N$, $k \ge 1$, $M \ge 1$, all $\varepsilon \in (0, 1/2]$ with $k\log(M/\varepsilon) \le \alpha n^2/(\log\log n)^2$ and $\log(1/\varepsilon) \le \alpha n$, and all $\delta \in (0, 1)$, all five resources are at most $2^{c n}(\log(2/\delta))^d$ for threshold trees of depth at most $k$ with at most $M$ leaves;
\item for every $c > 0$, there exist $\alpha > 0$ and $N \ge 4$ (depending only on $c$) such that for all integers $n \ge N$ and $k \ge 1$ with $k \le \alpha n/\log\log n$, all $\varepsilon \in (0, 1/2]$ with $\log(1/\varepsilon) \le \alpha n$, and all $\delta \in (0, 1)$, all five resources are at most $2^{c n}(\log(2/\delta))^d$ for threshold trees of depth at most $k$, threshold circuits with $k$ gates, and Boolean functions of $k$ halfspaces;
\item for every fixed $\varepsilon \in (0, 1/2]$ and every $c > 0$, there exist $\alpha > 0$ and $N \ge 4$ (depending on $\varepsilon, c$) such that for all integers $n \ge N$ and $s \ge 1$ with $s \le \alpha n^2/\log^2 n$ and all $\delta \in (0, 1)$, all five resources are at most $2^{c n}(\log(2/\delta))^d$ for De Morgan formulas with at most $s$ halfspace leaves.
\end{itemize}
\end{theorem}

\subsection{Proof of Theorem~\ref{thm:compositions}}
\begin{proof}
\begin{ulitem}
By Definition~\ref{def:apw}, $a_{\mathcal{F}}(\varepsilon) \le \log W_{\mathcal{F}}(\varepsilon) + \log(16/\varepsilon) + 1$ with $\eta = \varepsilon/8$. Apply Theorem~\ref{thm:master}(a), with $\gamma$ replaced by $\gamma/2$.

\emph{Formulas.} If $\sqrt{s}\log(2/\varepsilon)\log n \le n^{1-\gamma}$, then $s \le n^2$ and $d \le n$ for large $n$, and Corollary~\ref{cor:formula} gives $\log W \le C\sqrt{s}\log(16/\varepsilon)\log n$. Hence $a \le n^{1-\gamma/2}$ for large $n$. For $s \le n^{2-\beta}$ and $\varepsilon \ge 2^{-n^{\beta/4}}$ we have $\sqrt{s}\log(2/\varepsilon)\log n \le n^{1-\beta/4+o(1)}$. At constant $\varepsilon$ and $s = o(n^2/\log^2 n)$, $d = O(\sqrt{s}) = o(n/\log n)$ gives $\log W = O(d\log n) = o(n)$.

\emph{Trees, circuits and Boolean functions.} By Corollary~\ref{cor:trees}, $a \le C(k\log n) + \log(32/\varepsilon)$. For $k = o(n/\log\log n)$, the bound $O(k\log(2n/k) + k\log\log n)$ is $o(n)$, because $x \mapsto x\log(2n/x)$ is increasing on $(0, 2n/e]$ and $(n/\omega)\log(2\omega) = o(n)$ as $\omega \to \infty$. Adding $\log(1/\varepsilon) = o(n)$ keeps it $o(n)$.

\emph{Intersections and trees with $M$ leaves.} Apply Theorem~\ref{thm:paths}. For intersections at constant $\varepsilon$, $L = O(1)$ and $D = O(\sqrt{k}) = o(n/\log\log n)$ when $k = o(n^2/(\log\log n)^2)$. Then $D\log\log(4n) = o(n)$, and $D\log(2n/D) = o(n)$ by the same monotonicity argument. The cruder estimate $O(\sqrt{k}\log n)$ would not suffice in this range. For trees, $L = \log(16M/\varepsilon)$ and $D = O(\sqrt{kL}) = o(n/\log\log n)$. Moreover $L = o(n)$, because $\log M \le k$ gives $\log M \le \sqrt{k\log M}$, and $\log(1/\varepsilon) = o(n)$. In each case $a = o(n)$, and Theorem~\ref{thm:master}(a) gives time $2^{o(n)}$.
\hfill\qedsymbol
\end{ulitem}
\end{proof}
\section{Lower bounds on phase weight}\label{sec:lower}

The upper bounds in Section~\ref{sec:compositions} use explicit approximations. We now turn to the dual formulation to establish corresponding lower bounds on the total absolute value of the coefficients, regardless of how many frequencies the representation may use. Our estimates quantify the precision needed at the start of the common learner. The following theorem collects the two sides of the comparison.

\begin{theorem}[Phase weight of halfspace compositions; Sections~\ref{sec:compositions} and~\ref{sec:lower}]\label{thm:repr}
There are absolute constants $c, C > 0$ such that the following hold for all $n \ge 2$, with $\eta = 1/10$ in (b)--(d).
\begin{enumerate}[label=(\alph*)]
\item Every halfspace $h$ satisfies $W(h, \eta) \le C n \log(2n)$ for every $\eta \in [0, 1)$, and the comparison halfspace $h(x) = \sgn\bigl(\sum_{l=0}^{d-1} 2^l(x_l - x_{d+l})\bigr)$ with $d = \lfloor n/2\rfloor$ (in $0$-indexed coordinates $x_0, \dots, x_{n-1}$) satisfies $W_\mu(h, \eta) \ge (1 - \eta)(n - 4)/5$ for a suitable distribution $\mu$ (depending only on $n$) and every $\eta \in [0, 1)$.
\item For $1 \le k \le n$, the maximum of $\log W(f, \eta)$ over Boolean functions of $k$ halfspaces, and over threshold trees of depth at most $k$, lies between $c k \log(2n/k) - C$ and $C(k \log(2n/k) + k \log\log n)$.
\item For $1 \le s \le n^2/2$, the maximum of $\log W(f, \eta)$ over De Morgan formulas with at most $s$ halfspace leaves lies between $c \sqrt{s}\log(2n/\sqrt{s}) - C$ and $C\sqrt{s}\log(2n)$.
\item For $1 \le k \le n$, the maximum of $\log W(f, \eta)$ over intersections of $k$ halfspaces lies between $c\sqrt{k} - C$ and $C\sqrt{k}\log(2n)$.
\end{enumerate}
\end{theorem}

We use three kinds of witnesses. The discrete Hilbert transform gives a witness for comparing two integers. Products of these witnesses handle disjoint blocks. Finally, lifting approximate-degree witnesses gives bounds for intersections, majorities and large compositions.

For the first two constructions, the witness $u$ satisfies $uf=|u|$ pointwise and $\dpw u\le1$. Taking $\mu=|u|/\|u\|_1$ gives $W_\mu(f,\eta)\ge(1-\eta)\|u\|_1$ by Theorem~\ref{thm:duality}. For the lifted construction, a positive correlation with $f$ suffices.

\subsection{A single halfspace}

The first witness uses the halfspace that compares two binary integers. Every phase factors across the two sets of bits. Hilbert's inequality supplies the bound on the resulting bilinear form.

\begin{lemma}[Hilbert's inequality]\label{lem:hilbert}
For $N \ge 1$ and $a, b \in \mathbb{C}^N$, indexed by $\{0, \dots, N - 1\}$,
\[
\Bigl|\sum_{p \ne q} \frac{a_p b_q}{p - q}\Bigr| \;\le\; \pi\, \|a\|_2 \|b\|_2,
\]
where the sum is over all ordered pairs $(p, q) \in \{0, \dots, N - 1\}^2$ with $p \ne q$, and $\|a\|_2 = \bigl(\sum_{p=0}^{N-1} |a_p|^2\bigr)^{1/2}$, $\|b\|_2 = \bigl(\sum_{q=0}^{N-1} |b_q|^2\bigr)^{1/2}$ denote the unnormalized Euclidean $\ell_2$ norms.
\end{lemma}
\begin{proof}
Let $g(t) = -\mathrm{i}(\pi - t)$ for $t \in (0, 2\pi)$. For every integer $r \ne 0$, integration by parts gives $\int_0^{2\pi} (\pi - t) e^{\mathrm{i}rt}\,\mathrm{d}t = 2\pi\mathrm{i}/r$, so $\frac{1}{2\pi}\int_0^{2\pi} g(t) e^{\mathrm{i}rt}\,\mathrm{d}t = 1/r$; for $r = 0$ the integral vanishes. With the trigonometric polynomials $A(t) = \sum_p a_p e^{\mathrm{i}pt}$ and $B(t) = \sum_q b_q e^{-\mathrm{i}qt}$,
\[
\sum_{p \ne q} \frac{a_p b_q}{p - q} = \frac{1}{2\pi}\int_0^{2\pi} A(t) B(t) g(t)\, \mathrm{d}t.
\]
Since $|g| \le \pi$, the Cauchy--Schwarz inequality and Parseval's identity bound the modulus by $\pi\|a\|_2\|b\|_2$.
\end{proof}

\begin{theorem}[A halfspace of large phase weight]\label{thm:halfspace-lb}
Let $n \ge 2$, $d = \lfloor n/2\rfloor$ and $N = 2^d$. For $x = (x_0, \dots, x_{n-1}) \in \{0, 1\}^n$ let $i(x) = \sum_{0 \le l < d} 2^l x_l$ and $j(x) = \sum_{0 \le l < d} 2^l x_{d+l}$, and let $h(x) = \sgn(i(x) - j(x))$ be the comparison halfspace. There is a distribution $\mu$ such that for every $\eta \in [0, 1)$,
\[
W(h, \eta) \;\ge\; W_\mu(h, \eta) \;\ge\; (1 - \eta)\frac{2}{\pi}\Bigl(H_{N-1} - 1 + \frac{1}{N}\Bigr) \;\ge\; (1 - \eta)\frac{n - 4}{5}.
\]
Consequently, there are absolute constants $c > 0$ and $C_P > 0$ (where $C_P$ may be taken as the constant of Lemma~\ref{lem:halfspace}) such that $c(1 - \eta)n \le \max_h W(h, \eta) \le C_P n\log(2n)$ for all $n \ge 8$ and $\eta \in [0, 1)$, the maximum over all halfspaces on $\{0, 1\}^n$.
\end{theorem}
\begin{proof}
Let $e = n - 2d \in \{0, 1\}$ be the number of remaining coordinates. Let $A_{pq} = 1/(p - q)$ for $p \ne q$ and $A_{pp} = 0$, and put $u(x) = 2^{-e} A_{i(x)j(x)} / (\pi N)$.

\emph{Dual norm.} A phase factors as $\phi_\theta(x) = \alpha(i(x))\,\beta(j(x))\,\gamma(x_{2d+1}, \dots, x_n)$ with $|\alpha| = |\beta| = |\gamma| = 1$, because $x \mapsto i(x)$ and $x \mapsto j(x)$ are bijections from the first and second blocks of $d$ coordinates onto $\{0, \dots, N - 1\}$. Hence
\[
|\langle u, \phi_\theta\rangle| = \frac{1}{\pi N}\Bigl|\sum_{p \ne q} \frac{\alpha(p)\beta(q)}{p - q}\Bigr| \cdot \Bigl|2^{-e}\sum_{y \in \{0, 1\}^e} \gamma(y)\Bigr| \le \frac{\pi\sqrt{N}\sqrt{N}}{\pi N} = 1
\]
by Lemma~\ref{lem:hilbert}. So $\|u\|_{\Phi^*} \le 1$.

\emph{Value.} $A_{i(x)j(x)} > 0$ exactly when $i(x) > j(x)$, where $h(x) = 1$, and $A_{i(x)j(x)} < 0$ exactly when $h(x) = -1$. So $u\, h = |u|$ and
\[
\langle u, h\rangle = \|u\|_1 = \frac{1}{\pi N}\sum_{p \ne q} \frac{1}{|p - q|} = \frac{2}{\pi N}\sum_{r=1}^{N-1} \frac{N - r}{r} = \frac{2}{\pi}\Bigl(H_{N-1} - 1 + \frac{1}{N}\Bigr).
\]
The two lower bounds on $W$ and $W_\mu$ follow as explained at the beginning of this section. Finally $H_{N-1} \ge \ln N = d\ln 2 \ge \frac{n - 1}{2}\ln 2$, which gives $\|u\|_1 \ge 0.22(n - 1) - 0.64 \ge (n - 4)/5$ for $n \ge 3$; for $n = 2$ the right side is negative. The upper bound is Lemma~\ref{lem:halfspace}.
\end{proof}

The weights of $h$ are exponentially large, as they must be: the proof of Lemma~\ref{lem:halfspace} shows that a halfspace with integer weights and threshold of absolute value at most $K$ has phase weight $O(\log(nK))$. Theorem~\ref{thm:halfspace-lb} removes the possibility, left open by the upper bound alone, that every halfspace has phase weight $n^{o(1)}$. In particular, the interface scale $n(W/\eps)^2$ of the class of halfspaces is $\widetilde\Theta(n^3/\eps^2)$ (Section~\ref{sec:stat}).

\subsection{Tensor products}

\begin{lemma}[Tensor products of witnesses]\label{lem:tensor}
Let $[n] = B_1 \cup \dots \cup B_k$ be a partition, and for each $r$ let $u_r$ and $f_r$ be real functions on $\{0, 1\}^{B_r}$. Let $u = \bigotimes_r u_r$ and $f = \prod_r f_r$, that is, $u(x) = \prod_r u_r(x_{B_r})$ and $f(x) = \prod_r f_r(x_{B_r})$. Then
\[
\|u\|_{\Phi^*} = \prod_r \|u_r\|_{\Phi^*}, \qquad \|u\|_1 = \prod_r \|u_r\|_1, \qquad \langle u, f\rangle = \prod_r \langle u_r, f_r\rangle.
\]
\end{lemma}
\begin{proof}
A phase factors over the blocks, $\phi_\theta(x) = \prod_r \phi_{\theta_{B_r}}(x_{B_r})$, so $\langle u, \phi_\theta\rangle = \prod_r \langle u_r, \phi_{\theta_{B_r}}\rangle$, and the blocks of $\theta$ range independently. The other two identities are the same computation.
\end{proof}

\begin{theorem}[Tensor lower bounds]\label{thm:tensor}
Let $\eta \in [0, 1)$ and let $1 \le k \le n/14$. Partition $[n]$ into $k$ blocks of sizes $\lfloor n/k\rfloor$ or $\lceil n/k\rceil$, and let $f(x) = \prod_{r=1}^k h_r(x_{B_r})$, where $h_r$ is the comparison halfspace of Theorem~\ref{thm:halfspace-lb} on block $B_r$. Then for a suitable $\mu$,
\[
\log W(f, \eta) \;\ge\; \log W_\mu(f, \eta) \;\ge\; k\log\frac{n}{8k} - \log\frac{1}{1 - \eta}.
\]
The function $f$ is a Boolean function of $k$ halfspaces and is computed by a threshold decision tree of depth $k$. If $k$ is a power of two, it is also a De Morgan formula with $k^2$ halfspace leaves.
\end{theorem}
\begin{proof}
Let $u_r$ be the witness of Theorem~\ref{thm:halfspace-lb} on $B_r$, and $u = \bigotimes_r u_r$. By Lemma~\ref{lem:tensor}, $\|u\|_{\Phi^*} \le 1$ and $\langle u, f\rangle = \|u\|_1 = \prod_r \|u_r\|_1$; also $u f = |u|$. Each block has at least $\lfloor n/k\rfloor \ge 14$ coordinates, so $\|u_r\|_1 \ge (n/k - 5)/5 \ge n/(8k)$, the last step because $n/k \ge 40/3$. This gives the bounds on $W$ and $W_\mu$.

The tree tests $h_1, \dots, h_k$ in order, at every node of depth $r - 1$, and labels each leaf by the product of the outcomes. For the formula, $f = -1$ exactly when an odd number of the events $[h_r = -1]$ hold. The balanced recursion $A \oplus B = (A \wedge \neg B) \vee (\neg A \wedge B)$ computes the parity of $k$ events with $k^2$ leaves when $k$ is a power of two, and every leaf is $[h_r = -1]$ or its negation $[h_r = 1]$, each a halfspace.
\end{proof}

For $k\le n/14$ the bound is $\Omega(k\log(2n/k))$, since $\log(n/(8k))\ge\frac16\log(2n/k)$ when $n/k\ge14$. The upper bound of Corollary~\ref{cor:trees} for the same classes is $O(k\log(2n/k)+k\log\log n)$, so the two agree up to a constant factor whenever $k\le n/\log n$. The tensor construction does not apply to intersections: a product of signs is a general Boolean combination, not an intersection.

\subsection{Lifted approximate-degree witnesses}\label{sec:lifting}

For the remaining ranges, for intersections and for majorities, we lift dual witnesses for approximate degree. Let $g:\{\pm1\}^k\to\{\pm1\}$. Use $k$ blocks of four bits $(x_{i,0},x_{i,1},\beta_i,\sigma_i)\in\{0,1\}^4$, and write $\pm1$-versions $\bar x_{i,c}=(-1)^{x_{i,c}}$ and $b_i=(-1)^{\beta_i}$. Define
\[
 z_i=b_i\,\bar x_{i,\sigma_i}\in\{\pm1\},\qquad G(x,\beta,\sigma)=g(z_1,\dots,z_k),
\]
a function on $4k$ bits; pad with dummy variables, which are uniform under every distribution below, to reach any $n\ge4k$. Under uniform bits, $z$ is uniform. Every phase on these bits factors as $A(x)B(\beta,\sigma)D$ with $|A|=|B|=|D|=1$, where $D$ depends only on the dummy variables; since the dummy factor is independent of the rest and $|\E D|\le1$, it can be ignored below.

\begin{lemma}[Pattern-matrix estimate]\label{lem:lift}
Let $k, d \ge 0$ be integers, and let $\psi : \{\pm 1\}^k \to \mathbb{R}$ satisfy $\mathbb{E}|\psi| = 1$ and $\widehat{\psi}(S) = \mathbb{E}[\psi(z)\prod_{i \in S} z_i] = 0$ for all $S \subseteq [k]$ with $|S| < d$, where $z$ is uniform on $\{\pm 1\}^k$. Then for all complex-valued $A : \{0, 1\}^{2k} \to \mathbb{C}$ and $B : \{0, 1\}^{k} \times \{0, 1\}^{k} \to \mathbb{C}$ with $|A(x)| = 1$ and $|B(\beta, \sigma)| = 1$ everywhere, under uniform bits $(x, \beta, \sigma) \in \{0, 1\}^{4k}$, $|\mathbb{E}\,\psi(z) A(x) B(\beta, \sigma)| \le 2^{-d/2}$.
\end{lemma}
\begin{proof}
This is a special case of the pattern matrix method~\cite{ph:pattern}. For each $S$, expand $\prod_{i \in S} z_i = \sum_{c \in \{0, 1\}^S} \bigl(\prod_{i \in S} \bar{x}_{i, c_i}\bigr)\bigl(\prod_{i \in S} b_i \mathbf{1}\{\sigma_i = c_i\}\bigr)$. The left factors are orthonormal over all pairs $(S, c)$. The right factors are orthogonal: distinct $S$ are separated by the characters in $b$, and distinct $c$ by disjoint supports. Their squared norms are $2^{-|S|}$. Let $\alpha_{S, c}$ and $\alpha'_{S, c}$ be the coefficients of $A$ and $B$ against these functions. Since $|\widehat{\psi}(S)| \le 1$, Cauchy--Schwarz and Bessel's inequality give
\[
\Bigl|\sum_{|S| \ge d}\sum_c \widehat{\psi}(S)\alpha_{S,c}\alpha'_{S,c}\Bigr| \le \Bigl(\sum |\alpha_{S,c}|^2\Bigr)^{1/2}\Bigl(\sum_{|S| \ge d} |\alpha'_{S,c}|^2\Bigr)^{1/2} \le 2^{-d/2}.
\]
Complex phases are allowed.
\end{proof}

\begin{theorem}[Lifted lower bounds]\label{thm:lifting}
If $k, d \ge 0$ are integers and $g : \{\pm 1\}^k \to \{\pm 1\}$ has approximate degree at least $d$ at error $1/3$ (i.e., no real polynomial $p$ of total degree $< d$ satisfies $|g(z) - p(z)| \le 1/3$ for all $z \in \{\pm 1\}^k$), then there is a distribution $\mu$ on $\{0, 1\}^{4k}$ such that for every $\eta \in [0, 1/3)$,
\[
W(G, \eta) \;\ge\; W_\mu(G, \eta) \;\ge\; (1/3 - \eta)\, 2^{d/2}.
\]
\end{theorem}
\begin{proof}
By linear-programming duality for approximate degree (see~\cite{ph:bt}), there is $\psi$ as in Lemma~\ref{lem:lift} with $\mathbb{E}[\psi g] > 1/3$. Let $\mu$ have density $|\psi(z)|$ with respect to the uniform law, which is a probability law because $z$ is uniform. Let $r = \sgn \psi(z)$. Then $\mathbb{E}_\mu[rG] = \mathbb{E}[\psi g] > 1/3$, $\max|r| = 1$, and $\sup_\theta |\mathbb{E}_\mu[r\phi_\theta]| = \sup_\theta |\mathbb{E}\,\psi(z)\phi_\theta| \le 2^{-d/2}$ by Lemma~\ref{lem:lift}. Apply Theorem~\ref{thm:duality}(b) to $r\, 2^{d/2}$.
\end{proof}

\begin{theorem}[Lifted bounds for compositions]\label{thm:lower}
There is an absolute constant $c > 0$ such that for all integers $n \ge 1$, and with $\eta = 1/10$, the following hold under suitable marginals (identifying $\mathrm{true} \mapsto 1$ and $\mathrm{false} \mapsto -1$, and allowing constant gates contributing $0$ literal leaves in De Morgan formulas).
\begin{enumerate}[label=(\alph*)]
\item For every integer $1 \le k \le n$ there exist $f : \{0, 1\}^n \to \{-1, 1\}$ and a distribution $\mu$ on $\{0, 1\}^n$ such that $f$ is simultaneously a Boolean function of $k$ literals (not necessarily distinct), a decision tree of depth at most $k$ with literal tests and $\{-1, 1\}$ leaf labels, and a De Morgan formula (over binary AND/OR, unary NOT, and constants) with at most $3k^2/4$ literal leaves, with $\log W_\mu(f, \eta) \ge ck - 3$ and $\log W(f, \eta) \ge ck - 3$.
\item For every integer $1 \le s \le n^2/2$ there exist $f : \{0, 1\}^n \to \{-1, 1\}$ and a distribution $\mu$ on $\{0, 1\}^n$ such that $f$ is computed by a De Morgan formula with at most $s$ literal leaves, with $\log W_\mu(f, \eta) \ge c\sqrt{s} - 3$ and $\log W(f, \eta) \ge c\sqrt{s} - 3$.
\item For every integer $1 \le k \le n$ there exist $f : \{0, 1\}^n \to \{-1, 1\}$ and a distribution $\mu$ on $\{0, 1\}^n$ such that $f$ is an intersection of $m \le k$ halfspaces, each a disjunction of three literals on pairwise distinct variables (with $f(x) = 1$ iff all $m$ equal $1$, and the empty intersection $m = 0$ giving $f \equiv 1$), with $\log W_\mu(f, \eta) \ge c\sqrt{k} - 3$ and $\log W(f, \eta) \ge c\sqrt{k} - 3$.
\item For every integer $1 \le k \le n$ there exist $f : \{0, 1\}^n \to \{-1, 1\}$ and a distribution $\mu$ on $\{0, 1\}^n$ such that $f$ is a majority $f(x) = \sgn(\sum_{j=1}^m h_j(x))$ (with $\sgn(0) = 1$) of $m \le 2k$ halfspaces (repetitions allowed), each a conjunction of three literals on pairwise distinct variables or a constant in $\{-1, 1\}$, with $\log W_\mu(f, \eta) \ge ck - 3$ and $\log W(f, \eta) \ge ck - 3$.
\end{enumerate}
\end{theorem}
\begin{proof}
All four are instances of Theorem~\ref{thm:lifting} with $k'$ blocks, $4k' \le n$, and $W \ge W_\mu \ge (1/3 - 1/10)2^{d/2}$. Recall that $z_i = +1$ if and only if $x_{i,\sigma_i} = \beta_i$.

(a), (b) Take $g = \textsc{Parity}_{k'}$, for which $\psi = g$ shows $d = k'$. The lifted function reads $4k'$ literals, so it is a Boolean function of $4k'$ literals and a decision tree of depth $4k'$. Each $z_i$ is a formula with $12$ literal leaves: a disjunction of the four conjunctions $(\sigma_i = c) \wedge (\beta_i = e) \wedge (x_{i,c} = e)$. A balanced recursion $A \oplus B = (A \wedge \neg B) \vee (\neg A \wedge B)$, for $k'$ a power of two, gives $12k'^2$ leaves. For (a) take $k' = \lfloor k/4\rfloor$ rounded down to a power of two, so the formula has at most $3k^2/4$ leaves. For (b) take the largest power of two $k'$ with $12k'^2 \le s$. Then $k' \ge \sqrt{s/48}$, and $4k' \le n$ because $s \le n^2/2$.

(c) Take $g = \textsc{And}_{k'}$, with $k' = \lfloor k/4\rfloor$, which has $d = \Omega(\sqrt{k'})$ by Paturi's theorem~\cite{ph:paturi}. The event $z_i = +1$ is the intersection of the four clauses $\sigma_i \vee x_{i,0} \vee \neg\beta_i$, $\sigma_i \vee \neg x_{i,0} \vee \beta_i$, $\neg\sigma_i \vee x_{i,1} \vee \neg\beta_i$ and $\neg\sigma_i \vee \neg x_{i,1} \vee \beta_i$, each a halfspace. So the lifted function is the signed intersection of $4k' \le k$ halfspaces.

(d) Take $g = \textsc{Maj}_{k'}$ for odd $k' \le k/4$, which has $d = \Omega(k')$ by Paturi's theorem. Let $c_1, \dots, c_{4k'}$ indicate the four conjunctions above, over all blocks, and let $h_l = 2c_l - 1$, a halfspace. Exactly one conjunction of block $i$ holds when $z_i = +1$, and none otherwise. Hence $\sum_l c_l$ is the number of positive $z_i$, and the lifted function is $\sgn(\sum_l h_l + 3k')$, a majority of $4k'$ halfspaces and $3k'$ constant votes.
\end{proof}

\subsection{Summary and proof of Theorem~\ref{thm:repr}}

\begin{proof}[Proof of Theorem~\ref{thm:repr}]
(a) is Lemma~\ref{lem:halfspace} and Theorem~\ref{thm:halfspace-lb}.

(b) The upper bound is Corollary~\ref{cor:trees}. For the lower bound, if $k \le n/14$, Theorem~\ref{thm:tensor} with $\eta = 1/10$ gives $\log W \ge k\log(n/(8k)) - 1 \ge \frac{1}{6}k\log(2n/k) - 1$. If $n/14 < k \le n$, Theorem~\ref{thm:lower}(a) gives $\log W \ge ck - 3$, and $\log(2n/k) \le \log 28$; literals are halfspaces.

(c) For the upper bound, Corollary~\ref{cor:formula} at $\eta = 1/10$ gives $d = O(\sqrt{s})$ and $\log W = O(\sqrt{s}\log(2n))$ if $d \le n$, since $s \le n^2/2$; if $d > n$ then $\log W \le n/2 = O(\sqrt{s})$. For the lower bound, if $s \le n^2/196$, let $k$ be the largest power of two with $k^2 \le s$, so $\sqrt{s}/2 < k \le \sqrt{s} \le n/14$. Theorem~\ref{thm:tensor} gives a formula with $k^2 \le s$ leaves and $\log W \ge k\log(n/(8k)) - 1 \ge \frac{\sqrt{s}}{12}\log\frac{2n}{\sqrt{s}} - 1$, using $\log(n/(8k)) \ge \frac{1}{6}\log(2n/k) \ge \frac{1}{6}\log(2n/\sqrt{s})$. If $n^2/196 < s \le n^2/2$, Theorem~\ref{thm:lower}(b) gives $c\sqrt{s} - 3$, and $\log(2n/\sqrt{s}) \le \log 28$.

(d) The upper bound is Theorem~\ref{thm:paths} with $W = 3$ and $L = O(1)$, or $\log W \le n/2 = O(\sqrt{k})$ if $D > n$. The lower bound is Theorem~\ref{thm:lower}(c).
\end{proof}

\smalltitle{Where the bounds meet.}
For Boolean functions of $k$ halfspaces and depth-$k$ trees the exponent is $\Theta(k\log(2n/k))$ up to an additive $O(k\log\log n)$, hence determined up to a constant factor for $k\le n/\log n$. For formulas with $s\le n^{2-\beta}$ leaves at constant accuracy it is $\Theta_\beta(\sqrt s\log n)$. For a single halfspace $W$ is determined up to a factor $O(\log n)$. For intersections of $k\le n$ halfspaces the exponent lies between $\Omega(\sqrt k)$ and $O(\sqrt k\log n)$; the tensor witnesses do not apply, and we know no matching lower bound, nor any lower bound beyond $\Omega(\sqrt n)$ for $k\gg n$. Majorities of linearly many halfspaces, even of three-literal conjunctions, are outside the framework.

\section{The statistical scale of the phase interface}\label{sec:stat}

How many examples would suffice if computation were unrestricted? We can answer this question for both tasks used by the algorithms: finding a predictor with a prescribed correlation and certifying that every phase has small correlation. We also describe a direct correlation-maximization construction over the phase ball. For labeled rows $(x_i,y_i)_{i\le m}$ write $\wh c(\theta)=m^{-1}\sum_i y_i\phi_\theta(x_i)$.

\begin{theorem}[Statistical scale]\label{thm:stat}
There are absolute constants $C_{\mathrm{wl}}, C_m, C_{\mathrm{cert}}, C_s, C_h, C_T > 0$, a uniform deterministic log-cost RAM test (in~(b)), and a uniform log-cost RAM learner (in~(c)) such that for every integer $n \ge 1$ and real $a \ge 1$ (with $\log = \log_2$):
\begin{enumerate}[label=(\alph*)]
\item \emph{Weak learning.} There is a weak learner with parameters $(a, 2^{-a})$ (Definition~\ref{def:wl}) that, for every $\eta \in (0, 1)$, uses at most $C_{\mathrm{wl}}\, 4^a(n(a + \log n) + \log(1/\eta))$ samples. Conversely, for every $\rho \in (0, 1]$, every weak learner with parameters $(a, \rho)$ (Definition~\ref{def:wl}), and every $\eta \in (0, 1)$ with $\eta \le \min\{1/4, \rho 2^{a-3}\}$, there is a law of $(X, R)$ on $\{0, 1\}^n \times \{-1, 1\}$ with $X$ uniform on the unit vectors $e_1, \dots, e_n$ and a positive-probability run (under independent samples and uniform fair coins) that uses at least $n\rho^2 16^a/144$ samples; for $\rho = 2^{-a}$ and $\eta \in (0, 1/8]$ this is $n 4^a/144$.
\item \emph{Certification.} The uniform deterministic log-cost RAM test (taking a self-delimiting binary encoding of $(n, \lceil a\rceil, m)$ and the bitstring encoding of the design and sign labels) satisfies that for every integer $m \ge 1$, every fixed design $x_1, \dots, x_m \in \{0, 1\}^n$, and every sign labeling $y \in \{-1, 1\}^m$, it runs in at most $m^2 2^{C_{\mathrm{cert}} n(a + \log n)}$ bit operations (including program and parameter-tape lengths) and certifies $\sup_{\theta \in \mathbb{R}^n} |\hat{c}(\theta)| < 2^{-a}$ soundly for every sign labeling $y \in \{-1, 1\}^m$; moreover, for every $\delta \in (0, 1)$ and $m \ge C_m 4^a(n(a + \log n) + \log(1/\delta))$, it succeeds with probability at least $1 - \delta$ under independent fair labels $y_1, \dots, y_m \in \{-1, 1\}$. Conversely, for every integer $m \ge 1$, every measurable (possibly randomized, using an arbitrary independent probability space) test that certifies $\sup_{\theta \in \mathbb{R}^n} |\hat{c}(\theta)| < 2^{-a}$ only when this holds, for every design, labeling and random outcome, and that succeeds with probability strictly above $1/2$ on every fixed design under independent fair labels, needs strictly more than $n 4^a/48$ rows (for all $n \ge 1$).
\item \emph{Learning.} For all $\varepsilon \in (0, 1/2]$ and $\delta \in (0, 1)$ with $\log(15/\varepsilon) \le a$ (implied automatically by $a \ge a_{\mathcal{F}, \mu}(\varepsilon)$ for every nonempty $\{-1, 1\}$-valued class $\mathcal{F}$ and marginal $\mu$), the uniform log-cost RAM learner (fixed training and sample-oracle-free prediction programs, with dimension $n$ read from the model and only a self-delimiting binary encoding of $(\lceil a\rceil, \lceil\log(1/\varepsilon)\rceil, \lceil\log(1/\delta)\rceil)$ on its parameter tape) has a run with deterministic worst-case bounds of at most $C_s 4^a(n(a + \log n) + \log(1/\delta))$ samples, hypothesis length at most $C_h 4^a n(a + \log n)$ bits (including evaluator size), and running time at most $2^{C_T 4^a n(a + \log n)}$ bit operations (including both program sizes and parameter-tape length). It operates (for fixed $m_1, m_2, W, \mathcal{G}, T$ depending only on $n, a, \varepsilon, \delta$) by splitting the sample into $m_1 + m_2$ examples ($m_1, m_2 \ge 1$), choosing $\hat{g}$ (depending only on the first $m_1$ examples) that maximizes empirical correlation on the first $m_1$ examples over a finite nonempty subset $\mathcal{G} \subseteq \mathcal{G}_W$ of the clipped phase ball (Section~\ref{sec:10.3}) with $1 \le W \le 4\max\{1, \varepsilon 2^a/16\}$, and outputting $\sgn(\hat{g} - \hat{t})$ (with $\sgn(0) = 1$) for a threshold $\hat{t} \in T$ such that $\sgn(\hat{g} - \hat{t})$ maximizes empirical correlation on the remaining $m_2$ examples over $t \in T$, where $T \subseteq [-1, 1]$ is a finite nonempty $(\varepsilon/8)$-cover of $[-1, 1]$. For every nonempty class $\mathcal{F}$ of functions $\{0, 1\}^n \to \{-1, 1\}$, every marginal $\mu$ on $\{0, 1\}^n$ with $a_{\mathcal{F}, \mu}(\varepsilon) \le a$, and every distribution $\mathcal{D}$ of $(X, Y)$ on $\{0, 1\}^n \times \{-1, 1\}$ with $X$-marginal $\mu$, its output $h$ satisfies $\err_{\mathcal{D}}(h) \le \opt_{\mathcal{F}} + \varepsilon$ with probability at least $1 - \delta$.
\end{enumerate}
\end{theorem}

\subsection{Uniform estimation and certificates}
\begin{theorem}[Uniform estimation of phase correlations]\label{thm:uniformest}
Let $(X_i, R_i)_{i \le m}$ be independent, not necessarily identically distributed, with $X_i \in \{0, 1\}^n$ and $R_i \in [-1, 1]$. Let $\hat{c}(\theta) = \frac{1}{m}\sum_i R_i \phi_\theta(X_i)$ and $c(\theta) = \mathbb{E}\hat{c}(\theta)$, and let $\tau \in (0, 1]$ and $\delta \in (0, 1)$. If
\[
m \;\ge\; \frac{1024}{\tau^2}\Bigl(n\ln\frac{202\, n}{\tau} + \ln\frac{4}{\delta}\Bigr),
\]
then with probability at least $1 - \delta$ we have $\sup_{\theta \in \mathbb{R}^n} |\hat{c}(\theta) - c(\theta)| \le 3\tau/16$.
\end{theorem}
\begin{proof}
\begin{ulitem}
Let $\kappa = 2^{-\lceil \log(101n/\tau)\rceil} \le \tau/(32\pi n)$ and let $\mathcal{N} = (\kappa\mathbb{Z} \cap [0, 1))^n$,
\end{ulitem}
so $|\mathcal{N}| \le (202n/\tau)^n$. Every $\theta$ has, modulo $\mathbb{Z}^n$, some $\theta' \in \mathcal{N}$ with $|\theta_j - \theta'_j| \le \kappa$ for all $j$. Then $|\phi_\theta(x) - \phi_{\theta'}(x)| \le 2\pi n\kappa \le \tau/16$ for all $x \in \{0, 1\}^n$, so both $\hat{c}$ and $c$ move by at most $\tau/16$. For fixed $\theta'$, Lemma~\ref{lem:hoeffding} gives $\Pr[|\hat{c}(\theta') - c(\theta')| \ge \tau/16] \le 4 e^{-m\tau^2/1024}$. A union bound over $\mathcal{N}$ completes the proof.
\end{proof}

\begin{corollary}[Statistical certificates]\label{cor:statcert}
For all integers $n, m \ge 1$ and reals $\tau \in (0, 1]$, $\delta \in (0, 1)$ with $m \ge \frac{1024}{\tau^2}\bigl(n\ln\frac{202\,n}{\tau} + \ln\frac{4}{\delta}\bigr)$ (as in Theorem~\ref{thm:uniformest}), every fixed design $x_1, \dots, x_m \in \{0, 1\}^n$, and independent fair labels $y_1, \dots, y_m \in \{-1, 1\}$, we have $\sup_{\theta \in \mathbb{R}^n} |\hat{c}(\theta)| \le 3\tau/16$ with probability at least $1 - \delta$. The exponential-time test that certifies $\sup_{\theta \in \mathbb{R}^n} |\hat{c}(\theta)| < \tau$ exactly when $\max_{\theta' \in \mathcal{N}} |\hat{c}(\theta')| < \tau/2$ is therefore sound for every sign labeling $y \in \{-1, 1\}^m$ and succeeds with probability at least $1 - \delta$ under random labels.
\end{corollary}
\begin{proof}
Under the null hypothesis $c \equiv 0$. Soundness holds because $\sup_\theta |\hat{c}| \le \max_{\mathcal{N}} |\hat{c}| + \tau/16$.
\end{proof}

At any fixed success probability strictly above $1/2$ and $n\ge48$, the sample bound of Theorem~\ref{thm:uniformest} is optimal up to the factor $\log(n/\tau)$ in the worst case, already for designs supported on the unit vectors.

\begin{theorem}[Lower bound for phase certificates]\label{thm:certlb}
Let $\tau \in (0, 1]$, $n \ge 48$, and $1 \le m \le n/(48\tau^2)$. There is a design $x_1, \dots, x_m \in \{e_1, \dots, e_n\}$ such that, for independent fair signs $y_i$,
\[
\Pr\Bigl[\sup_\theta |\hat{c}(\theta)| \ge \tau\Bigr] \;\ge\; \frac{1}{2}.
\]
Consequently every test that certifies $\sup_\theta |\hat{c}(\theta)| < \tau$ only when this holds, and that succeeds with probability greater than $1/2$ on every design under random labels, reads more than $n/(48\tau^2)$ rows.
\end{theorem}
\begin{proof}
If $m < n$, let the rows be $e_1, \dots, e_m$. Choosing $\phi_\theta(e_i) = e^{2\pi\mathrm{i}\theta_i} = y_i$ gives $\hat{c}(\theta) = 1$.

Suppose $m \ge n$ and let $k = \lfloor m/n\rfloor \ge 1$. Assign $k_j \in \{k, k + 1\}$ rows to each $e_j$, with $\sum_j k_j = m$, and let $T_j$ be the sum of the signs of the rows equal to $e_j$. Then $\hat{c}(\theta) = \frac{1}{m}\sum_j T_j e^{2\pi\mathrm{i}\theta_j}$, and since the $\theta_j$ are free, $\sup_\theta |\hat{c}(\theta)| = \frac{1}{m}\sum_j |T_j| =: Z/m$. Since $\mathbb{E}T_j^2 = k_j$ and $\mathbb{E}T_j^4 \le 3k_j^2$, H\"older's inequality $\mathbb{E}T^2 \le (\mathbb{E}|T|)^{2/3}(\mathbb{E}T^4)^{1/3}$ gives $\mathbb{E}|T_j| \ge \sqrt{k_j/3}$, so $\mathbb{E}Z \ge n\sqrt{k/3}$. Also $\Var Z \le \sum_j \mathbb{E}T_j^2 = m$. By Chebyshev's inequality,
\[
\Pr[Z < \mathbb{E}Z/2] \le \frac{4m}{n^2 k/3} \le \frac{12(k + 1)}{nk} \le \frac{24}{n} \le \frac{1}{2}.
\]
Otherwise $Z/m \ge \frac{n\sqrt{k/3}}{2(k + 1)n} \ge \frac{1}{4\sqrt{3k}} \ge \frac{\sqrt{n}}{4\sqrt{3m}} \ge \tau$, using $k \le m/n$ and $m \le n/(48\tau^2)$.
\end{proof}

\subsection{Weak learning}
\begin{proposition}[A statistically efficient weak learner]\label{prop:statwl}
Let $n \ge 1$ be an integer, $a \ge 1$ be real, $\tau = 2^{-a}$ and $\eta \in (0, 1)$. There is an algorithm (a weak learner with parameters $(a, \tau)$ in the log-cost RAM model of Definition~\ref{def:wl}, with evaluator, evaluation-time bound and dyadic precision bound independent of $\eta$ and $Q$) that draws at most $m = \lceil 1024\tau^{-2}(n\ln(202n/\tau) + \ln(4/\eta))\rceil$ independent samples of an arbitrary law $Q$ of $(X, R)$ on $\{0, 1\}^n \times \{-1, 1\}$ and outputs a function $g : \{0, 1\}^n \to [-1, 1]$ with dyadic values. If $\sup_{\theta \in \mathbb{R}^n} |\mathbb{E}_Q R\phi_\theta(X)| \ge 2\tau$, then $\mathbb{E}_Q[R g(X)] \ge \tau$ with probability at least $1 - \eta$. The output has $O(n(a + \log n))$ bits and is evaluated in $\poly(n, a)$ bit operations. The algorithm runs in time $2^{O(n(a + \log n))}\log(2/\eta)$, with all implicit constants and the polynomial degree independent of $n, a, \eta$ and $Q$, and all resource bounds holding deterministically on every run.
\end{proposition}
\begin{proof}
Compute $\hat{c}$ on the net $\mathcal{N}$ of Theorem~\ref{thm:uniformest} and let $\hat{\theta}$ maximize $|\hat{c}|$ there. Let $\hat{\alpha}$ be a multiple of $\tau/16$ within $\tau/32$ of $\arg \hat{c}(\hat{\theta})$. Let $v(x) = \cos(2\pi\langle\hat{\theta}, x\rangle - \hat{\alpha}) = \Re(e^{-\mathrm{i}\hat{\alpha}}\phi_{\hat{\theta}}(x))$, and let $g$ round $v$ toward zero to a multiple of $2^{-a-2}$, computing $v$ to precision $2^{-a-3}$. Then $|g - v| \le \tau/2$.

On the event of Theorem~\ref{thm:uniformest}, let $\theta^*$ attain $\sup_\theta |c(\theta)| \ge 2\tau$ (the supremum is attained modulo $\mathbb{Z}^n$), and let $\theta'' \in \mathcal{N}$ be its neighbor. Then
\[
|\hat{c}(\hat{\theta})| \ge |\hat{c}(\theta'')| \ge |c(\theta^*)| - \tau/16 - \tau/16 \ge 2\tau - \tau/8,
\]
and $\mathbb{E}[R v(X)] = \Re(e^{-\mathrm{i}\hat{\alpha}} c(\hat{\theta})) \ge |\hat{c}(\hat{\theta})| - \tau/32 - \tau/16 \ge \frac{3}{2}\tau$. Hence $\mathbb{E}[R g(X)] \ge \tau$. The description consists of $\hat{\theta}$ ($n\lceil \log(101n/\tau)\rceil$ bits), $\hat{\alpha}$ and $a$.
\end{proof}

\begin{theorem}[Weak learning needs $n 4^a$ samples]\label{thm:wllb}
Let $n \ge 1$, $a \ge 1$ and $\tau = 2^{-a}$. For $b \in \{\pm 1\}^n$ let $Q_b$ be the law of $(X, R)$ on $\{0, 1\}^n \times \{-1, 1\}$ in which $X$ is uniform on the unit vectors $e_1, \dots, e_n$ and $\mathbb{E}[R \mid X = e_j] = 2\tau b_j$. Then $\sup_\theta |\mathbb{E}_{Q_b} R\phi_\theta(X)| = 2^{1-a}$ for every $b$. If an algorithm draws at most $m$ samples of $Q_b$ and outputs $g : \{0, 1\}^n \to [-1, 1]$, then, for uniformly random $b$,
\[
\mathbb{E}_b\,\mathbb{E}\bigl[\mathbb{E}_{Q_b}[R g(X)]\bigr] \;\le\; 6\tau^2\sqrt{m/n},
\]
where the inner expectation is over the samples and the coins of the algorithm. Consequently, every weak learner with parameters $(a, \rho)$, run with $\eta \le \min\{1/4, \rho 2^{a-3}\}$, uses at least $n\rho^2 16^a/144$ samples on some $Q_b$; for $\rho = 2^{-a}$ and $\eta \le 1/8$ this is $n 4^a/144$.
\end{theorem}
\begin{proof}
\emph{The promise.} $\mathbb{E}_{Q_b}[R\phi_\theta(X)] = \frac{2\tau}{n}\sum_j b_j e^{2\pi\mathrm{i}\theta_j}$ has modulus at most $2\tau = 2^{1-a}$, with equality for $\theta_j \in \{0, \frac{1}{2}\}$ chosen so that $e^{2\pi\mathrm{i}\theta_j} = b_j$.

\emph{Information.} Pad the sample to exactly $m$ points, and let $\mathcal{S}$ denote the samples. Then $\mathbb{E}_{Q_b}[R g(X)] = \frac{2\tau}{n}\sum_j b_j g(e_j)$, and $g(e_j) \in [-1, 1]$ is a function of $\mathcal{S}$ and of coins independent of $b$. Hence $\mathbb{E}[b_j g(e_j)] \le \mathbb{E}|\mathbb{E}[b_j \mid \mathcal{S}]|$. The sample points are independent of $b$. Given them, the labels at different points are independent, those at $e_j$ depend on $b$ only through $b_j$, and the coordinates of $b$ are independent. So, given the sample points (with $N_j$ samples falling on $e_j$), the conditional expectation of $|\mathbb{E}[b_j \mid \mathcal{S}]|$ is the total variation distance between the laws of $N_j$ independent signs of mean $2\tau$ and of mean $-2\tau$. It is $0$ when $N_j = 0$. For $\tau \le 1/4$, by Pinsker's inequality it is at most $\sqrt{N_j\,\KL/2}$, where $\KL = 2\tau\ln\frac{1 + 2\tau}{1 - 2\tau} \le \frac{32}{3}\tau^2$, using $\ln\frac{1 + x}{1 - x} \le \frac{2x}{1 - x^2}$; hence it is at most $3\tau\sqrt{N_j}$. For $\tau \in (1/4, 1/2]$ the same bound holds directly: the distance is $2\tau \le 3\tau$ when $N_j = 1$, and at most $1 < \frac{3\sqrt{2}}{4} < 3\tau\sqrt{N_j}$ when $N_j \ge 2$. By Jensen's inequality, $\sum_j \mathbb{E}\sqrt{N_j} \le n\sqrt{m/n}$. Therefore $\mathbb{E}_b\mathbb{E}[\mathbb{E}_{Q_b} R g] \le \frac{2\tau}{n}\cdot 3\tau \cdot n\sqrt{m/n}$.

\emph{Consequence.} Suppose a weak learner with parameters $(a, \rho)$ is run with $\eta \in (0, 1)$ satisfying $\eta \le \min\{1/4, \rho 2^{a-3}\}$ (in particular $\rho > 0$), and succeeds on every $Q_b$ so that $\mathbb{E}_{Q_b}[R g] \ge \rho$ with probability at least $1 - \eta$. Since $\mathbb{E}_{Q_b}[R g] \ge -2\tau$ always, its expectation is at least $(1 - \eta)\rho - 2\tau\eta \ge \frac{3}{4}\rho - \frac{1}{4}\rho = \frac{\rho}{2}$. Let $m$ be the maximum number of samples drawn over the finitely many positive-probability runs across all $Q_b$; padding unused draws to $m$ samples yields $\rho/2 \le 6\tau^2\sqrt{m/n}$, that is, $m \ge n\rho^2/(144\tau^4) = n\rho^2 16^a/144$. Thus some positive-probability run on some $Q_b$ uses at least $n\rho^2 16^a/144$ samples. For $\rho = 2^{-a}$, we have $\min\{1/4, \rho 2^{a-3}\} = 1/8$ and $n\rho^2 16^a/144 = n 4^a/144$.
\end{proof}

Together with Proposition~\ref{prop:statwl}, weak learning with parameters $(a,2^{-a})$ costs $n4^a$ samples up to a factor $O(a+\log n)$ at any fixed failure probability in $(0,1/8]$. The lower bound concerns this weak-learning task; it is not a lower bound for agnostic learning of a particular class.

\subsection{Learning by correlation maximization over the phase ball}\label{sec:10.3}

At fixed confidence, boosting the weak learner of Proposition~\ref{prop:statwl} would cost $T=O(4^a)$ rounds of $O(4^an(a+\log n))$ samples each (when used at a compatible target accuracy). Maximizing the empirical correlation directly over the phase ball avoids the rounds. For $W\ge1$ let
\[
 \mathcal G_W=\{\clip(F):\ F\text{ real},\ \pw F\le W\},\qquad\clip(t)=\max\{-1,\min\{1,t\}\}.
\]

\begin{lemma}[Uniform convergence on the clipped phase ball]\label{lem:rad}
Let $W \ge 1$, $\varepsilon \in (0, 1]$, $\delta \in (0, 1)$, and $\Lambda_0 = (n + 1)\ln(2048\, n W/\varepsilon)$. Let $(X_i, Y_i)_{i \le m}$ be i.i.d.\ from any law on $\{0, 1\}^n \times \{-1, 1\}$. If
\[
m \;\ge\; \frac{2048}{\varepsilon^2}\Bigl(W^2 \Lambda_0 + \ln\frac{2}{\delta}\Bigr),
\]
then with probability at least $1 - \delta$, $\sup_{g \in \mathcal{G}_W} \bigl|\frac{1}{m}\sum_i Y_i g(X_i) - \mathbb{E}[Y g(X)]\bigr| \le \varepsilon/8$.
\end{lemma}
\begin{proof}
\begin{ulitem}
For a fixed sample let $\widehat{\mathfrak{R}}(\mathcal{H}) = \mathbb{E}_\sigma \sup_{g \in \mathcal{H}} \frac{1}{m}\sum_i \sigma_i g(X_i)$ with independent fair signs $\sigma_i$;
\end{ulitem}
since $\sigma_i Y_i$ are again independent fair signs, labels do not affect it. We use four standard facts about Rademacher complexity~\cite[Chapter~26]{ph:ssbd}: symmetrization, contraction by a $1$-Lipschitz function, invariance under convex hulls, and Massart's finite-class lemma.

\emph{Atoms.} By Lemma~\ref{lem:pwbasic}(d), every real $F$ with $\|F\|_\Phi \le W$ is a combination $\sum_\nu |c_\nu| a_\nu$ with $\sum_\nu |c_\nu| \le W$ of atoms $a(x) = \cos(2\pi\langle\theta, x\rangle + \alpha)$. The set $\mathcal{A}$ of atoms is symmetric, so $F \in W\cdot\conv(\mathcal{A})$. By contraction ($\clip$ is $1$-Lipschitz) and convex hulls, $\widehat{\mathfrak{R}}(\mathcal{G}_W) \le W\,\widehat{\mathfrak{R}}(\mathcal{A})$.

\emph{A net of atoms.}
\begin{ulitem}
Let $\kappa = 2^{-\lceil \log(256\pi nW/\varepsilon)\rceil}$ and $J = 2^{\lceil \log(128\pi W/\varepsilon)\rceil}$, and let $\mathcal{A}'$ consist of the atoms with $\theta \in (\kappa\mathbb{Z} \cap [0, 1))^n$ and $\alpha \in \frac{2\pi}{J}\mathbb{Z} \cap [0, 2\pi)$.
\end{ulitem}
\begin{ulitem}
Every atom is within $2\pi n\kappa + \pi/J \le \varepsilon/(64W)$ of some element of $\mathcal{A}'$, uniformly on $\{0, 1\}^n$, and $|\mathcal{A}'| \le (512\pi nW/\varepsilon)^n(256\pi W/\varepsilon) \le e^{\Lambda_0}$.
\end{ulitem}
By Massart's lemma, $\widehat{\mathfrak{R}}(\mathcal{A}) \le \sqrt{2\Lambda_0/m} + \varepsilon/(64W)$.

\emph{Concentration.} $\mathcal{G}_W$ is closed under $g \mapsto -g$, so symmetrization gives $\mathbb{E}\sup_g |\frac{1}{m}\sum_i Y_i g(X_i) - \mathbb{E}[Y g]| \le 2\mathbb{E}\widehat{\mathfrak{R}}(\mathcal{G}_W) \le 2W\sqrt{2\Lambda_0/m} + \varepsilon/32$. Changing one sample changes the supremum by at most $2/m$, so by McDiarmid's inequality the supremum exceeds its mean by more than $\sqrt{2\ln(1/\delta)/m}$ with probability at most $\delta$. With the stated $m$, $2W\sqrt{2\Lambda_0/m} \le \varepsilon/16$ and $\sqrt{2\ln(1/\delta)/m} \le \varepsilon/32$.
\end{proof}

\begin{theorem}[Learning by correlation maximization]\label{thm:erm}
Let $n \ge 1$, let $\mathcal{F}$ be a nonempty class of functions $\{0, 1\}^n \to \{-1, 1\}$, let $\varepsilon \in (0, 1/2]$, $\delta \in (0, 1)$, $\mu$ the marginal of $X$, and let $W \ge \max\{1, W_{\mathcal{F}, \mu}(\varepsilon)\}$ be given. The following algorithm is an agnostic learner for $\mathcal{F}$ with excess error $\varepsilon$ and confidence $1 - \delta$ (for any tie-breaking rules in Steps~2 and~3 such that Step~2 depends only on the first $m_1$ samples).
\begin{enumerate}[label=\arabic*.]
\item Let $k = \lceil 256 W^2/\varepsilon^2\rceil$ and $b = \lceil \log(256 W/\varepsilon)\rceil$. Let $\mathcal{G}$ be the set of functions $\clip\bigl(\frac{W}{k}\sum_{l=1}^k \llbracket a_l\rrbracket\bigr)$ with $a_l \in \mathcal{A}' \cup \{0\}$, where $\mathcal{A}'$ is the net of Lemma~\ref{lem:rad} and $\llbracket a\rrbracket$ rounds $a(x)$ toward zero to a multiple of $2^{-b}$.
\item Draw $m_1 = \lceil 2048\varepsilon^{-2}(W^2\Lambda_0 + \ln(4/\delta))\rceil$ samples, and let $\hat{g} \in \mathcal{G}$ maximize the empirical correlation $\frac{1}{m_1}\sum_i Y_i g(X_i)$.
\item Let $K = \lceil 16/\varepsilon\rceil$ and $T_\kappa = -1 + (2\kappa - 1)/K$ for $\kappa \in [K]$. On $m_2 = \lceil 512\varepsilon^{-2}\ln(4K/\delta)\rceil$ fresh samples, output the classifier $h = \sgn(\hat{g} - T_\kappa)$ of largest empirical correlation.
\end{enumerate}
For a uniform log-cost RAM realization (with single fixed training and prediction programs independent of $n, W, \varepsilon, \delta, \mathcal{F}, \mu, \mathcal{D}$, deterministic resource bounds on every run, and absolute implicit constants and polynomial degree), replace $(W, \varepsilon, \delta)$ by their dyadic roundings $W' = 2^{r_W} \in [W, 2W)$, $\varepsilon' = 2^{-r_\varepsilon} \in (\varepsilon/2, \varepsilon]$, and $\delta' = 2^{-r_\delta} \in (\delta/2, \delta]$, where $r_W = \lceil\log W\rceil$, $r_\varepsilon = \lceil\log(1/\varepsilon)\rceil$, and $r_\delta = \lceil\log(1/\delta)\rceil$, and pass a self-delimiting binary encoding of $(r_W, r_\varepsilon, r_\delta, m_1', m_2', p_\kappa')$ on the parameter tape (where $m_1', m_2'$ are evaluated at $(W', \varepsilon', \delta')$ and $p_\kappa' = \lceil\log(256\pi nW'/\varepsilon')\rceil$; its length is charged to training time and peak memory). This agrees with Steps~1--3 on dyadic $(W, \varepsilon, \delta)$, runs Steps~1--3 at $(W', \varepsilon', \delta')$ on $m_1' + m_2'$ samples (with Step~2 depending only on the first $m_1'$ samples), achieves excess error $\varepsilon$ and confidence $1 - \delta$ for $\mathcal{F}$, uses $O\bigl((W^2 n\log(nW/\varepsilon) + \log(1/\delta))/\varepsilon^2\bigr)$ samples, outputs a hypothesis of $O(W^2 n\log(nW/\varepsilon)/\varepsilon^2)$ bits evaluated in time $\poly(W/\varepsilon, n)$, and runs in time $2^{O(W^2 n\log(nW/\varepsilon)/\varepsilon^2)}\log(2/\delta)$.
\end{theorem}
\begin{proof}
Let $f^* \in \mathcal{F}$ attain $\opt_{\mathcal{F}}$; the minimum exists because $\mathcal{F}$ is a set of functions on a finite set. There is a real $F^*$ with $\mathbb{E}_\mu|f^* - F^*| \le \varepsilon/8$ and $\|F^*\|_\Phi \le W$. Every correlation below is with $Y$ under $\mathcal{D}$.

\emph{Clipping.} $\clip$ is the projection onto $[-1, 1]$ and $f^*$ takes values in $\{\pm 1\}$, so $g^* = \clip(F^*)$ satisfies $|f^* - g^*| \le |f^* - F^*|$ pointwise. As in Lemma~\ref{lem:transfer}, $\mathbb{E}[Y g^*] \ge \mathbb{E}[Y f^*] - \varepsilon/8$.

\emph{Sparsification.} Write $F^* = W\sum_\nu p_\nu a_\nu$ with a probability vector $p$ over atoms and the zero function, which absorbs the slack $W - \sum_\nu |c_\nu|$. Let $A_1, \dots, A_k$ be independent with law $p$, and $F_k = \frac{W}{k}\sum_l A_l$. Then $\mathbb{E}\,\mathbb{E}_\mu|F^* - F_k|^2 \le W^2/k \le \varepsilon^2/256$, so some choice satisfies $\mathbb{E}_\mu|F^* - F_k| \le \varepsilon/16$. Replacing every atom by a nearest element of $\mathcal{A}'$ changes $F_k$ by at most $\varepsilon/64$ uniformly, and rounding by at most $W 2^{-b} \le \varepsilon/256$. Since $\clip$ is $1$-Lipschitz, some $g' \in \mathcal{G}$ has $\mathbb{E}_\mu|g' - g^*| < \varepsilon/8$, and hence $\mathbb{E}[Y g'] \ge \mathbb{E}[Y f^*] - \varepsilon/4$.

\emph{Empirical maximization.} Every element of $\mathcal{G}$ is within $\varepsilon/256$ uniformly of an element of $\mathcal{G}_W$, because the unrounded combinations have phase weight at most $W$. On the event of Lemma~\ref{lem:rad}, with $\delta/2$ in place of $\delta$, every $g \in \mathcal{G}$ therefore has empirical correlation within $\varepsilon/8 + \varepsilon/128$ of its correlation. So $\mathbb{E}[Y\hat{g}] \ge \mathbb{E}[Y g'] - \varepsilon/4 - \varepsilon/64 \ge \mathbb{E}[Y f^*] - 33\varepsilon/64$.

\emph{Thresholds.} For $v \in [-1, 1]$, the number of $\kappa$ with $T_\kappa \le v$ is within $\frac{1}{2}$ of $K(1 + v)/2$, so $\bigl|\frac{1}{K}\sum_\kappa \sgn(v - T_\kappa) - v\bigr| \le 1/K \le \varepsilon/16$. Averaging over $\kappa$ at $v = \hat{g}(X)$ shows that some threshold has $\mathbb{E}[Y\sgn(\hat{g}(X) - T_\kappa)] \ge \mathbb{E}[Y\hat{g}] - \varepsilon/16$. This is the derandomized form of the identity $\mathbb{E}_T \sgn(v - T) = v$ for $T$ uniform on $[-1, 1]$.

\emph{Validation.} By Lemma~\ref{lem:hoeffding} and a union bound, with probability at least $1 - \delta/2$ all $K$ empirical correlations are within $\varepsilon/16$ of their means, and the selected $h$ has $\mathbb{E}[Y h] \ge \mathbb{E}[Y f^*] - 33\varepsilon/64 - \varepsilon/16 - \varepsilon/8 > \mathbb{E}[Y f^*] - 2\varepsilon$. By~\eqref{eq:errcorr}, $\err(h) \le \opt_{\mathcal{F}} + \varepsilon$.

\emph{Resources.} The hypothesis consists of $k$ indices into $\mathcal{A}' \cup \{0\}$, each of $O(\Lambda_0)$ bits, and the threshold index. Evaluating it computes $k$ cosines of dyadic multiples of $2\pi$ to $b + O(1)$ bits. The search enumerates $|\mathcal{G}| \le (e^{\Lambda_0} + 1)^k$ candidates on $m_1$ samples.
\end{proof}

The guarantee depends on $\cF$ only through the number $W$, which may be any upper bound on $W_{\cF,\mu}(\eps)$ for the true marginal, and it uses the population quantity, as Lemma~\ref{lem:transfer} allows. For $a\ge a_{\cF,\mu}(\eps)$ take $W=\max\{1,\eps2^a/16\}$; then $W/\eps\le2^a/15$, because $W_{\cF,\mu}(\eps)\ge1-\eps/8$, and the sample complexity is $O(4^a(n(a+\log n)+\log(1/\delta)))$, which improves the $16^a$ dependence that boosting the weak learner would give. The algorithm is exhaustive and takes exponential time; it does not by itself give a subexponential learner.

\subsection{The interface versus unrestricted learners}
The $n4^a$ benchmark applies to certification on arbitrary designs (for $n\ge48$) and to weak learning with promise $2^{1-a}$ and output correlation $2^{-a}$, up to a factor $O(a+\log n)$ at any fixed failure probability in $(0,1/8]$. For a particular comparator class, one can also use its VC dimension. Empirical risk minimization needs $O((\mathrm{VC}(\cF)+\log(1/\delta))/\eps^2)$ examples~\cite{ph:ssbd}.

\smalltitle{One or two tests.}
For a single halfspace, the VC dimension is $n+1$. In comparison, Lemma~\ref{lem:halfspace} and Theorem~\ref{thm:halfspace-lb} place $n(W_\cF(\eps)/\eps)^2$ between $\Omega(n^3/\eps^2)$ and $O(n^3\log^2 n/\eps^2)$. For two halfspaces the VC benchmark is still $O((n+\log(1/\delta))/\eps^2)$. The identity
$\mathrm{AND}(y_1,y_2)=(y_1+y_2+y_1y_2-1)/2$
and Theorem~\ref{thm:composition}(b) with $\delta=0$ give $W\le2P^2=O(n^2\log^2 n)$. Thus Theorem~\ref{thm:erm} uses $\widetilde O(n^5/\eps^2)$ examples at fixed confidence.

\smalltitle{Many tests.}
For arbitrary Boolean functions of $k\le n$ halfspaces, the VC dimension is at least $2^k$: functions of the first $k$ coordinates shatter $\{0,1\}^k\times\{0\}^{n-k}$. The phase-weight bounds in Theorem~\ref{thm:repr}(b) quantify the dependence on both $k$ and the ambient dimension.

\subsection{Time and sample complexity}\label{sec:gap}
In the regime $a\le n^{1-\gamma}$ for fixed $0<\gamma<1$, the two implementations of Theorem~\ref{thm:master} achieve the same training-time exponent, $n/\log\log n$. Representative cancellation uses roughly as many examples as training steps. Reusing examples reduces the sample bound to $2^{n/2^{(\log n)^{\Omega(1)}}}$. Exhaustive optimization in Theorem~\ref{thm:erm} reaches the statistical scale by searching $2^{O(4^an(a+\log n))}$ candidates.

How much further can sample reuse take us? The relevant cost is the number of rows in the certificate. Corollary~\ref{cor:statcert} and Theorem~\ref{thm:certlb} place the statistical requirement at $n4^a$ rows up to a factor $O(a+\log n)$ at fixed confidence, for $n\ge48$. Our efficient certificate uses $m\ge2^{4B/2^\ell}$ rows. In our construction $L\le2^\ell$ and $t=\Theta_\gamma(\log n)$. The correlation budget is $L2^ta\le n^{1-\Omega(1)}$, while the block schedule has $H'_\ell\le (\ell+2)^{-1}t$. To make its training bound subexponential we need $H'_\ell\to\infty$, which requires $\ell=o(\log n)$. Then $B\ge n/\ln(t+2)$ and $2^\ell=n^{o(1)}$, so $\log m\ge4B/2^\ell=n^{1-o(1)}$ in this regime. This motivates the search for an algorithm with training time $2^{O(n/\log\log n)}$, or even $2^{o(n)}$, whose samples and hypothesis length are $2^{O(a)}\poly(n,\log(1/\delta))$ (Open problem~\ref{op:samples}).

\subsection{Proof of Theorem~\ref{thm:stat}}
Part~(a) follows from Proposition~\ref{prop:statwl} and Theorem~\ref{thm:wllb}.
For the upper bound in~(b), set $\tau'=2^{-\lceil a\rceil}\in(2^{-a-1},2^{-a}]$. Compute the empirical phase correlations on the dyadic net of Theorem~\ref{thm:uniformest} at scale $\tau'$ using certified rational approximations to their complex values of error at most $\tau'/16$ in modulus. Issue the certificate if all the computed moduli are less than $\tau'/2$ (compare squared rational moduli). The true maximum over all frequencies is then at most $\tau'/2+\tau'/16+\tau'/16<\tau'$. Under fair labels the true maximum is at most $3\tau'/16$ with the required probability by Theorem~\ref{thm:uniformest}, and the test succeeds. The number of grid points is $2^{O(n(a+\log n))}$; fixed-precision evaluation and summation over the $m$ rows take at most $m^2\poly(n,a)$ bit operations per grid point. The lower bound is Theorem~\ref{thm:certlb} with $\tau=2^{-a}$ and $n\ge48$.

For~(c), let $A=\lceil a\rceil$, $r=\lceil\log(1/\eps)\rceil$, and take $W'=\max\{1,2^{A-r-3}\}$. Since $2^{-r}>\eps/2$ and $2^a\ge16 W_{\cF,\mu}(\eps)/\eps$, this is at least $W_{\cF,\mu}(\eps)$ and at most $O(\max\{1,\eps2^a/16\})$. In particular $W'/\eps=O(2^a)$, since $W_{\cF,\mu}(\eps)\ge1-\eps/8$. Apply the dyadic implementation in the proof of Theorem~\ref{thm:erm} with radius $W'$, working accuracy $e=2^{-r}$ and rounded failure budget, retaining the original comparator approximation tolerance $\eps/8$. The proof there gives the bound at the original $\eps$ without requiring a bound on $W_{\cF,\mu}(e)$. The sample counts may be computed from safe integer upper bounds for the logarithms in Steps~2 and~3.

\section{Computational context and open problems}\label{sec:limits}

Approximate phase weight gives a common route from the structure of a comparator class to subexponential-time agnostic learning. The two implementations exploit this route in different ways, and the statistical characterization identifies a benchmark for further computational improvements.

\subsection{A connection to agnostic parity learning}
\begin{theorem}[Parity barrier; Section~\ref{sec:limits}]\label{thm:parity-intro}
For every integer $n \ge 1$, De Morgan formulas with at most $n + 1$ halfspace leaves, and threshold trees of depth at most $\lceil\log(n + 1)\rceil$, compute every parity function $\chi_S(x) = (-1)^{\sum_{i \in S} x_i}$ on $\{0, 1\}^n$ (for all $S \subseteq [n]$, including $\chi_\emptyset \equiv 1$). Consequently, for either class $\mathcal{F}_n$, a uniform agnostic learner (in the log-cost RAM model, given $n$ and $T(n)$) with time bound $T(n) = 2^{o(n/\log n)}$---meaning that for every $n \ge 1$ it halts within $T(n)$ bit operations on every run and, for every distribution on $\{0, 1\}^n \times \{-1, 1\}$ with uniform marginal on $\{0, 1\}^n$, outputs with probability at least $2/3$ a hypothesis with $\err \le \opt_{\mathcal{F}_n} + 1/8$ that can be evaluated within $T(n)$ bit operations on every input---yields a uniform algorithm $B$ (given $n$ and $T(n)$) halting within $T'(n) = 2^{o(n/\log n)}$ bit operations on every run that, for every $n \ge 1$ and every $S \subseteq [n]$, distinguishes i.i.d.\ LPN samples $(X, \chi_S(X)(-1)^e)$ ($X$ uniform on $\{0, 1\}^n$, $e \sim \Bernoulli(1/4)$ independent) from i.i.d.\ samples $(X, \zeta)$ ($X$ uniform on $\{0, 1\}^n$, $\zeta$ uniform on $\{-1, 1\}$ independent) with one-sided advantage at least $1/2$ (probability of accepting LPN samples minus probability of accepting uniform-label samples is at least $1/2$).
\end{theorem}

\begin{lemma}[Parities are halfspace compositions]\label{lem:parity}
Let $S \subseteq [n]$ with $|S| = s \ge 1$, let $v(x) = \sum_{i \in S} x_i$, and let $\chi_S(x) = (-1)^{v(x)}$. Then $\chi_S$ is computed by a threshold decision tree of depth $\lceil \log(s + 1)\rceil$, and by a De Morgan formula with at most $s + 1$ halfspace leaves.
\end{lemma}
\begin{proof}
For the tree, binary search for $v \in \{0, \dots, s\}$ using the tests $\mathbf{1}[v \ge j]$, and label the leaves by $(-1)^v$. For the formula, $v$ is odd if and only if $\bigvee_{j\text{ odd}} \bigl(\mathbf{1}[v \ge j] \wedge \neg\mathbf{1}[v \ge j + 1]\bigr)$, where $\mathbf{1}[v \ge s + 1]$ is omitted. Negate this formula and push the negations to the leaves.
\end{proof}

\begin{proposition}[Parity barrier]\label{prop:lpn}
Let $\mathcal{F} = (\mathcal{F}_n)_{n \ge 0}$ be a family of classes of functions $\{0, 1\}^n \to \{-1, 1\}$ such that, for every integer $n \ge 0$, $\mathcal{F}_n$ contains all parities $\chi_s(x) = (-1)^{\langle s, x\rangle}$ with $s \in \{0, 1\}^n$ (where $\langle s, x\rangle = \sum_{i=1}^n s_i x_i$). Suppose that for a function $T : \mathbb{N} \to \mathbb{N}$ there is a uniform algorithm $\mathcal{A}$ in the log-cost RAM model (with fixed-count deterministic loops, capped sub-execution and hypothesis evaluation, time bound $T(n)$ provided as an input parameter, and bit-length cost $\lfloor\log_2 \max(v, 1)\rfloor + 1$ per register, address, or operand access---including writing a fair coin bit---and $n + 1$ per sample draw) such that, for every $n \ge 0$, $\mathcal{A}$ halts within $T(n)$ bit operations on every sample and coin stream, and for every distribution $\mathcal{D}$ on $\{0, 1\}^n \times \{-1, 1\}$ with uniform marginal on $\{0, 1\}^n$, with probability at least $2/3$ over i.i.d.\ samples from $\mathcal{D}$ and fair coins, $\mathcal{A}$ outputs a hypothesis $h : \{0, 1\}^n \to \{-1, 1\}$ (evaluated by $\mathcal{A}$'s fixed sample-free prediction program reading its final memory, defaulting to $1$ on timeout) that has $\err_{\mathcal{D}}(h) \le \opt_{\mathcal{F}_n}(\mathcal{D}) + 1/8$ and can be evaluated within $T(n)$ bit operations on every $x \in \{0, 1\}^n$. Then there exist a uniform algorithm $\mathcal{B}$ in the same model (given $n$ and $T(n)$) and constants $C, d \in \mathbb{N}$ (depending on $\mathcal{F}, T, \mathcal{A}$, but independent of $n$ and $s$) such that $\mathcal{B}$ halts within $C T(n) + C (n + 1)^d$ bit operations on every sample and coin stream, and for every $n \ge 0$ and every $s \in \{0, 1\}^n$ it distinguishes i.i.d.\ LPN samples with noise rate $1/4$, namely $(X, \chi_s(X)(-1)^e)$ with $X$ uniform on $\{0, 1\}^n$ and $e \sim \Bernoulli(1/4)$ independent of $X$, from i.i.d.\ samples $(X, \zeta)$ with $X$ uniform on $\{0, 1\}^n$ and $\zeta$ a uniform sign in $\{-1, 1\}$ independent of $X$, with one-sided advantage at least $1/2$: the probability that $\mathcal{B}$ outputs ``LPN'' on the LPN distribution minus the probability that it outputs ``LPN'' on the uniform-label distribution is at least $1/2$.
\end{proposition}
\begin{proof}
Given $n$ and $T(n)$, run $\mathcal{A}$'s training program in a capped sub-execution with budget $T(n)$ (so it halts within $T(n)$ bit operations). Draw $400$ fresh samples $(X_1, Y_1), \dots, (X_{400}, Y_{400})$, evaluate the output hypothesis $h$ on each $X_i$ with a step cap of $T(n)$ (defaulting to $h(X_i) = 1$ if evaluation does not halt within $T(n)$ steps), and answer ``LPN'' if the empirical error $\hat{\err}(h) = \frac{1}{400}\sum_{i=1}^{400} \mathbf{1}[h(X_i) \ne Y_i]$ is at most $7/16$ (equivalently, at most $175$ errors out of $400$).

\emph{One-sided Hoeffding bound.} Recall Hoeffding's one-sided inequality~\cite{ph:hoeffding}: if $Z_1, \dots, Z_m$ are independent random variables in $[0, 1]$ and $\bar{Z} = \frac{1}{m}\sum_{i=1}^m Z_i$, then for every $\tau \ge 0$, both $\Pr[\bar{Z} - \mathbb{E}\bar{Z} \ge \tau]$ and $\Pr[\mathbb{E}\bar{Z} - \bar{Z} \ge \tau]$ are at most $e^{-2m\tau^2}$. (Unlike the two-sided bound of Lemma~\ref{lem:hoeffding}, which carries an extra factor of~$2$ and would yield $2/3 - 4e^{-800/256} < 1/2$ if applied additively, the one-sided form gives $e^{-2\cdot 400\cdot (1/16)^2} = e^{-800/256} = e^{-25/8} < 0.044 < 0.05$.)

\emph{LPN case.} Fix $n \ge 0$ and $s \in \{0, 1\}^n$. The LPN distribution $\mathcal{D}_s$ has uniform marginal on $\{0, 1\}^n$, and since $\chi_s \in \mathcal{F}_n$ satisfies $\err_{\mathcal{D}_s}(\chi_s) = \Pr[e = 1] = 1/4$, we have $\opt_{\mathcal{F}_n}(\mathcal{D}_s) \le 1/4$. Let $G$ be the event (depending only on the training samples and coins) that $\mathcal{A}$ outputs a hypothesis $h$ that halts in $T(n)$ bit operations on every input and satisfies $\err_{\mathcal{D}_s}(h) \le \opt_{\mathcal{F}_n}(\mathcal{D}_s) + 1/8 \le 3/8$. By assumption, $\Pr[G] \ge 2/3$. Conditioned on any training outcome in $G$, the $400$ fresh error indicators $Z_i = \mathbf{1}[h(X_i) \ne Y_i]$ are independent $\{0, 1\}$-valued random variables with mean $\err_{\mathcal{D}_s}(h) \le 3/8$, so $\hat{\err}(h) > 7/16$ implies $\hat{\err}(h) - \mathbb{E}\hat{\err}(h) \ge 7/16 - 3/8 = 1/16$. By the one-sided Hoeffding inequality, the conditional probability of answering ``LPN'' is at least $1 - e^{-800/256}$. Averaging over all training outcomes yields
\[
\Pr_{\mathcal{D}_s}[\text{``LPN''}] \;\ge\; \Pr[G]\bigl(1 - e^{-800/256}\bigr) \;\ge\; \frac{2}{3}\bigl(1 - e^{-800/256}\bigr) \;\ge\; \frac{2}{3} - e^{-800/256} \;>\; 0.62.
\]

\emph{Uniform-label case.} Under the null distribution $\mathcal{U}_n$ of $(X, \zeta)$ with $\zeta$ uniform on $\{-1, 1\}$ independent of $X$, conditioned on any training outcome, the resulting capped hypothesis $h : \{0, 1\}^n \to \{-1, 1\}$ satisfies $\err_{\mathcal{U}_n}(h) = \Pr[h(X) \ne \zeta] = 1/2$ on every fresh sample. Thus $\hat{\err}(h) \le 7/16$ implies $\mathbb{E}\hat{\err}(h) - \hat{\err}(h) \ge 1/2 - 7/16 = 1/16$, so by the one-sided Hoeffding inequality the conditional probability of answering ``LPN'' is at most $e^{-800/256} < 0.05$. Averaging over training outcomes gives $\Pr_{\mathcal{U}_n}[\text{``LPN''}] \le e^{-800/256} < 0.05$.

\emph{Advantage and running time.} Subtracting the two bounds gives distinguishing advantage
\[
\Pr_{\mathcal{D}_s}[\text{``LPN''}] - \Pr_{\mathcal{U}_n}[\text{``LPN''}] \;>\; 0.62 - 0.05 \;=\; 0.57 \;\ge\; \frac{1}{2}
\]
for every $n \ge 0$ and $s \in \{0, 1\}^n$. Running $\mathcal{A}$ costs $O(T(n))$ bit operations, drawing $400$ fresh samples costs $400(n + 1)$, evaluating $h$ (capped at $T(n)$ steps) on $400$ inputs costs $O(T(n))$, and tallying the error count against $175$ costs $O(1)$ (plus $O(\log\max(T(n), 1) + 1) = O(T(n) + 1)$ to read $T(n)$ and form constant multiples of it; in particular the case $T(n) = 0$ evaluates the trivial constant-$1$ hypothesis in $O(1)$ time, and $n = 0$ uses $O(T(0)) + O(1)$ time). In the formalized capped sub-execution semantics, an inner sub-execution that times out reverts its sample pointer, so to guarantee that the $400$ test samples are strictly disjoint from every sample ever inspected by $\mathcal{A}$ (including inside reverted sub-executions), the distinguisher runs a register-shifted copy of $\mathcal{A}$ followed inside the same outer sub-execution by a sample-draining loop of nesting depth equal to the loop depth of $\mathcal{A}$'s training program (plus a constant number of unrolled draws outside the sub-execution); by an iterated-logarithm bound on the number of samples readable in $T(n)$ bit operations, this drains past every sample index reachable by $\mathcal{A}$ in $O(T(n)) + O(n)$ bit operations while preserving $\mathcal{A}$'s output memory. Thus the total running time is at most $C T(n) + C (n + 1)$ bit operations for a constant $C \in \mathbb{N}$ depending only on $\mathcal{A}$ (so $d = 1$).
\end{proof}

By Lemma~\ref{lem:parity}, the formula and tree classes of Theorem~\ref{thm:compositions} contain all parities as soon as $s\ge n+1$ or $k\ge\lceil\log(n+1)\rceil$, which, together with Proposition~\ref{prop:lpn}, proves Theorem~\ref{thm:parity-intro}. The time bound $2^{O(n/\log n)}$ of Blum, Kalai and Wasserman~\cite{ph:bkw} provides a point of comparison. For the agnostic parity problem, Kalai, Mansour and Verbin~\cite{ph:kmv} obtain the same exponent under arbitrary marginals. In that setting the coordinates can remain Boolean throughout elimination. Our general algorithm works with real frequencies and accounts for the growing range of integer differences.

The comparison above concerns the parity-containing classes. The hardness results in Section~\ref{sec:related} address other time scales, access models or domains.

\subsection{Open problems}\label{sec:open}

\begin{problem}[The statistical scale]\label{op:samples}
Learn every class with $a_\cF(\eps)\le n^{1-\Omega(1)}$ in time $2^{O(n/\log\log n)}$ with $2^{O(a_\cF(\eps))}\poly(n,\log(1/\delta))$ samples and hypothesis length, the scale of Theorem~\ref{thm:stat}. The decisive special case is the intersection of two halfspaces on $\{0,1\}^n$ under arbitrary distributions: polynomial samples and time $2^{o(n)}$. Explicit recovery of a correlated phase, or an elimination scheme that reuses samples without coordinate growth, would suffice. Few-sample BKW variants for LWE~\cite{ph:lv} rely on uniform public vectors and do not apply directly.
\end{problem}

\begin{problem}[The exponent]
Agnostically learn the classes of Theorem~\ref{thm:compositions} in time $2^{O(n/\log n)}$. By Proposition~\ref{prop:lpn} this would be optimal unless LPN can be solved faster than by BKW. It seems to require eliminating real phases without coordinate growth.
\end{problem}

\begin{problem}[Representation gaps]
Determine $\max_fW(f,1/10)$ over intersections of $k$ halfspaces. Theorem~\ref{thm:repr} places $\log W$ between $\Omega(\sqrt k)$ and $O(\sqrt k\log n)$ for $k\le n$; for $n\ll k\le n^2$ no lower bound beyond $\Omega(\sqrt n)$ is known, and the tensor witnesses of Section~\ref{sec:lower} do not apply. Also determine $\max_hW(h,\eta)$ over single halfspaces, which lies between $\Omega(n)$ and $O(n\log n)$.
\end{problem}

\begin{problem}[Beyond the framework]
Agnostically learn threshold trees of depth $\Theta(n)$, formulas with $\Theta(n^2)$ halfspace leaves, or majorities of $\Theta(n)$ halfspaces in time $2^{o(n)}$. The dual witnesses behind Theorem~\ref{thm:lower} are agnostic instances in these classes on which the comparator has correlation greater than $1/3$ with the labels, while every phase has correlation $2^{-\Omega(n)}$ (see the proof of Theorem~\ref{thm:lifting}). So any such algorithm must exploit more than correlations with single phases.
\end{problem}

\appendix
\section{Completeness and cost of the certificate}\label{app:cert}

\subsection{Proof of Lemma~\ref{lem:params}}

(a) Compare $\sum_j 1/(\ell + j + 2)$ with $\int_0^t \mathrm{d}x/(\ell + x + 2)$, and use $\ell \ge 1$. (b) $a L 2^t \le n^{1-\gamma} \cdot n^{\gamma/4} \cdot n^{\gamma/2}$ and $8 \cdot 2^t \le 8n^{\gamma/2}$. By (a), $B \ge n/\log\log n$ for large $n$. (c) $c_{t-1} = O(\log n)$, and use (b). (d) $\log N_0 = L\log m \in [4B, 4B + \log m]$ with $\log m \le 4B/2^\ell + 1$; add $t\log(32q) = o(B)$. (e) follows from (b)--(d). (f) $L \le 2^\ell \le n^{\gamma/4}$ and $\log h \le \ell + t \le \log n$.

\subsection{Completeness: dependencies created by reuse}\label{app:compl}

Consider a modified process in which an overflow at some stage makes all later levels empty and sets the statistic to $0$. Without overflow it coincides with $\Cert$. Hence
\[
\Pr[\text{no certificate}] \le \Pr[\text{overflow}] + \Pr[C_t^{\mathrm{mod}} \ge \Delta].
\]

\paragraph{Overflow.} Fix a stage, a bucket of size $b$ and one of its bins. Conditional on earlier stages, the expected occupancy of the bin is $b/r_b \le q$. The expected number of $r$-subsets of the bucket landing in the bin is at most $\binom{b}{r} r_b^{-r} \le q^r/r!$. Since $r \le q$, the bin has more than $4q$ slots with probability at most $(q^r/r!)/\binom{4q}{r} \le 3^{-r}$. Each stage has at most $2N_j/q \le N_t$ bins, so a union bound over all $t$ stages gives $\Pr[\text{overflow}] \le t N_t 3^{-r} \le N_t^{-13}$, since $r \ge 10\log N_t$.

\paragraph{Nonnegativity.} In the modified process the final statistic is $0$ after an overflow. Otherwise, the last stage forms all ordered pairs within each bin $G$ of level $t - 1$, and every final vector is zero. By Lemma~\ref{lem:pairing}(a) with $\chi \equiv 1$, $N_t C_t^{\mathrm{mod}} = \sum_G \bigl(\sum_{\sigma \in G} y_\sigma\bigr)^2 \ge 0$. So Markov's inequality applies to $C_t^{\mathrm{mod}}$.

\paragraph{Expectation of the statistic.} Every occupied final slot $\sigma$ determines a complete ordered binary tree of depth $t$. Its $2^t$ leaves are level-$0$ slots, so its leaves carry $h = L 2^t$ row occurrences. The occupied slots and their ancestry are determined without using labels. Conditional on the design and all seeds, the label of $\sigma$ therefore has expectation $1$ if every row index occurs an even number of times among its $h$ row occurrences, and $0$ otherwise. Hence $\E[N_t C_t^{\mathrm{mod}}]$ is the expected number of occupied final slots with an \emph{even row multiset}. We split these slots into two types.

\paragraph{Type 1: a repeated level-$0$ leaf.} Let $b_j$ be the number of occupied level-$j$ slots whose tree has a repeated level-$0$ leaf, divided by $N_j$, so $b_0 = 0$. Without overflow, a slot lies in a bin of at most $4q$ slots and therefore occurs in fewer than $8q$ ordered pairs. Iterating, a level-$0$ slot occurs in at most $(8q)^j$ level-$j$ slots. A level-$(j + 1)$ slot of type $1$ arises in one of three ways.
\begin{itemize}[nosep]
\item From a type-$1$ slot: these contribute at most $8q\, b_j N_j / N_{j+1} = b_j/4$.
\item From a diagonal pair: these contribute at most $N_j / N_{j+1} = 1/(32q)$.
\item From two distinct slots sharing a leaf: each slot shares a leaf with at most $2^j (8q)^j$ others. Two distinct slots are placed in the same bin only if they have the same key and lie in a kept bucket of size $b \ge N_j/V$. By pairwise independence of the stage-$j$ hash, which is independent of the level-$j$ list, this has probability $1/r_b \le qV/N_j$. These contribute in expectation at most $N_j 2^j (8q)^j \cdot qV/N_j \cdot N_{j+1}^{-1} = 2^{-j} V/(32 N_0)$.
\end{itemize}
Counting all pairs before checking for overflow only increases the bound. Hence
\[
\E b_{j+1} \le \tfrac{1}{4}\E b_j + \frac{1}{32q} + \frac{V}{32 N_0} 2^{-j}, \qquad \E b_t \le \frac{1}{24q} + \frac{V}{24 N_0}.
\]

\paragraph{Type 2: distinct leaves.} Prescribe an ordered sequence of $2^t$ \emph{distinct} level-$0$ slots as the leaves of a complete ordered binary tree. The corresponding final slot exists only if, at each level $j$, the $2^{t-j-1}$ required ordered pairs of level-$j$ slots are formed. Condition on the lists and seeds through the construction of level $j$. Each required subtree has at most one root slot at level $j$, by induction, since a given ordered pair is written only once. So the pairs to be tested are determined before the stage-$j$ seed is exposed, and they are disjoint pairs of distinct slots. If a required pair has unequal keys or lies in a discarded bucket, the tree fails. Otherwise, by $r$-wise independence ($2^{t-j} \le r$), all required collisions occur with probability at most $(qV/N_j)^{2^{t-j-1}}$. Using $N_j = (32q)^j N_0$ and $t + \sum_{j < t} j 2^{t-j-1} = 2^t - 1$, the expected contribution of the prescribed tree to $C_t$ is at most
\[
\frac{1}{N_t}\prod_{j=0}^{t-1}\Bigl(\frac{qV}{N_j}\Bigr)^{2^{t-j-1}} = \frac{V^{2^t - 1}}{32^{2^t - 1} N_0^{2^t}} \le \frac{V^{2^t - 1}}{N_0^{2^t}}.
\]

For any integers $m, L, t \ge 1$ with $h = L 2^t$, a uniform sequence of $2^t$ level-$0$ slots in $([m]^L)^{2^t}$ (repetitions allowed), flattened to $[m]^h$, is a sequence of $h$ independent uniform row indices in $[m]$. It has an even multiset (every index in $[m]$ occurs an even number of times, possibly zero) with probability at most $(h - 1)!!\, m^{-h/2} \le (h/m)^{h/2}$: pair equal occurrences, and take a union bound over pairings.

So at most $N_0^{2^t}(h/m)^{h/2}$ prescribed sequences contribute, and type-$2$ slots contribute at most $V^{2^t - 1}(h/m)^{h/2}$ to $\E C_t^{\mathrm{mod}}$.

\paragraph{Conclusion.} Hence $\E C_t^{\mathrm{mod}} \le \E b_t + V^{2^t - 1}(h/m)^{h/2}$. By Lemma~\ref{lem:params}, $1/(24q) \le \Delta/(24n^3)$, and $V/N_0 \le 2^{-3B + o(B)} \le \Delta 2^{-2B}$. Also $L\log(m/h) \ge 4B - o(B)$ by (d) and (f), so
\[
\log\bigl(V^{2^t - 1}(h/m)^{h/2}\bigr) \le 2^t\Bigl(\log V - \tfrac{L}{2}\log(m/h)\Bigr) \le 2^t\bigl(-B + o(B)\bigr) \le \log\Delta - B.
\]
Here the last step uses $aL + 8 = o(B)$ and $2^t \ge 2$. By Markov's inequality, $\Pr[C_t^{\mathrm{mod}} \ge \Delta] \le \frac{1}{24n^3} + 2^{1-B}$. Adding the overflow probability proves Theorem~\ref{thm:cert}(b) for large $n$.

\subsection{Seeds and bit complexity}\label{sec:seeds}

Let $d_*$ be the least power of two with $d_* \ge \log(2N_t)$, so $d_* = O(B)$.

For any integers $d_* \ge 1$ and $1 \le r \le 2^{d_*}$, a random polynomial $\sum_{j=0}^{r-1} c_j X^j$ of degree less than $r$ over $\GF(2^{d_*})$, with $(c_0, \dots, c_{r-1})$ uniform on $\GF(2^{d_*})^r$, evaluated at distinct field elements indexed by slot positions (via an injective map $\mathrm{pos} : \iota \to \GF(2^{d_*})$), gives $r$-wise independent uniform field elements (for every $0 \le k \le r$ and every injective $s : \{1, \dots, k\} \to \iota$, the evaluations at $\mathrm{pos}(s(1)), \dots, \mathrm{pos}(s(k))$ are jointly uniform on $\GF(2^{d_*})^k$), by Vandermonde interpolation. Prefixes of their coefficient vectors (with respect to any fixed $\GF(2)$-basis of $\GF(2^{d_*})$ and any fixed lengths $b : \iota \to \{0, \dots, d_*\}$, projecting each coordinate vector in $\GF(2)^{d_*}$ at slot $x$ to its first $b(x)$ coordinates in $\GF(2)^{b(x)}$) are again $r$-wise independent and uniform (for every $0 \le k \le r$ and every injective $s : \{1, \dots, k\} \to \iota$, jointly uniform on $\prod_{i=1}^k \GF(2)^{b(s(i))}$).

The field is constructed in time $\poly(d_*)$ by successive quadratic extensions of $\GF(2)$.

For every integer $d \ge 1$, in $\GF(2^d)$ the absolute trace $\Tr : \GF(2^d) \to \GF(2)$, satisfying $\Tr(x) = \sum_{i=0}^{d-1} x^{2^i}$ (identifying $\GF(2)$ with the prime subfield of $\GF(2^d)$), is a nonzero linear functional over $\GF(2)$. Every $\GF(2)$-basis of $\GF(2^d)$ contains an element $a_0$ with $\Tr(a_0) = 1$. For any $a_0 \in \GF(2^d)$ with $\Tr(a_0) = 1$, the polynomial $X^2 + X + a_0 \in \GF(2^d)[X]$ has no root in $\GF(2^d)$ and is irreducible over $\GF(2^d)$, since $\Tr(x^2 + x) = 0$ for every $x \in \GF(2^d)$.

Adjoin a root, and repeat. Each stage's seed has $r d_* = O(n^2)$ bits, so the whole seed has $\poly(n)$ bits. All list operations (forming tuples, sorting by key, hashing, pairing) take time polynomial in $N_t$ and $n$. Integers have $O(\log n)$ bits per coordinate. This proves Theorem~\ref{thm:cert}(c).

\section{From a refutation test to a predictor}\label{app:hybrid}

\begin{proof}
For $0 \le i \le m$ let $\mathsf{H}_i$ be the experiment in which rows $1, \dots, i$ are drawn from $Q$, and rows $i + 1, \dots, m$ have $X$ drawn from the marginal and an independent fair sign. Let $P_i$ be the probability that Test accepts in $\mathsf{H}_i$. Assume the promise in (i). Then $P_m - P_0 \ge 1/2$.

\textbf{A candidate.} Choose $i \in [m]$ uniformly. Draw rows $1, \dots, i - 1$ from $Q$. Draw rows $i + 1, \dots, m$ by taking fresh samples, keeping their inputs, and attaching fresh fair signs. Draw a seed and a fair bit $b$.
\begin{ulitem}
For $x \in \{0, 1\}^n$ let $A_\pm(x) \in \{0, 1\}$ indicate acceptance when row $i$ is set to $(x, \pm 1)$. The candidate is
\[
g = 2A_+ - 1 \quad\text{if } b = 0, \qquad g = 1 - 2A_- \quad\text{if } b = 1.
\]
For $R \in \{\pm 1\}$, $A_R = \frac{A_+ + A_-}{2} + R\frac{A_+ - A_-}{2}$. Fix all choices except row $i$. Then
\[
\mathbb{E}_{(X, R) \sim Q}\bigl[R(A_+(X) - A_-(X))\bigr] = 2\bigl(\Pr[\text{accept} \mid \text{row } i \sim Q] - \Pr[\text{accept} \mid \text{row } i = (X, \text{fair})]\bigr).
\]
Averaging over $b$ gives $\mathbb{E}_b \mathbb{E}_Q[R g(X)] = \mathbb{E}_Q[R(A_+ - A_-)]$.
\end{ulitem}
Averaging over the remaining choices gives $2(P_i - P_{i-1})$, and averaging over $i$ gives $\frac{2}{m}(P_m - P_0) \ge \frac{1}{m}$. The correlation of $g$ lies in $[-1, 1]$, so it is at least $\frac{1}{2m}$ with probability at least $\frac{1}{2m}$.

\textbf{Selection.} Generate $\lceil 2m\ln(2/\eta)\rceil$ independent candidates. Estimate all their correlations on one fresh batch of $\lceil 128 m^2 \ln(8m\ln(2/\eta)/\eta)\rceil$ samples of $Q$, to within $\frac{1}{8m}$, and return the best. By Lemma~\ref{lem:hoeffding}, with probability at least $1 - \eta$ some candidate has correlation at least $\frac{1}{2m}$, all estimates are accurate, and the returned candidate has correlation at least $\frac{1}{4m}$. A candidate is described by its saved $m - 1$ rows (labels included where genuine), $i$, $b$ and the seed. Evaluating it is one run of Test.
\end{proof}

\section{A polynomial for the fraction of failed tests}\label{app:claim}

\begin{proof}
\begin{ulitem}
If $L \ge k$, take $Q(u) = \prod_{i=1}^k (1 - ku/i)$. It vanishes at $j/k$ for $j = 1, \dots, k$, and $\|Q\|_1 = \prod_i (1 + k/i) = \binom{2k}{k} \le 4^k \le 4^{\sqrt{kL}}$.
\end{ulitem}

\begin{ulitem}
Suppose integers $k, L$ satisfy $1 \le L < k$. Start with $Q_0(u) = \prod_{i=1}^L (1 - ku/i)$, which vanishes at $j/k$ for $j = 1, \dots, L$ and has $\|Q_0\|_1 = \binom{k + L}{L} \le (2ek/L)^L \le 2^{C\sqrt{kL}}$ for an absolute constant $C > 0$ independent of $k$ and $L$.
\end{ulitem}
\begin{ulitem}
For each $\alpha \in \{L, 2L, 4L, \dots\}$ with $\alpha \le k$, multiply by
\[
Q_\alpha(u) = \frac{T_{b_\alpha}(1 + \alpha/k - u)}{T_{b_\alpha}(1 + \alpha/k)}, \qquad b_\alpha = \lceil 8L\sqrt{k/\alpha}\rceil.
\]
For $u \in [0, 1]$ we have $|Q_\alpha(u)| \le 1$. Indeed, the argument lies in $[-1, 1]$ when $u \ge \alpha/k$, and in $(1, 1 + \alpha/k]$, where $T_b$ is increasing, when $u < \alpha/k$. Since $\arcosh(1 + v) \ge \sqrt{v}$ on $[0, 1]$, we get $|Q_\alpha(u)| \le 2 e^{-8L}$ for $u \in [\alpha/k, 1]$.
\end{ulitem}

Let $j > L$ and $h = \lfloor \log(j/L)\rfloor$. The $h + 1$ factors with $\alpha \in \{L, \dots, 2^h L\}$ give this saving at $u = j/k$, and $|Q_0(j/k)| = \binom{j - 1}{L} \le (e 2^{h+1})^L$. So
\[
\log |Q(j/k)| \le L\log e + L(h + 1) + (h + 1) - 8L(h + 1)\log e \le -L.
\]

\begin{ulitem}
Each Chebyshev factor has $\|Q_\alpha\|_1 \le 7^{b_\alpha}$, by the recurrence and $T_b(1 + \alpha/k) \ge 1$.
\end{ulitem}
Also $\sum_\alpha b_\alpha \le \log(2k/L) + 8\sqrt{kL}\sum_{i \ge 0} 2^{-i/2} = O(\sqrt{kL})$. Under products, degrees add and coefficient $\ell_1$-norms are submultiplicative. So $\deg Q \le L + \sum_\alpha b_\alpha = O(\sqrt{kL})$ and $\|Q\|_1 \le \|Q_0\|_1 \prod_\alpha 7^{b_\alpha} = 2^{O(\sqrt{kL})}$, which completes the proof.
\end{proof}

\end{document}